\documentclass[lettersize,journal]{IEEEtran}
\usepackage{amsmath,amsfonts}
\usepackage{algorithmic}
\usepackage{algorithm}
\usepackage{mathtools}
\usepackage{array}
\newcolumntype{M}[1]{>{\centering\arraybackslash}m{#1}}
\usepackage[caption=false,font=normalsize,labelfont=sf,textfont=sf]{subfig}
\usepackage{textcomp}
\usepackage{stfloats}
\usepackage{url}
\usepackage{tabularx}
\usepackage{makecell}
\usepackage{booktabs}
\usepackage{multirow}
\usepackage{verbatim}
\usepackage{graphicx}
\usepackage{caption}
\usepackage{cite}
\usepackage[T1]{fontenc}
\usepackage{xcolor}
\usepackage{pifont}
\usepackage{adjustbox}
\colorlet{blue}{black}

\definecolor{myred1}{rgb}{1,0,0}
\definecolor{myred2}{rgb}{1,0.522,0.635}
\definecolor{myred3}{rgb}{0.769,0.310,0.435}

\definecolor{myblue1}{rgb}{0,0,1}             
\definecolor{myblue2}{rgb}{0.345,0.345,0.898} 
\definecolor{myblue3}{rgb}{0.377,0.208,1}     

\usepackage[
hypertexnames=false,
colorlinks=true,
citecolor=blue,
urlcolor=magenta,
linkcolor=red
]{hyperref}

\newcount\visiblefigcount
\newcommand{\checkfigurefile}[1]{\IfFileExists{./#1}{\advance\visiblefigcount by 1\relax}{\typeout{ARXIV-CHECK missing #1}}}
\checkfigurefile{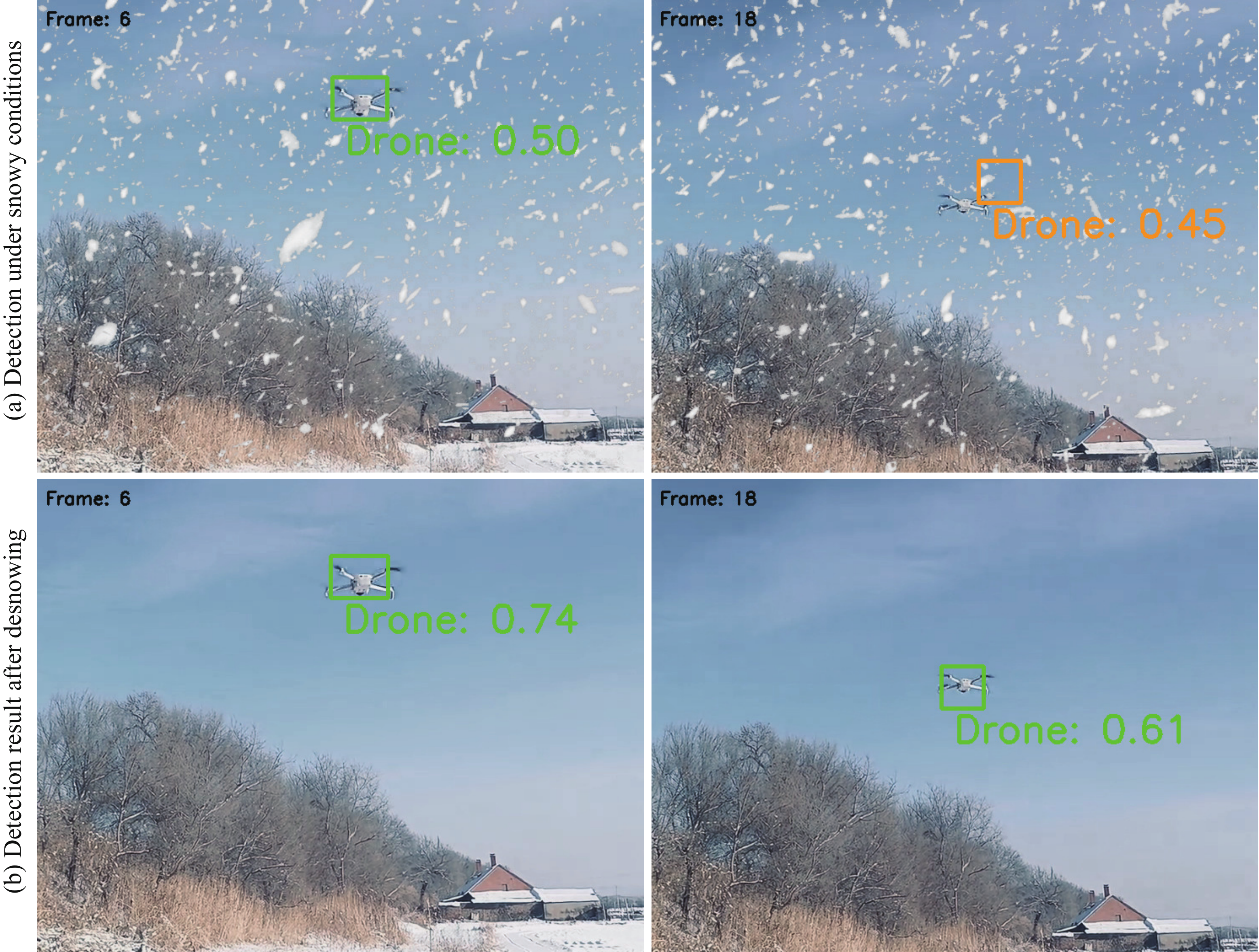}
\checkfigurefile{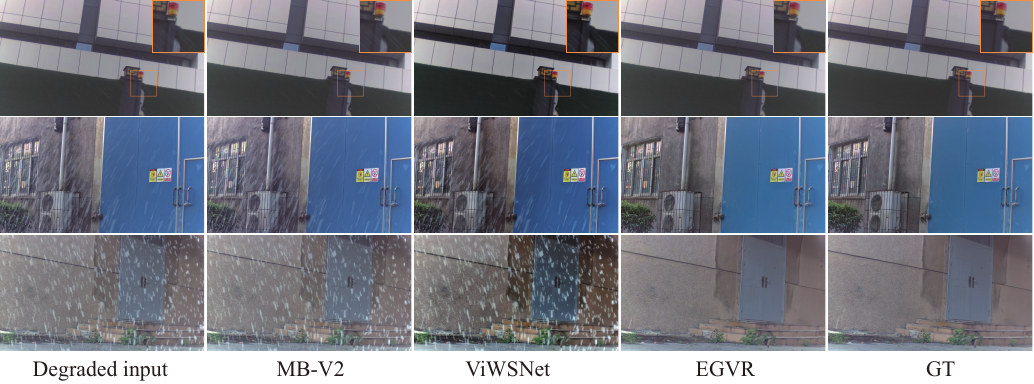}
\checkfigurefile{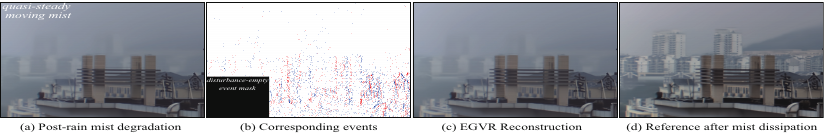}
\checkfigurefile{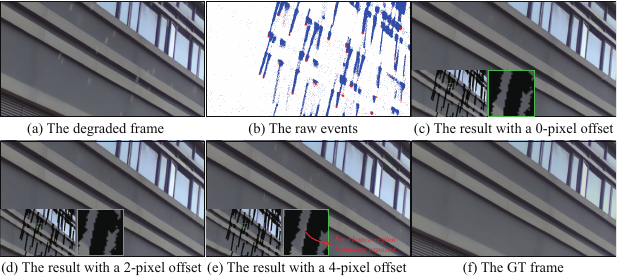}
\checkfigurefile{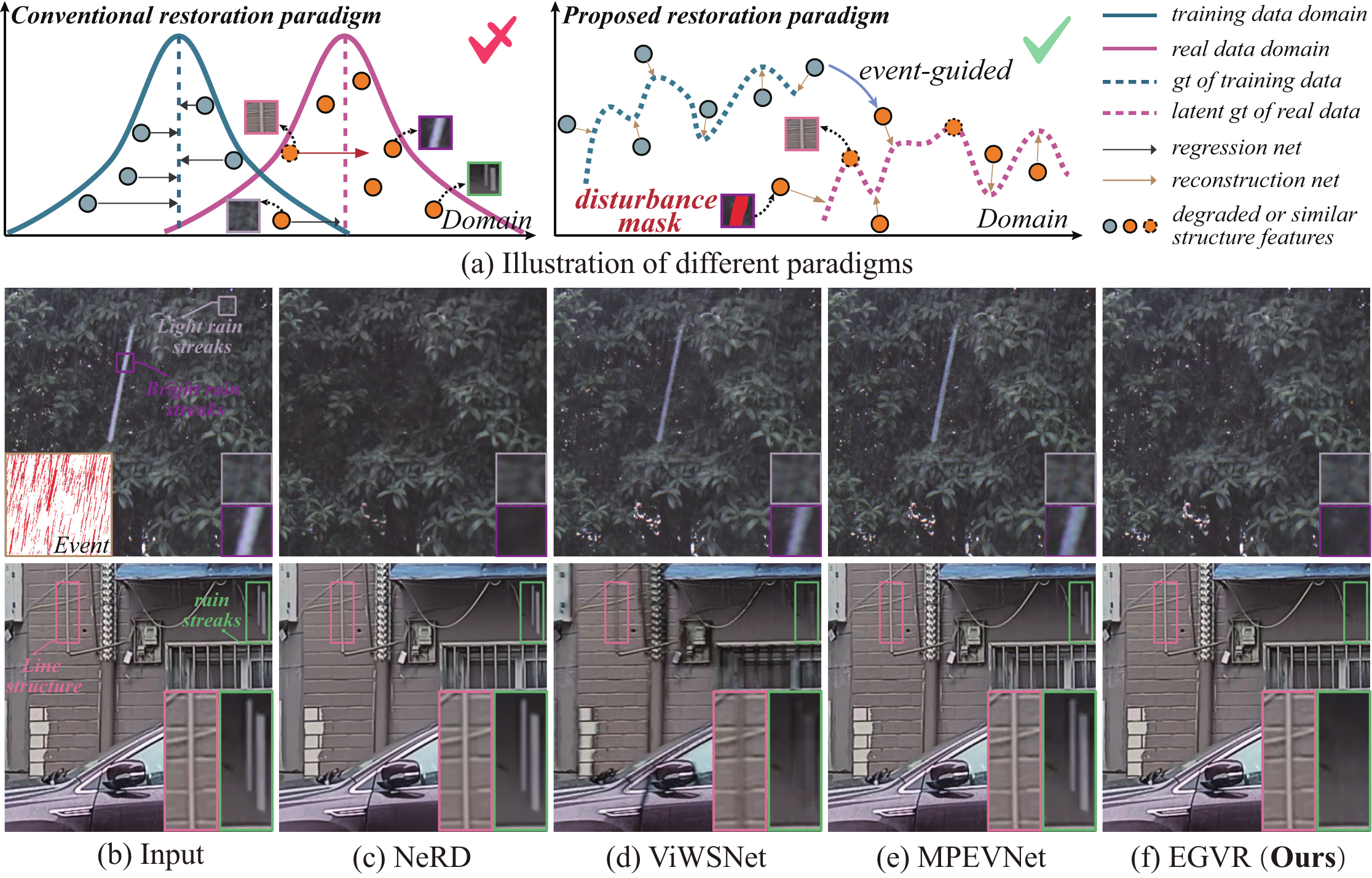}
\checkfigurefile{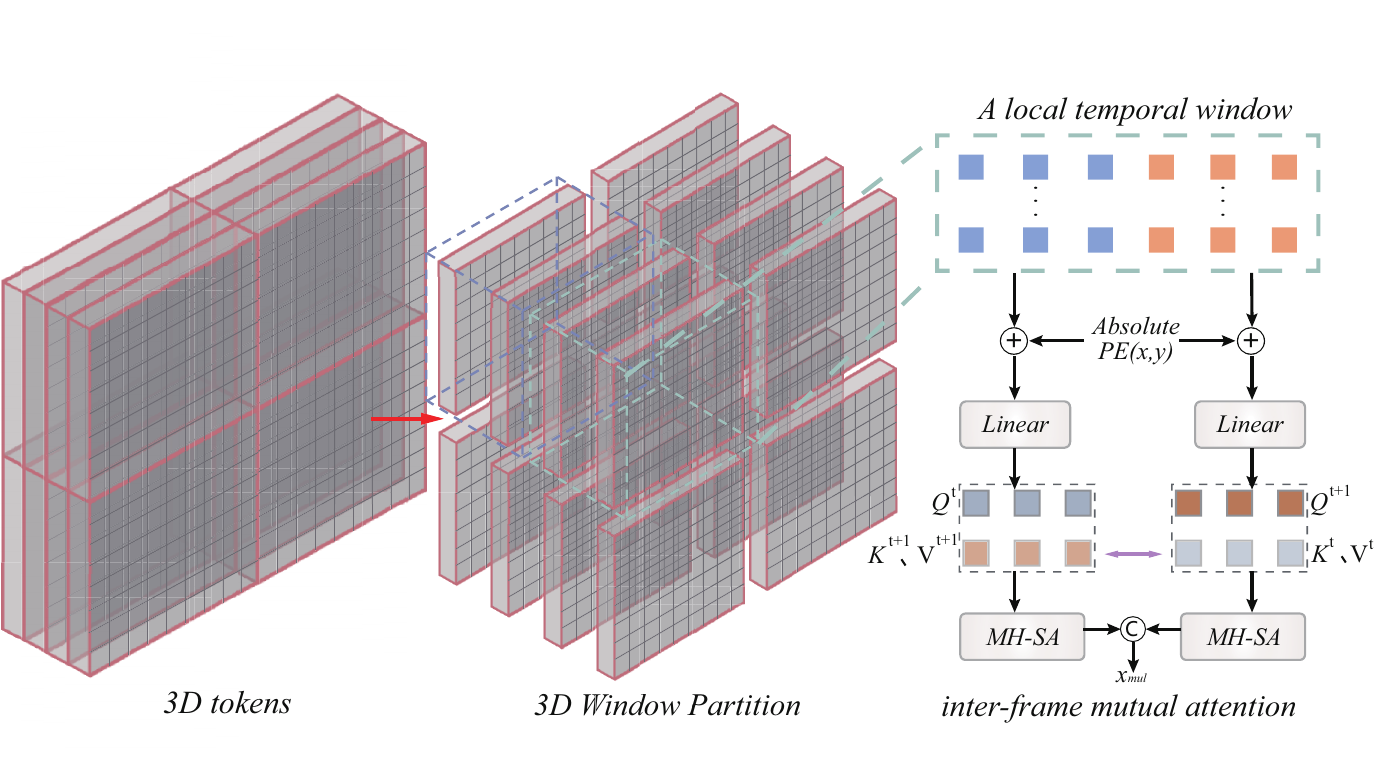}
\checkfigurefile{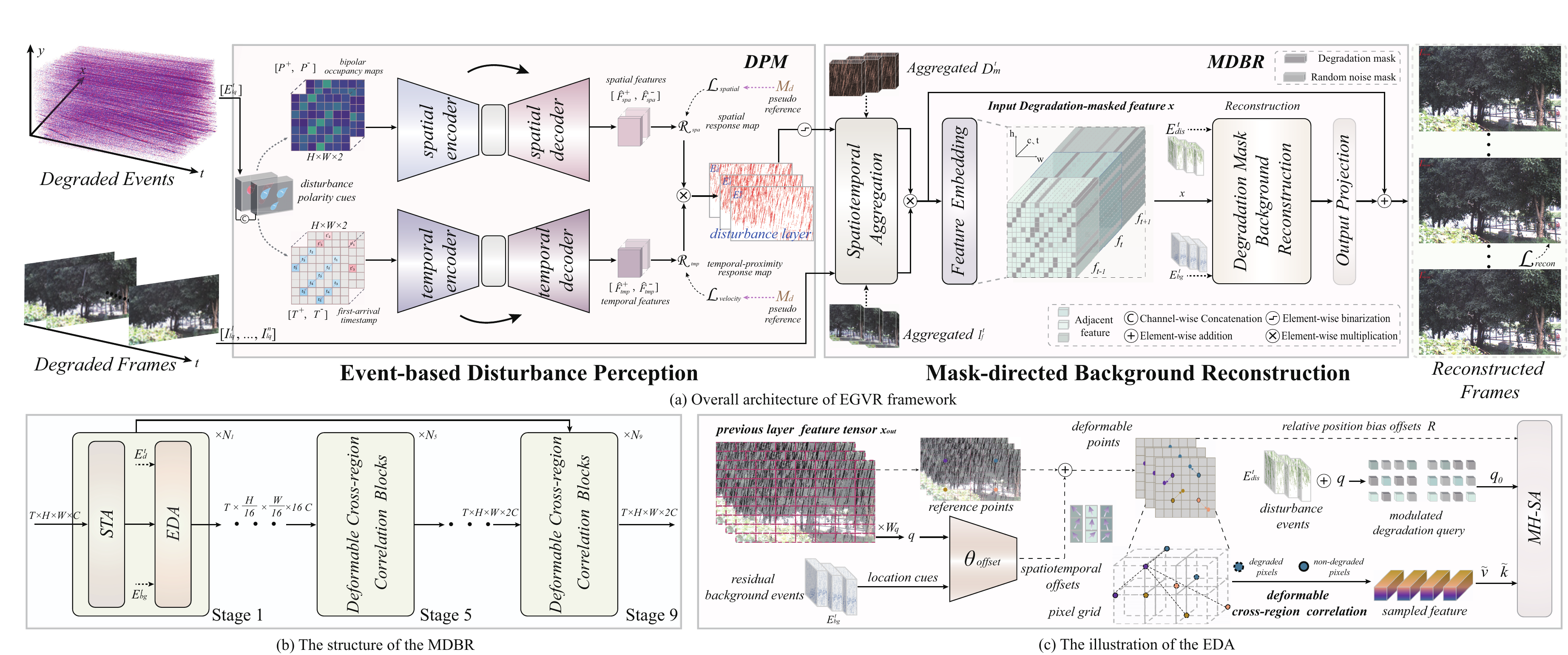}
\checkfigurefile{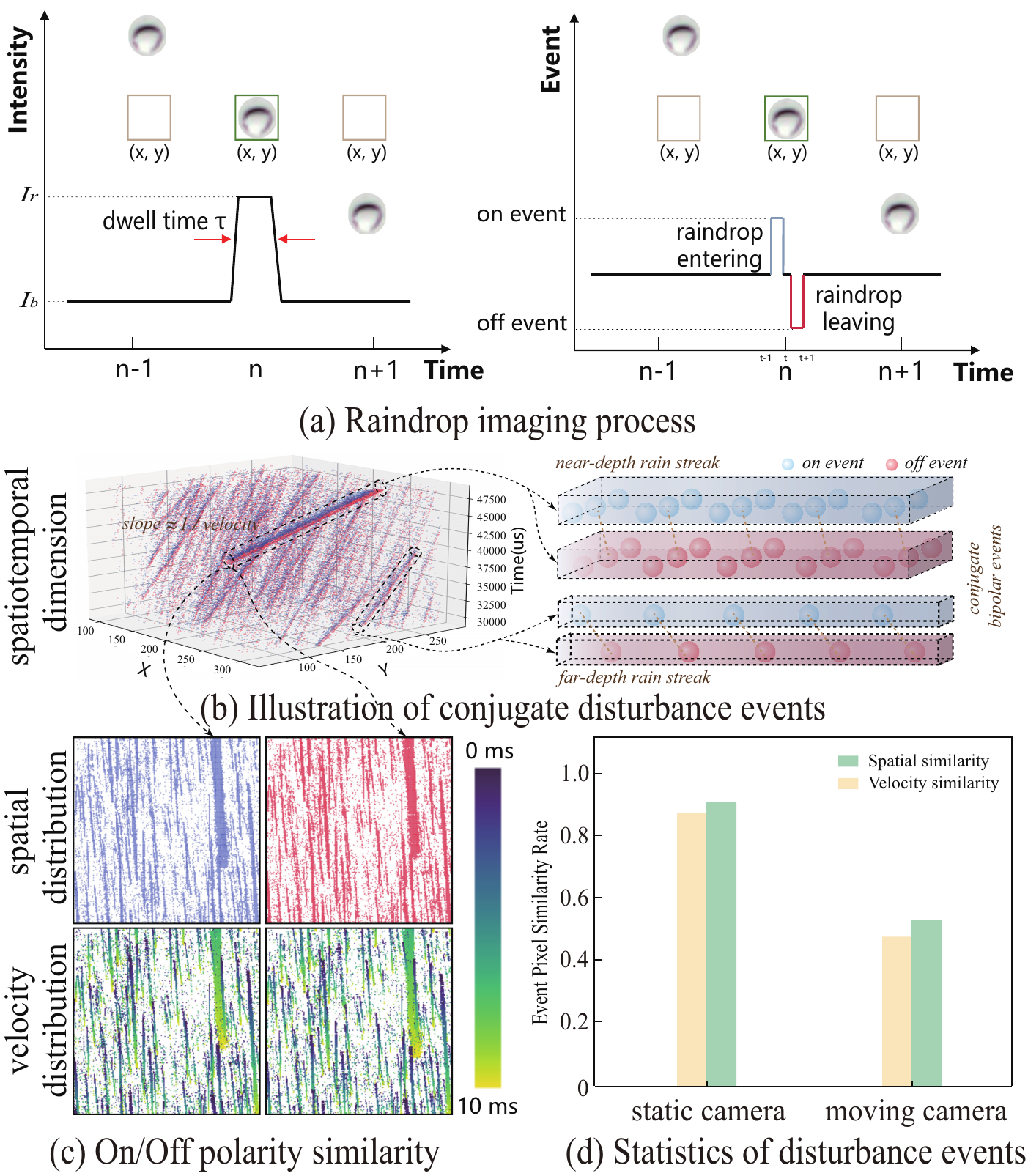}
\checkfigurefile{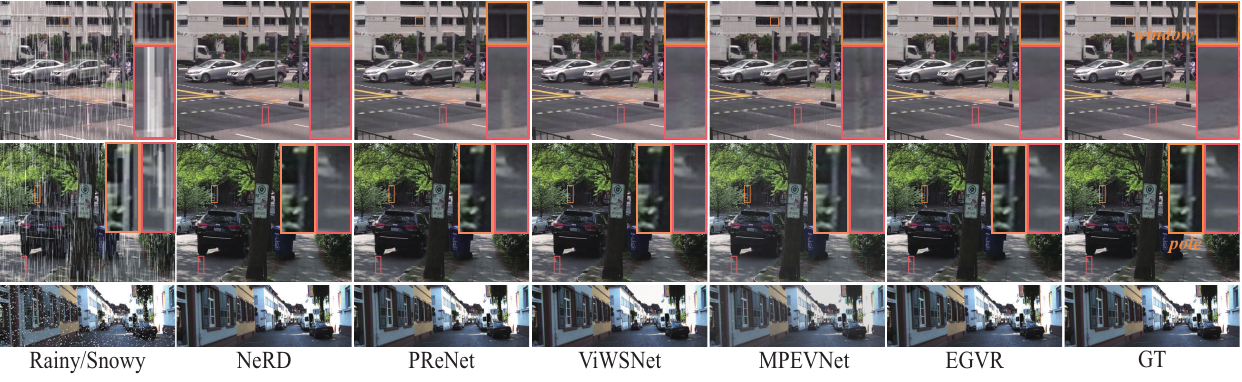}
\checkfigurefile{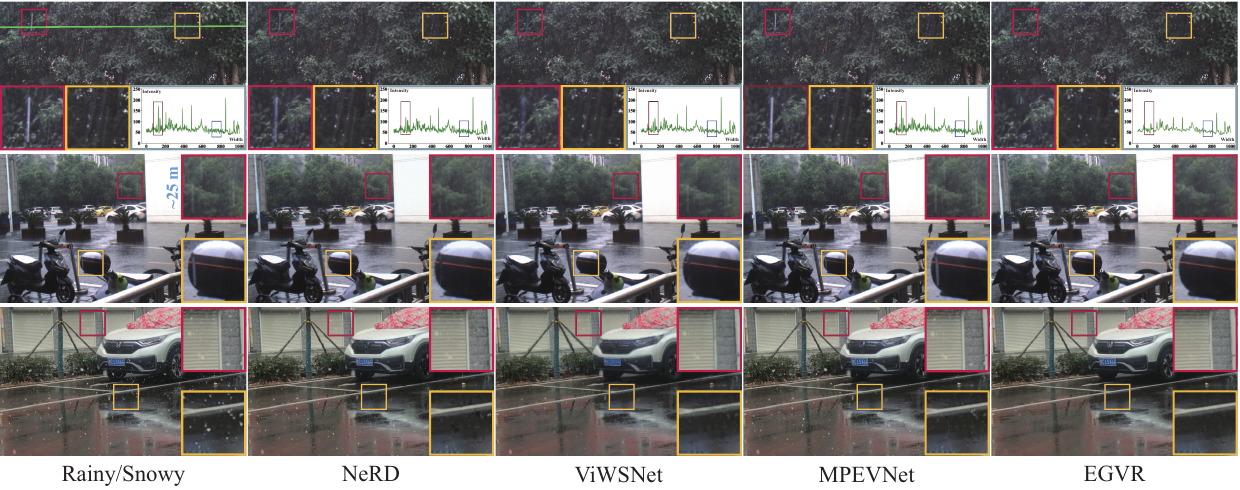}
\checkfigurefile{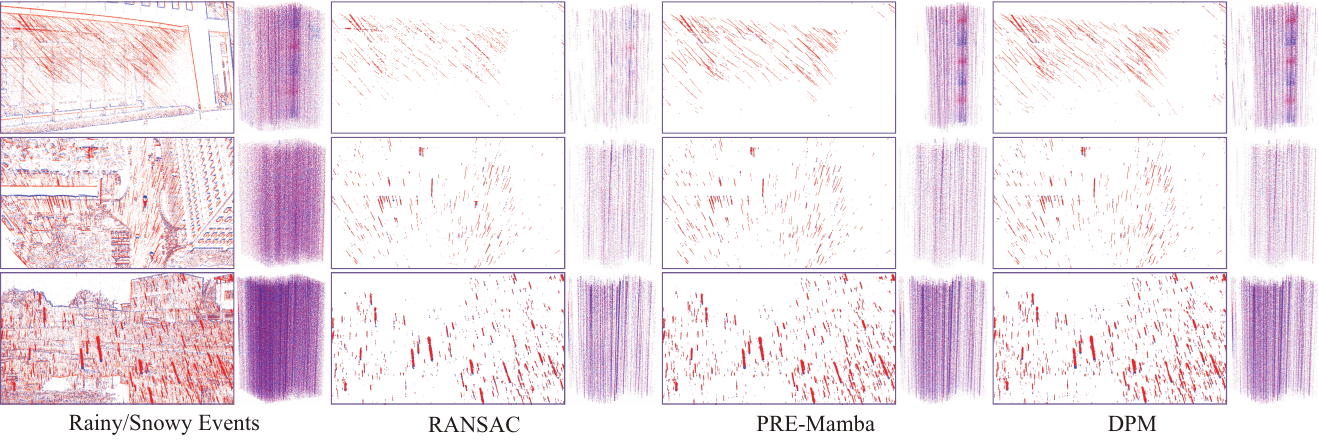}
\checkfigurefile{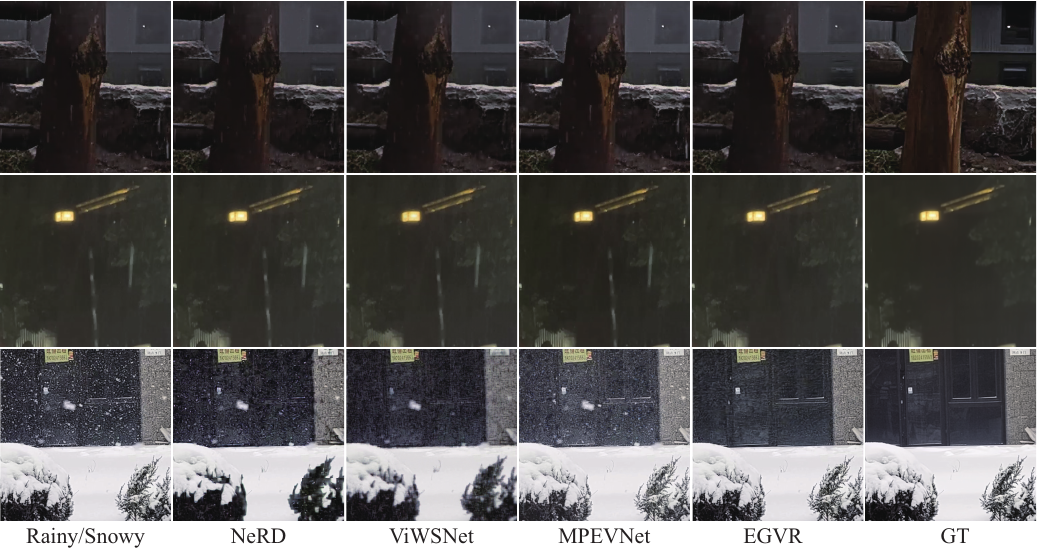}
\checkfigurefile{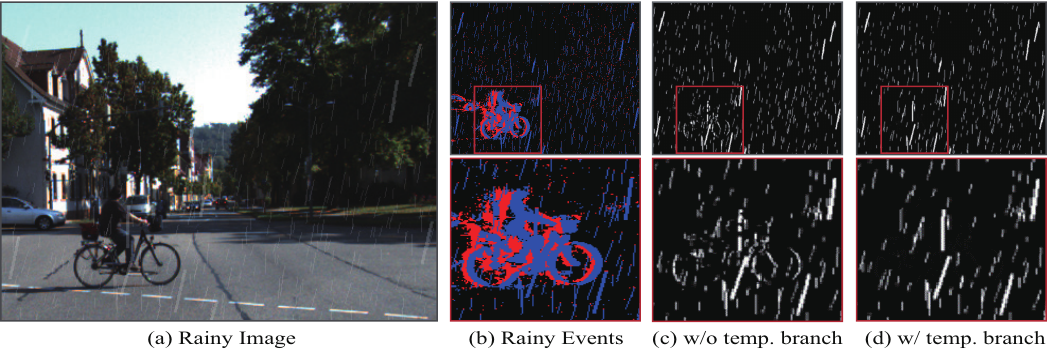}
\checkfigurefile{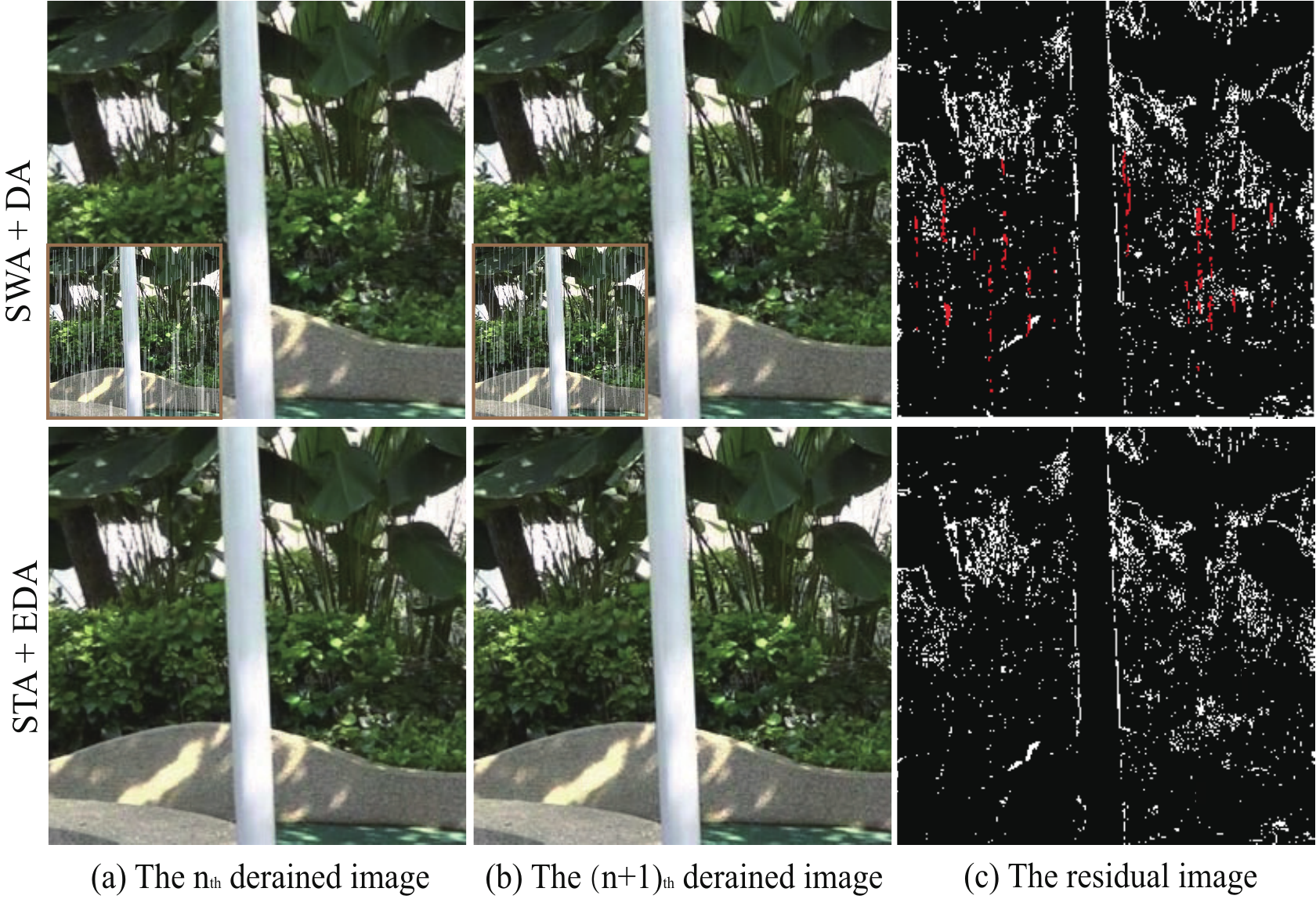}
\checkfigurefile{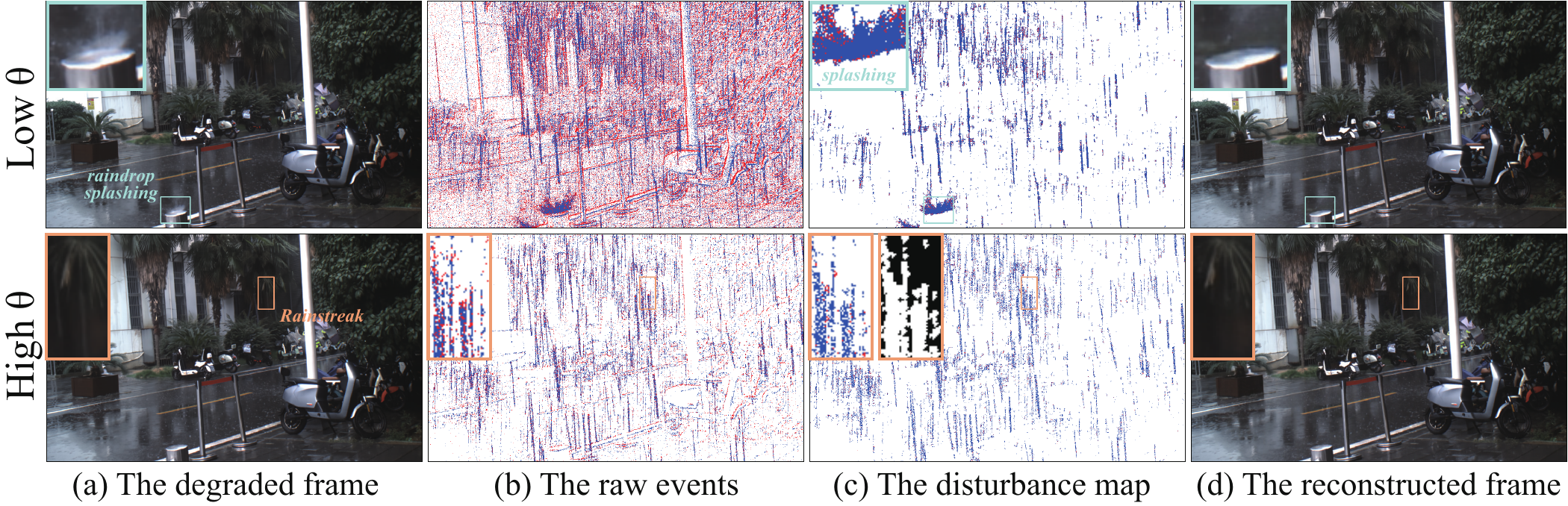}
\checkfigurefile{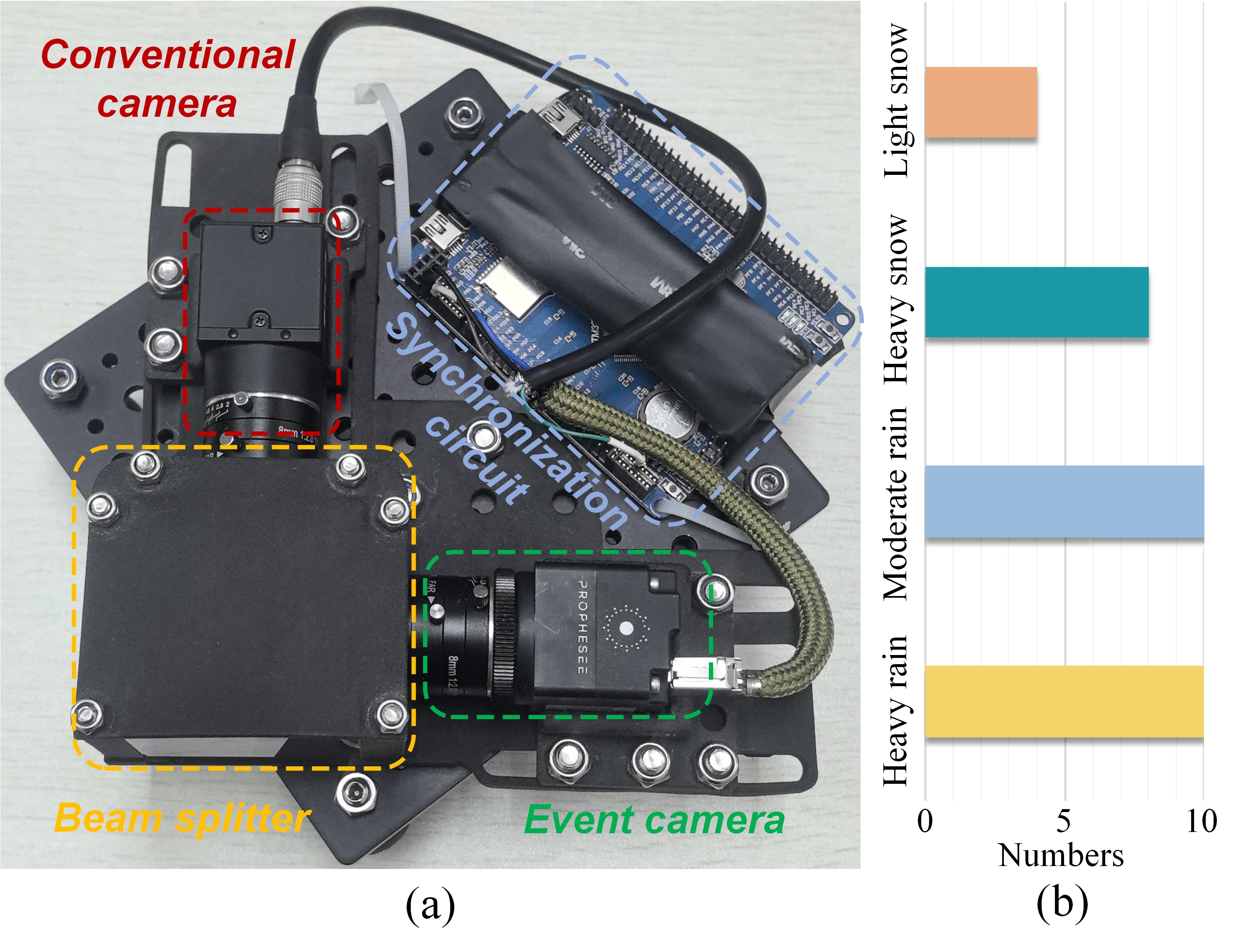}
\checkfigurefile{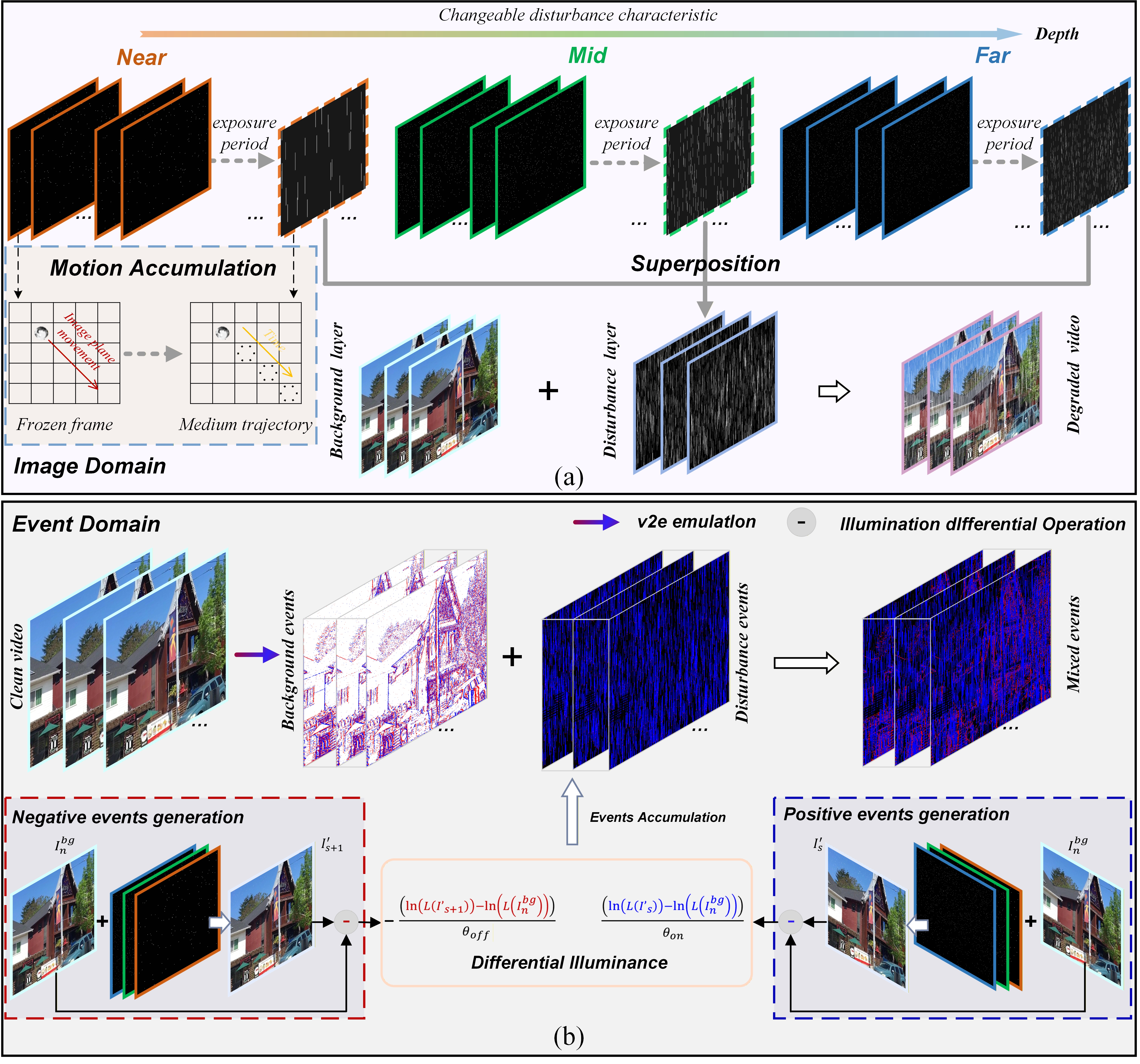}
\checkfigurefile{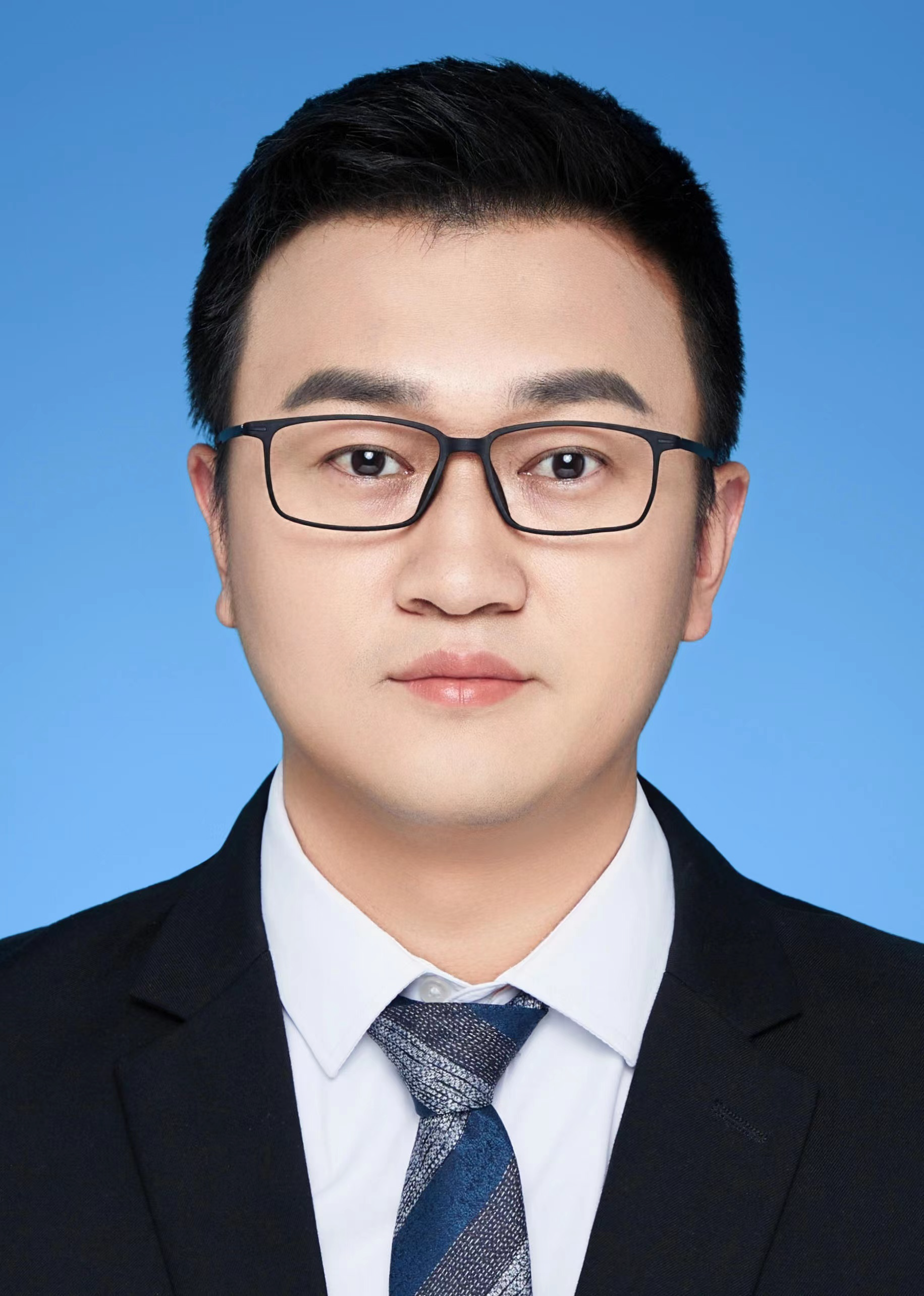}
\checkfigurefile{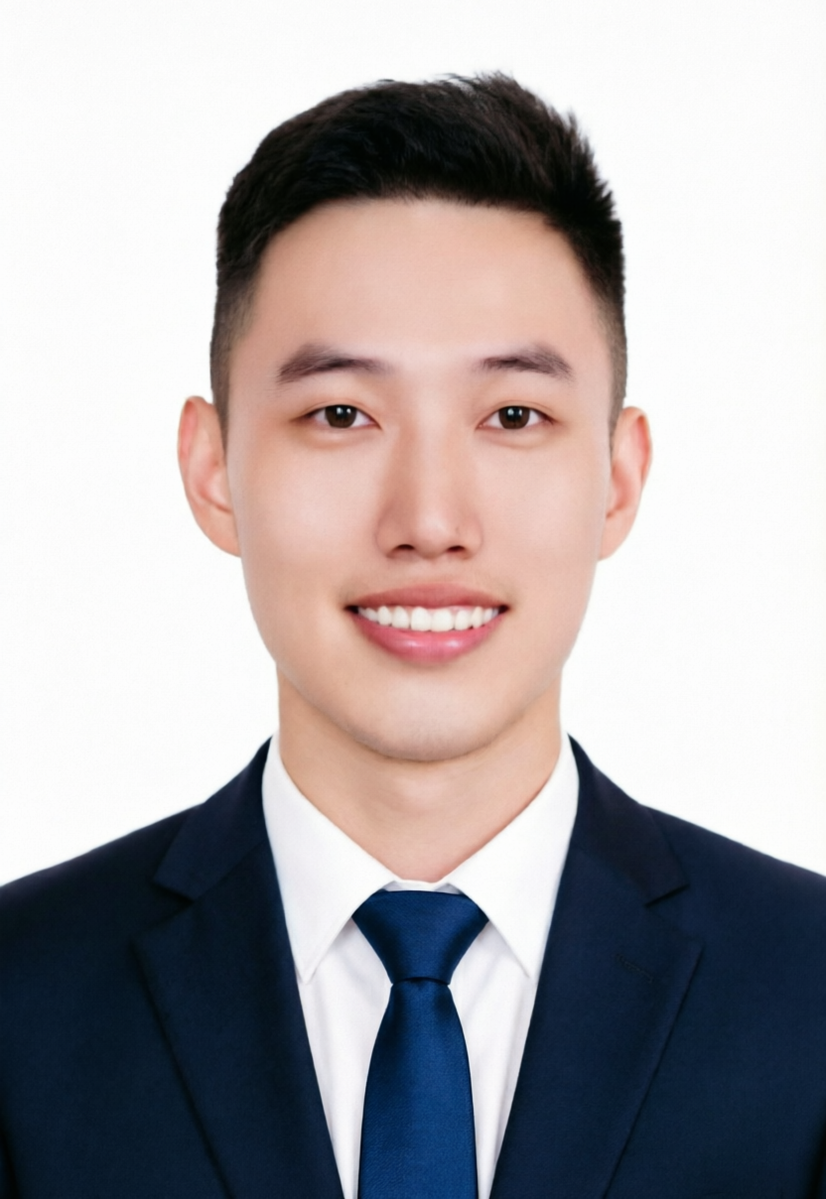}
\checkfigurefile{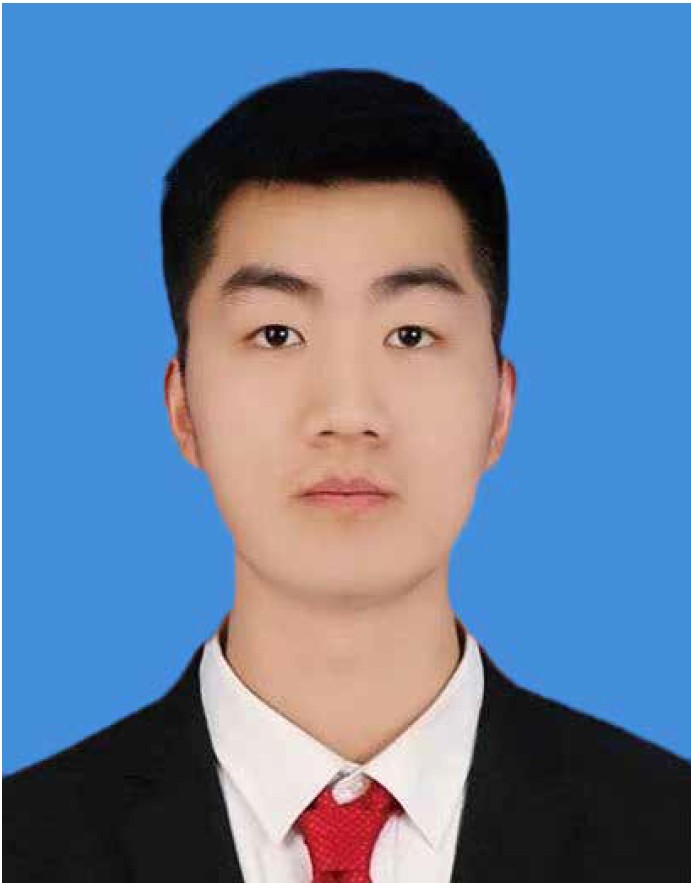}
\checkfigurefile{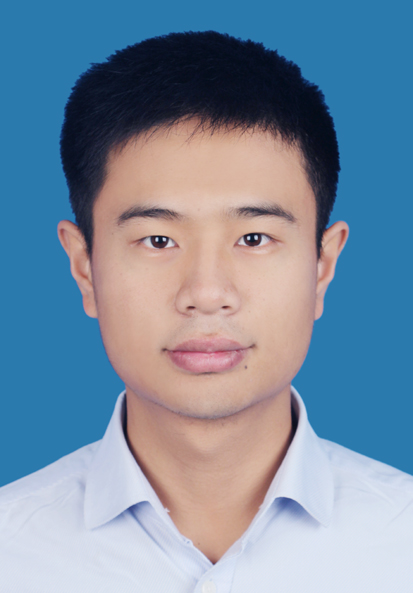}
\checkfigurefile{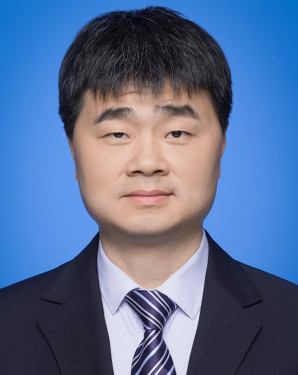}
\checkfigurefile{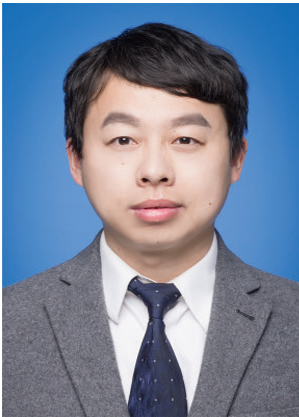}
\checkfigurefile{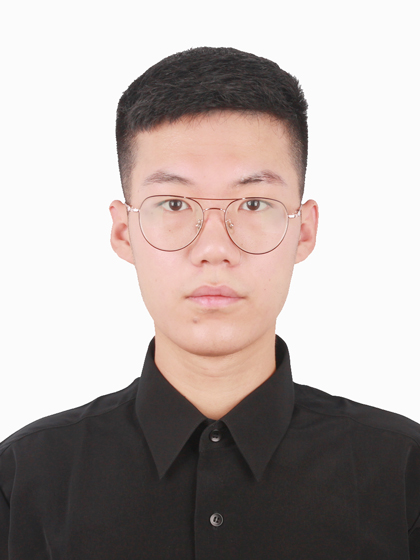}
\IfFileExists{./IEEEtran.cls}{\typeout{ARXIV-CHECK local class YES}}{\typeout{ARXIV-CHECK local class NO}}
\begin{document}
	\title{Dynamic Adverse Weather Video Restoration with Event-Based Disturbance-Aware Mask}
	\author{Yuxing Duan, Xiaoran Zhang, Yun Guo, Haoyue Liu, Yi Chang\textsuperscript{*}, \textit{Member, IEEE}, Sheng Zhong, \textit{Member, IEEE}, Luxin Yan, \textit{Member, IEEE}
		\thanks{This work was supported in part by the National Natural Science Foundation of China (General Program) under Grant 62371203, in part by the National Natural Science Foundation of China (Original Exploration Program) under Grant 62550115, in part by the Open Fund of the State Key Laboratory of Dynamic Optical Imaging and Measurement, and in part by the Hubei Provincial Natural Science Foundation for Distinguished Young Scholars under Grant 2025AFA089. (Corresponding author: Yi Chang.)
			
		Yuxing Duan, Xiaoran Zhang, Yun Guo, Haoyue Liu, Yi Chang, Sheng Zhong and Luxin Yan are with the National Key Laboratory of Multispectral Information Intelligent Processing Technology, School of Artificial Intelligence and Automation, Huazhong University of Science and Technology, Wuhan 430074, China (e-mail: {duanyuxing, xiaoranzhang, yunguo, liuhy, yichang, zhongsheng, yanluxin}@hust.edu.cn).
		
		The computation is completed in the HPC Platform of Huazhong University of Science and Technology. The dataset and code are available at \url{https://github.com/Yee-Sing/EGVR}.
	}}
	
	\markboth{IEEE TRANSACTIONS ON MULTIMEDIA}%
	{How to Use the IEEEtran \LaTeX \ Templates}
	
	\maketitle
	
	\begin{abstract}
		Disturbances in dynamic adverse weather often involve large-range brightness fluctuations and partial similarities to background structures, which pose significant challenges for accurate video restoration. Existing methods typically pay little attention to both the brightness complexity of degradation and its critical decoupling from background, leading to substantial obstacles in removing wide-range fluctuation disturbances while preserving similar structural details. Event cameras offer distinct advantages in tackling these issues, owing to their high-speed response and sensitivity only to brightness changes, enabling them to effectively capture fast-moving disturbances such as raindrops and snowflakes. We observe that dynamic disturbances exhibit a unique event response characteristic---a conjugate relationship between the two bipolar channels, which aids in uncovering the spatiotemporal cues of degradation. In this work, we propose an event-guided video restoration framework (EGVR). Specifically, we decouple disturbances and background using a disturbance perception module (DPM). Next, by leveraging the resulting degradation mask, we construct an event-integrated deformable cross-region correlation in the image domain to restore the affected regions from a reconstruction perspective. Finally, extensive experiments on comprehensive datasets validate the effectiveness of the proposed restoration framework.
	\end{abstract}
	
	\begin{IEEEkeywords}
		Dynamic adverse weather, video restoration, event camera.
	\end{IEEEkeywords}
	
	\section{Introduction}
	\IEEEPARstart{D}{ynamic} adverse weather conditions, such as rain and snow, inevitably degrade the quality of captured videos. This degradation not only reduces visual clarity, sometimes to the point of obscuring key scene content, but also severely hinders the performance of high-level vision tasks. These tasks include object detection~\cite{zhang2022multiple}, tracking~\cite{hassaballah2020vehicle}, pedestrian re-identification~\cite{li2021weperson}, and semantic segmentation~\cite{li2022close}. The problem is particularly acute in applications such as surveillance and autonomous driving. Therefore, developing effective video restoration methods for such challenging real-world conditions is of paramount importance in computer vision.
	
	\begin{figure}
		\setlength{\abovecaptionskip}{5pt}
		\setlength{\belowcaptionskip}{-0.25cm}
		\centering
		\includegraphics[width=\linewidth]{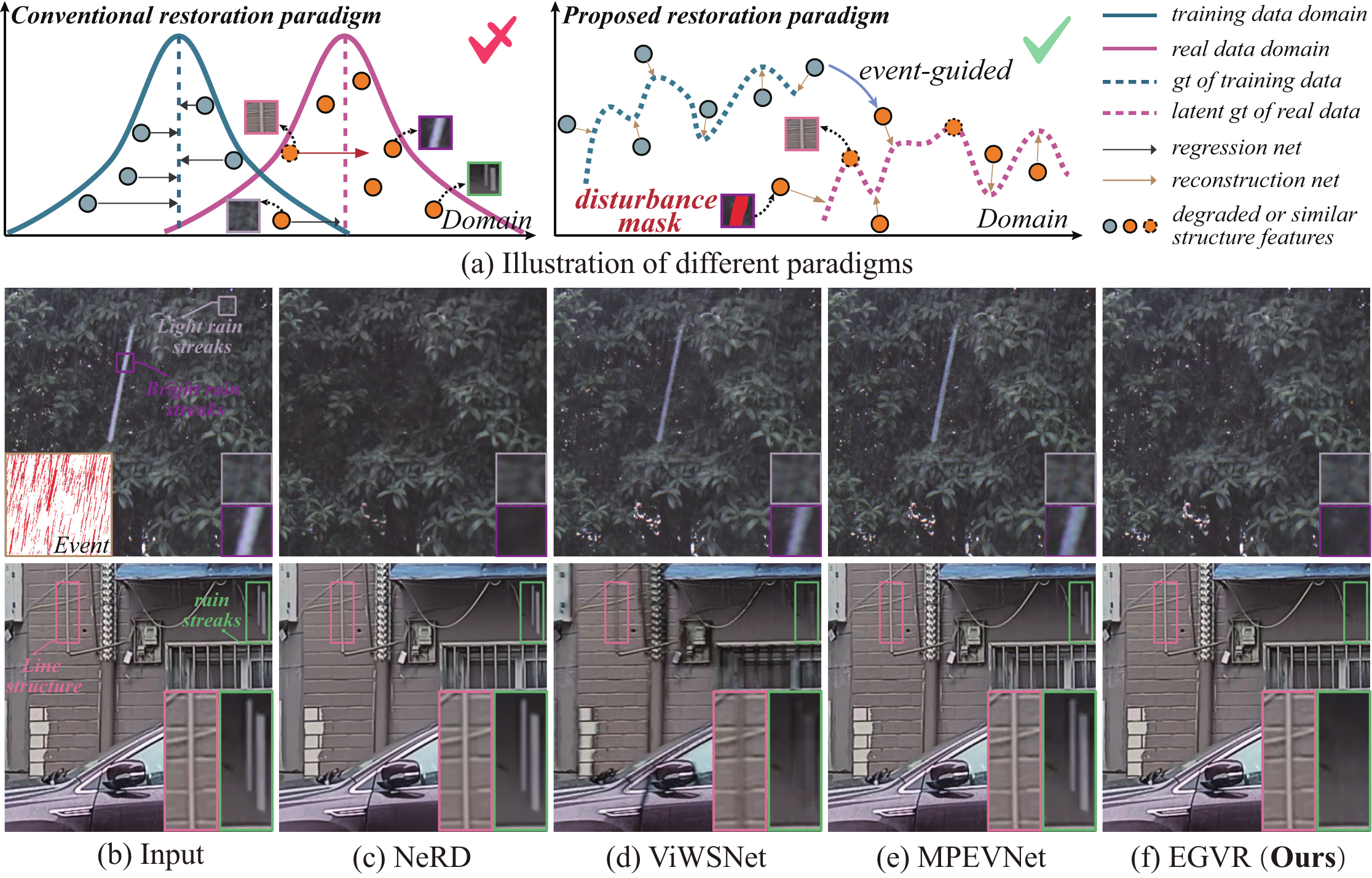}
		\caption{(a) Regression paradigm versus directed reconstruction paradigm. The former is prone to the domain gap between training and real-world data, while the latter mitigates this issue based on event-guided disturbance indication. (b) Rainy input. (c)--(f) Visual comparison with existing SOTA methods. Our method effectively removes a wide range of brightness disturbances while preserving fine structural details.}
		\label{fig:fig_1}
	\end{figure}
	
	In degraded videos, disturbances exhibit highly dynamic characteristics, not only in their varying spatiotemporal positions but also in their wide range of intensity fluctuations across the field of view (FOV). As shown in the second row of Fig.~\ref{fig:fig_1}, highly bright rain streaks near the camera and faint rain streaks at a distance coexist, making accurate restoration challenging, as overly bright regions create occlusions that nearly flood the background. Meanwhile, certain high-brightness linear structures in the scene that resemble rain streaks may further impair the network's ability to distinguish between disturbances and structural information.
	
	Most existing methods adopt a supervised paradigm defined by $O = B + R$, where $O$ denotes the degraded input as the superposition of a clean background layer $B$ and a degradation layer $R$. These sophisticatedly designed networks thus restore the background by minimizing a loss between the restored output $\hat{B}$ and the ground truth (GT), with favorable convergence easily achieved.
	
	However, under this formulation, the network may not truly learn to accurately distinguish between background and disturbances. Instead, it tends to regress to a specific form of artificially structured noise features that fit the GT, as illustrated on the left side of Fig.~\ref{fig:fig_1}. As a result, the restoration capability becomes heavily dependent on the distribution of the training data. As shown in the third row of Fig.~\ref{fig:fig_1}, when the scene contains structure that resembles bright streaks, a network trained on simulated data treats such patterns as ``rain streaks''  and removes them. In contrast, actual bright rain streaks (green box) remain difficult to remove effectively.
	
	Therefore, accurately restoring videos under dynamic adverse weather remains challenging: bright disturbances are difficult to remove, while structurally similar content tends to be erroneously suppressed. This difficulty is compounded by the significant diversity of degradation features in real-world. Despite notable progress in prior works, handling a wide range of disturbance fluctuations solely from a restoration perspective is still insufficient. Moreover, establishing a clear distinction between the disturbance and the background remains ill-posed, as both $R$ and $B$ are initially unknown, as shown in the second row of Fig.~\ref{fig:fig_1}, where rain streaks of varying brightness are interwoven with the background.
	
	To mitigate this issue, we aim to leverage event cameras, known for their superiority in capturing fast motion, to effectively extract disturbance information. The inset in Fig.~\ref{fig:fig_1} illustrates dynamic disturbance perception, where rain-streak-induced events of varying brightness are clearly separated from the raw event, thus providing crucial cues for accurate restoration. Inspired by this, we explore a novel paradigm based on an event-driven disturbance-aware mask. As shown on the right of Fig.~\ref{fig:fig_1}(a), instead of global regression on the degraded input, we reformulate the task as a directed reconstruction targeted specifically at disturbed regions, guided by the extracted event-based disturbance indication. 
	
	\begin{figure}[t]
		\setlength{\abovecaptionskip}{5pt}
		\setlength{\belowcaptionskip}{-0.25cm}
		\centering
		\includegraphics[width=1\linewidth, height= 8.4cm]{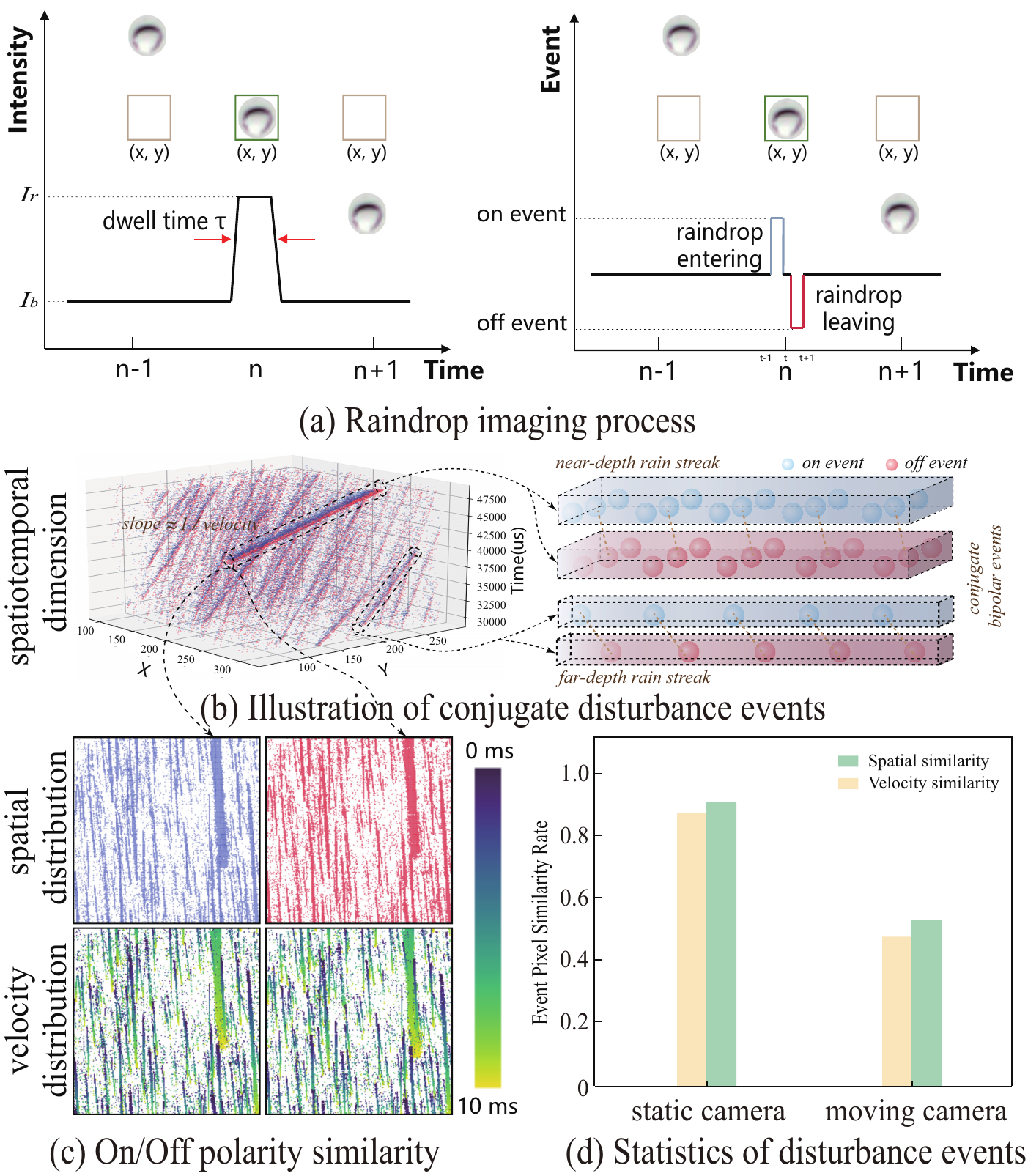}
		\caption{Event-response modeling of raindrops. (a) Raindrop responses in frame and event cameras. (b) 3D spatiotemporal characteristics of conjugate events. (c) Raindrop events exhibit spatial similarity and velocity consistency across the two polarity channels. (d) Statistics of real events under adverse weather indicate the presence of conjugate bipolar responses associated with rain regions.}
		\label{fig:fig_2}
	\end{figure}
	
	In this work, we explore an Event-Guided Video Restoration Framework (\textbf{EGVR}) under dynamic adverse weather. First, we design a disturbance perception module that provides crucial cues by capturing the spatiotemporal information of disturbances. To address the restoration challenges caused by information loss in high-brightness regions, we leverage these disturbance cues to construct a dynamic degradation mask that associates disturbed regions with clean background areas unaffected by the disturbance medium across frames. Furthermore, we incorporate event information to establish deformable cross-region correlations, enabling directed reconstruction of the degraded background. As shown in Fig.~\ref{fig:fig_1}(f), our method effectively removes a wide range of brightness disturbances while preserving structurally similar information.
	We summarize the main contributions as follows:
	
	\begin{itemize}
		\item We propose an explicit Disturbance Perception Module (DPM) in the event domain. The detailed analysis explains why events are beneficial for sensing the disturbances and demonstrates that the DPM effectively separates them while offering reliable motion cues.
		
		\item Further, we develop a mask-directed restoration framework EGVR. We design a dynamic degradation mask mechanism that associates disturbed regions with clean background areas across frames, and introduce deformable cross-region correlation for directed restoration, which effectively balances degradation modeling with background information exploration.
		
		{\color{blue}
		\item Extensive quantitative experiments on simulated and physically generated datasets demonstrate the effectiveness of EGVR and its transfer from the simulated domain to the physical domain, while additional experiments under naturally occurring adverse weather illustrate its practical restoration behavior in real-world scenes.}
	\end{itemize}
	
	\section{Related Work}
\noindent\textbf{Frame-based Restoration}. Single-image restoration methods primarily exploit spatial information, ranging from early
model-based and CNN approaches~\cite{chang2017transformed,kang2011automatic,luo2015removing,gu2017joint,zhu2017joint,li2016rain, fu2017removing} to recent multi-scale and linear Transformers~\cite{chen2024bidirectional,li2018recurrent,jiang2020multi,yang2019joint,qian2018attentive,zhang2018density,chen2023learning,valanarasu2022transweather,jin2025mb}. General restoration studies have also investigated related degradation types, including video deblurring in DBLRNet~\cite{zhang2019adversarial} and MC-Blur~\cite{zhang2023mc}. Video restoration methods further exploit temporal redundancy across multiple frames, with their central challenge being the joint modeling of spatial and temporal dependencies. Both traditional methods for static and dynamic rain/snow removal~\cite{barnum2010analysis,jiang2017novel,guo2023sky,bossu2011rain,chen2013rain,garg2004detection} and recent deep spatiotemporal restoration networks~\cite{chen2018robust,yang2019frame,yang2020self,yan2021self,yang2022learning,liu2018erase,yang2017deep,yang2023video,zhang2023enhanced,zhang2021deep} have achieved substantial progress.
	
	\noindent\textbf{Event-based Video Restoration}. With the unique imaging advantages in capturing motion, event cameras have shown increasing potential in rainy video restoration. More recently, event-based rainy video restoration methods have been successively proposed, such as MPEVNet \cite{sun2023event}, UDENet \cite{wang2023unsupervised}, and other bimodal networks~\cite{ge2024neuromorphic,fu2024event}. However, the advantage of the event modality has not yet been fully exploited, particularly in how it assists restoration under realistic dynamic weather conditions. That is, most existing methods still embed event cues into conventional regression-based frameworks.
	
	\noindent\textbf{Masked Image Modeling}. Inspired by BERT~\cite{devlin2019bert}, many works have adopted masked image modeling to enhance visual feature representation~\cite{he2022masked,xie2022simmim,li2023mage}. Beyond fine-tuning for downstream tasks, recent works have extended this approach to low-level vision tasks~\cite{chen2023masked}. However, unlike our method, most existing approaches employ random
	masking strategies without incorporating degradation-aware semantic
	information. A recent study further explores object-level mask modeling via autoregressive generation with multimodal
	instructions~\cite{deng2025llamaseg}.
	
	\section{Disturbance Medium Event Perception} 
	\label{sec:Method}
	\subsection{Preliminary}
	When light passes through a raindrop, it undergoes a composite effect of reflection, refraction, and scattering \cite{garg2007vision}. As shown on the left side of Fig.~\ref{fig:fig_2}(a), this leads to an increase in the intensity at the projected pixel:
	\begin{equation}
		\setlength{\abovedisplayskip}{5pt}
		\setlength{\belowdisplayskip}{5pt}
		\Delta I = I_{r} - I_{b} = \tau(E_r-E_b) ,
		\label{eq:raindrop_imaging}
	\end{equation}
	where $\tau$ denotes the raindrop dwell time within the $n$-th frame, $E_r$ is the irradiance of the raindrop (which is larger than the background irradiance $E_b$), and these irradiances are proportional to the corresponding pixel intensities $I_r$ (raindrop) and $I_b$ (background), respectively. 
	
	\begin{figure*}
		\setlength{\abovecaptionskip}{5pt}
		\setlength{\belowcaptionskip}{-0.25cm}
		\centering
		\includegraphics[width=\linewidth]{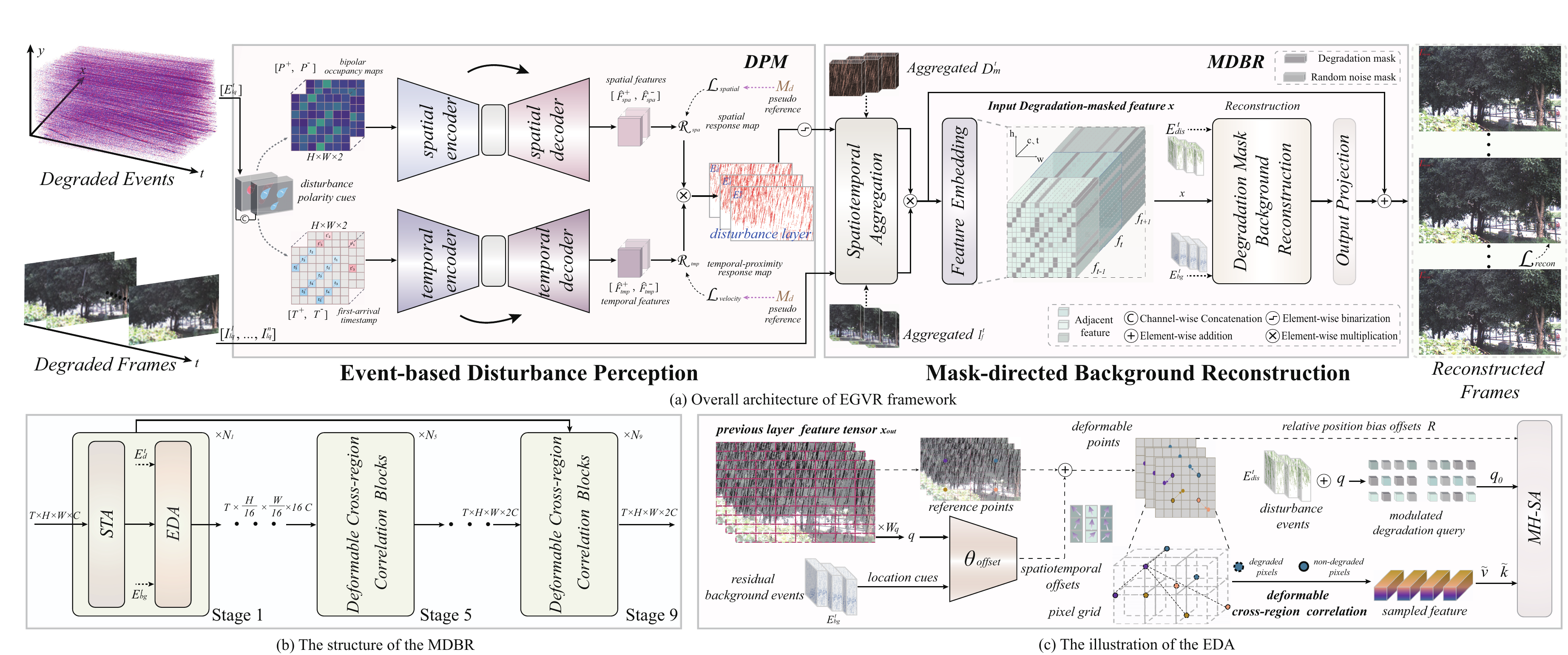}
		\caption{An overview of the EGVR Framework. (a) The EGVR comprises two processes: the event-based disturbance perception, which helps identify wide-range fluctuation disturbances and decouples the background, and the mask-directed background reconstruction, which leverages multi-frame latent background information to restore disturbed regions with a degradation mask. (b) Architecture of the mask-directed background reconstruction module. (c) The illustration of the EDA layer.}
		\label{fig:fig_4}
	\end{figure*} 
	
	\subsection{Disturbance Modeling in Event Cameras}
	When a raindrop passes an event pixel's FOV, the pixel registers a sharp increase or decrease in aggregated brightness, generating positive and negative events. As illustrated on the right side of Fig.~\ref{fig:fig_2}(a), the above process can be described as: 
	\begin{equation}
		\setlength{\abovedisplayskip}{5pt}
		\setlength{\belowdisplayskip}{5pt}
		\Delta\ln I(\mathbf{x},t) 
		= \left\{
		\begin{aligned}
			\ln(I_{r}^t) - \ln(I_{b}^{t-1}) &= + m\cdot \theta\\
			\ln(I_{b}^{t+1}) - \ln(I_{r}^t) &= - m\cdot \theta
		\end{aligned}
		\right. ,
		\label{rainevent_model}
	\end{equation}
	where $\theta$ denotes the triggering threshold, $m$ is the number of corresponding events, and $\mathbf{x}$ and $t$ denote the spatial location and timestamp of the triggered event, respectively. To validate this hypothesis, we collected real-world rainy sequences with the event-triggering thresholds both set to $10\%$ for analysis. As shown in Fig.~\ref{fig:fig_2}(b), the spatiotemporal correlation of these disturbance-induced event streams with different depths is strikingly evident in the 3D view. Our observations confirm that raindrop events exhibit not only high spatial distribution similarity but also consistent timestamp variation trends across the two polarity channels---trends that directly reflect the falling speed of raindrops. This phenomenon establishes a strong ``conjugate'' relationship, as illustrated in Fig.~\ref{fig:fig_2}(c). The relationship manifests in both spatial and velocity patterns, with the latter indirectly characterized by event timestamps.
	
	Further statistical analysis (Fig.~\ref{fig:fig_2}(d)) reveals that such conjugate pixels are more prevalent on a static platform, where events are primarily induced by disturbance medium motion. In contrast, on a moving platform, this ratio decreases due to the dilution effect from other induced background events, which typically lack such a conjugate response. This prior knowledge is also key to achieving decoupling between the disturbance and the background in the event domain.
	\label{sec:disturbance_modeling}
	

	\subsection{Disturbance Perception Module}
	Based on the conjugate event characteristics analyzed in
	Sec.~III-B, we design a Disturbance Perception Module (DPM) to
	extract disturbance-induced events from mixed event streams. As
	shown in Fig.~\ref{fig:fig_4}(a), DPM contains a spatial branch and a temporal branch, which respectively take the bipolar occupancy maps $[P^{+},P^{-}]\!\in\!\mathbb{R}^{H\times W\times2}$ and first-arrival timestamp maps $[T^{+},T^{-}]\!\in\!\mathbb{R}^{H\times W\times2}$ as inputs.
	
	The two branches respectively produce response features
	$\widehat{\mathbf{F}}_{\mathrm{spa}}
	=[\widehat{F}^{+}_{\mathrm{spa}},
	\widehat{F}^{-}_{\mathrm{spa}}]$
	and
	$\widehat{\mathbf{F}}_{\mathrm{tmp}}
	=[\widehat{F}^{+}_{\mathrm{tmp}},
	\widehat{F}^{-}_{\mathrm{tmp}}]$,
	where the two channels correspond to the two polarities. The joint spatial response and temporal-proximity response are computed as
	\begin{equation}
		\setlength{\abovedisplayskip}{5pt}
		\setlength{\belowdisplayskip}{5pt}
		\resizebox{0.85\columnwidth}{!}{$\displaystyle
			R_{\mathrm{spa}}
			=
			\sigma\!\left(\widehat{F}^{+}_{\mathrm{spa}}\right)
			\odot
			\sigma\!\left(\widehat{F}^{-}_{\mathrm{spa}}\right),
			\quad
			R_{\mathrm{tmp}}
			=
			\psi\!\left(
			\left|
			\widehat{F}^{+}_{\mathrm{tmp}}
			-
			\widehat{F}^{-}_{\mathrm{tmp}}
			\right|
			\right),
			$}
		\label{eq:dpm_responses}
	\end{equation}
	where $\sigma(\cdot)$ denotes the sigmoid activation and
	$\odot$ represents element-wise multiplication. Thus,
	$R_{\mathrm{spa}}$ retains the spatial responses jointly supported by the two polarities. Meanwhile, $\psi(\cdot)$ maps a smaller bipolar temporal difference to a higher temporal-proximity
	response in $[0,1]$.
	
	To provide explicit weak supervision and prevent trivial solutions, we formulate a pseudo disturbance reference directly from the input events according to the conjugacy:
	\begin{equation}
		\scalebox{0.85}{
			$M_d(x,y)
			=
			\underbrace{
				P^{+}(x,y)P^{-}(x,y)
			}_{\text{spatial prior}}
			\underbrace{
				\mathbb{I}\left(
				\left|T^{+}(x,y)-T^{-}(x,y)\right|
				\leq \delta_t
				\right)
			}_{\text{temporal prior}}$,
		}
		\label{eq:pseudo_reference}
	\end{equation}
	where $\mathbb{I}(\cdot)$ is the indicator function and $\delta_t$ is a temporal tolerance threshold. The spatial term identifies pixels jointly occupied by positive- and negative-polarity events, while the temporal term further retains those with sufficiently close timestamps. The resulting intersection $M_d$ is then used as a pseudo reference to constrain the two response maps as
	\begin{equation}
		\setlength{\abovedisplayskip}{5pt}
		\setlength{\belowdisplayskip}{5pt}
		\small
		\begin{aligned}
			&\mathcal{L}_{\mathrm{spatial}}
			=\left\|R_{\mathrm{spa}}-M_d\right\|_1,\quad
			\mathcal{L}_{\mathrm{velocity}}
			=\left\|R_{\mathrm{tmp}}-M_d\right\|_1.
		\end{aligned}
		\label{eq:dpm_losses}
	\end{equation}
	
	Finally, the spatial and temporal responses are intersected to generate the predicted disturbance layer:
	\begin{equation}
		\setlength{\abovedisplayskip}{5pt}
		\setlength{\belowdisplayskip}{5pt}
		E_d
		= R_{\mathrm{spa}} \odot R_{\mathrm{tmp}},
		\label{eq:dpm_output}
	\end{equation}
	where $E_d\in[0,1]^{H\times W\times1}$ and $\odot$ denotes
	element-wise multiplication. Therefore, only responses jointly supported by bipolar spatial co-location and temporal proximity are retained.
	
	The overall objective of DPM is formulated as
	\begin{equation}
		\setlength{\abovedisplayskip}{5pt}
		\setlength{\belowdisplayskip}{5pt}
		\mathcal{L}_{\mathrm{DPM}}
		=
		\mathcal{L}_{\mathrm{spatial}}
		+
		\lambda_{\mathrm{v}}
		\mathcal{L}_{\mathrm{velocity}},
		\label{eq:dpm_loss}
	\end{equation}
	where $\lambda_v$ is set to $0.5$ and balances the contribution of
	the temporal-proximity constraint. The pseudo reference $M_d$ is used only for DPM training, whereas the synthetic disturbance annotations
	are reserved for quantitative evaluation.
	\label{sec:DPM}	
	
	
	\section{EGVR Framework for Dynamic Weather}
	\label{sec:HVR}
	\subsection{Overall Architecture}
	Given a paired dynamic weather degraded video $[I^{t}_{lq}]^T_{t=1}$ containing $T$ frames and the corresponding event stream $[E^{t}_{lq}]^T_{t=1}$ within the frame exposure period, the restoration goal is to output the reconstructed sequence $[I^{t}_{recon}]^T_{t=1}$. To achieve this, we propose a novel framework (EGVR), as illustrated in Fig.~\ref{fig:fig_4}. This framework comprises two components: DPM and degradation mask-directed background reconstruction (MDBR). The former explicitly models degradation by leveraging event cues, subsequently guiding the latter in the implicit recovery of background information with the loss:
	\begin{equation}
		\setlength{\abovedisplayskip}{5pt}
		\setlength{\belowdisplayskip}{5pt}
		\mathcal{L}^t_{recon} = \left\|I^{t}_{recon} - I^{t}_{gt} \right\|_1 .
		\label{eq:MDBR_loss}
	\end{equation}
	
	In MDBR, besides introducing a 3D window-based spatiotemporal attention (STA) layer, we also design an event-integrated deformable cross-region correlation attention (EDA) layer. Working in tandem, these two layers constitute the deformable cross-region correlation block (DCR) at each stage of MDBR, as illustrated in Fig.~\ref{fig:fig_4}(b).
	
	\begin{figure}[t]
		\setlength{\abovecaptionskip}{5pt}
		\setlength{\belowcaptionskip}{-0.25cm}
		\centering
		\includegraphics[width=\linewidth,height = 4.8 cm]{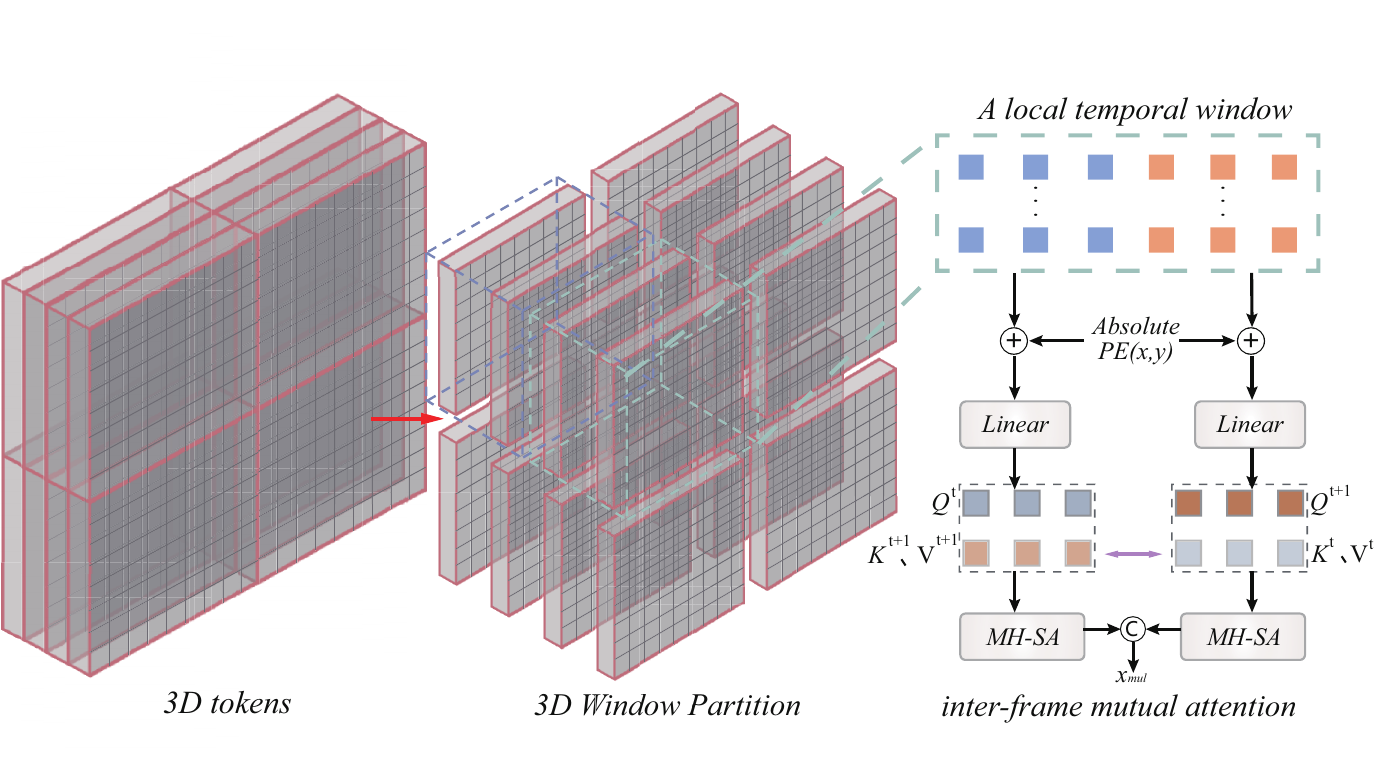}
		\caption{Illustration of the proposed STA layer. Within each local temporal window, tokens are partitioned into two temporal groups to construct the proposed inter-frame mutual attention. The resulting mutual-attention features are subsequently fused with the self-attention for spatiotemporal feature aggregation.}
		\label{fig:fig_4_add}
	\end{figure}
	
	\subsection{Degradation Mask Mechanism}
	The DPM-predicted $E_d^t$ is thresholded to obtain $B_d^t=\mathbb{I}(E_d^t\geq\eta)$. The final degradation mask is defined as
		\begin{equation}
			D_m^t=
			\begin{cases}
				B_d^t, & \text{for synthetic data},\\
				\operatorname{Dilate}(B_d^t), & \text{for real-world data},
			\end{cases}
		\end{equation}
	where dilation compensates for event sparsity and possible pixel-level event--frame misalignment in real-world data.

	The resulting degradation mask is then applied to the shallow
	features before multi-frame background reconstruction:
	\begin{equation}
		\setlength{\abovedisplayskip}{5pt}
		\setlength{\belowdisplayskip}{5pt}
		\begin{aligned}
			& D^{t} = D_{m}^{t} \odot I^{t}_{f}, \quad t \in [1, T] ,\\
			& C^{t} = (1-D_{m}^{t}) \odot I^{t}_{f}, \quad t \in [1, T] ,
		\end{aligned}
		\label{eq:SMM}
	\end{equation}
	where $I^{t}_{f}$ is the shallow feature from $I^{t}_{lq}$, $D^t$ denotes the degraded-region feature, and $C^{t}$ denotes the latent clean-context feature from the non-masked locations. Unlike conventional random mask pre-training strategies\cite{chen2023masked,xie2022simmim,li2023mage}, our mask effectively depicts the spatiotemporal degradation process within the video, as shown in Fig.~\ref{fig:fig_4}(c).
	\label{sec:SMM}
	
	\subsection{Mask-Directed Background Reconstruction}
	As illustrated in Eq.~\ref{eq:SMM}, we reformulate the traditional video restoration task as reconstructing the background of degraded regions using information from non-masked areas.
	
	\noindent\textbf{STA layer}. The first step is to establish a cross-frame association between the two adjacent frames within each local temporal window. Inspired by 3D window-based multi-head self-attention (3D W-MSA)~\cite{liu2022video}, we construct a spatiotemporal attention layer tailored to our framework. In contrast to methods that model spatiotemporal dependencies merely through local window self-attention and periodic shifting~\cite{liu2022video}, our STA is distinguished by explicitly incorporating inter-frame mutual attention, thereby facilitating more direct modeling of semantic correspondences across frames. Specifically, we first decompose the input tokens within each 3D window along the temporal dimension.
	Given a feature $x_w \in \mathbb{R}^{B' \times N \times C}$ from a window group, we incorporate absolute sine positional encoding $\mathit{PE}$ in the spatial domain and obtain $\tilde{x}_w = x_w + \mathit{PE}$.
	
	In our implementation, each local temporal window consists of one pair of adjacent frames. The window tokens are then split into two consecutive groups $\big[ x^{(t)}, \; x^{(t+1)} \big]$ as shown in Fig.~\ref{fig:fig_4_add}, where $x^{(t)}, x^{(t+1)} \in \mathbb{R}^{B' \times \frac{N}{2} \times C}$,
	$B'$ denotes the total number of windows, $N$ is the number of tokens per window, and $C$ is the channel dimension. Based on the temporally decomposed tokens, we explicitly establish feature correspondences across adjacent frames through inter-frame mutual attention, as follows:
	\begin{equation}
		\setlength{\abovedisplayskip}{5pt}
		\setlength{\belowdisplayskip}{5pt}
		\begin{aligned}
			x^{(t)}_{\mathrm{aligned}} &= \mathit{Attn}\big(Q^{(t+1)}, K^{(t)}, V^{(t)}\big), \\
			x^{(t+1)}_{\mathrm{aligned}} &= \mathit{Attn}\big(Q^{(t)}, K^{(t+1)}, V^{(t+1)}\big),
		\end{aligned}
		\label{eq:SMM2}
	\end{equation}
	where $\mathit{Attn}(\cdot)$ denotes the attention calculation, and $Q$, $K$, and $V$ are the query, key, and value representations independently projected from each frame. Finally, the output features are concatenated and fused with the self-attention branch:
	\begin{equation}
		\setlength{\abovedisplayskip}{5pt}
		x_{\mathrm{mul}} = \mathit{Concat}\big[x^{(t)}_{\mathrm{aligned}}, \; x^{(t+1)}_{\mathrm{aligned}}\big],
	\end{equation}
	\begin{equation}
		\setlength{\belowdisplayskip}{5pt}
		x_{\mathrm{out}} = \mathit{Linear}\big([x_{\mathrm{mul}}, \; x_{\mathrm{self}}]\big),
	\end{equation}
	where $x_{\mathrm{mul}}$ denotes the inter-frame mutual attention output, $x_{\mathrm{self}}$ is the self-attention feature, and $\mathit{Linear}(\cdot)$ represents a linear projection for feature fusion.

	\begin{figure}[t]
		\setlength{\abovecaptionskip}{5pt}
		\setlength{\belowcaptionskip}{-0.25cm}
		\centering
		\includegraphics[width=0.7\linewidth,height=4cm]{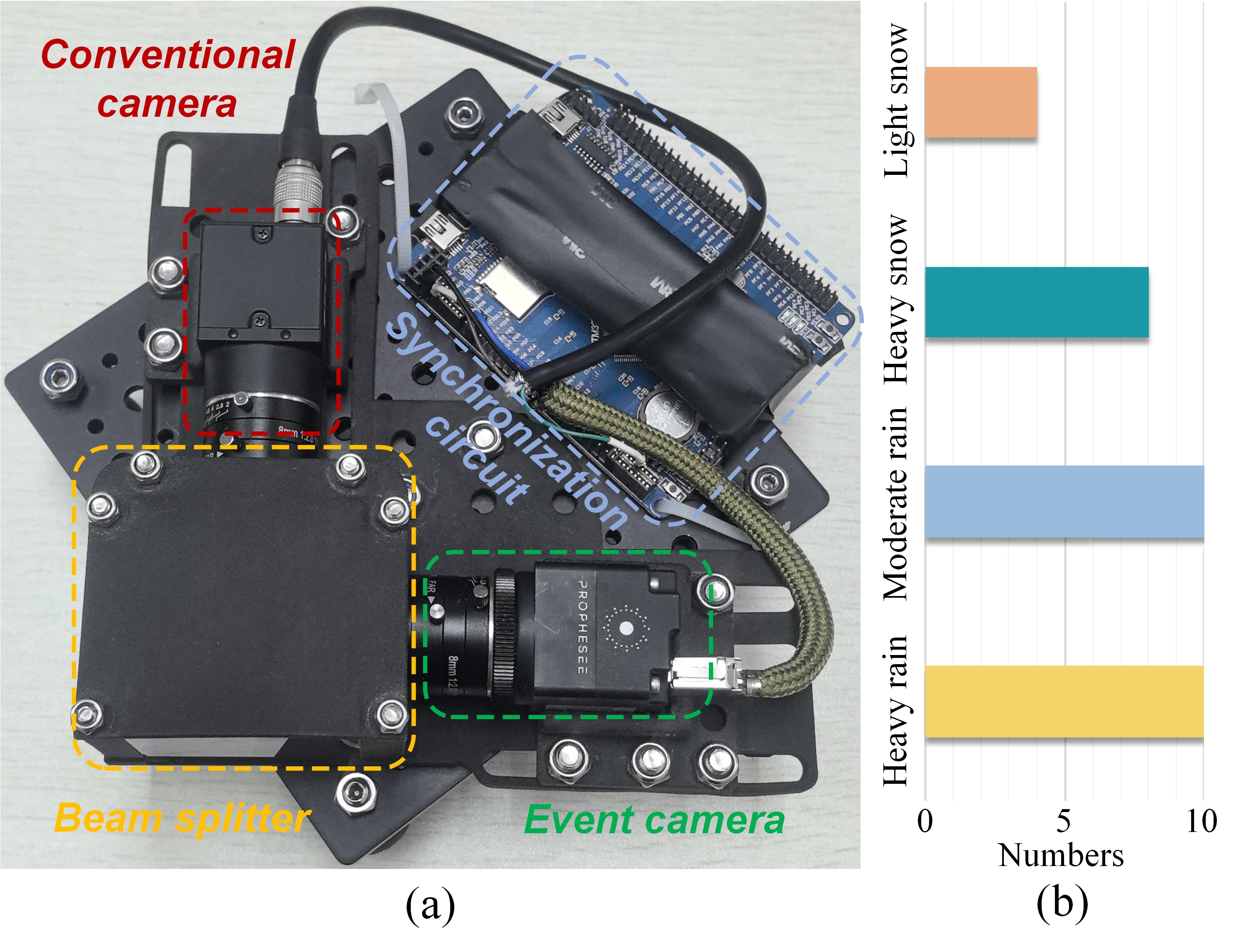}
		\caption{Hybrid data collection device and hybrid dataset statistics. (a) The implementation of our hybrid data collection device. (b) Distribution of our hybrid dataset.}
		\label{fig:fig_add1}
	\end{figure}
	
	\begin{table*}[t]
		\setlength{\abovecaptionskip}{5pt}
		\setlength{\belowcaptionskip}{0.25cm}
		\centering
		\captionsetup{justification=centering,singlelinecheck=false}
		\caption{Quantitative comparison of disturbance-event perception on the artificial subset of the EventRain-27K dataset. The best and second-best results are highlighted.}
		\renewcommand{\arraystretch}{1.15}
		\fontsize{8}{10}\selectfont
		\setlength{\tabcolsep}{10pt}  
		
		\begin{tabular}{@{}l*{12}{c}@{}}
			\toprule
			Intensity & \multicolumn{3}{c}{Light Intensity} & \multicolumn{3}{c}{Moderate Intensity} & 
			\multicolumn{3}{c}{Heavy Intensity} & \multicolumn{3}{c}{Torrential Intensity} \\
			\cmidrule(lr){2-4} \cmidrule(lr){5-7} \cmidrule(lr){8-10} \cmidrule(lr){11-13}
			Metrics & DPA & BPA & Ave. & DPA & BPA & Ave. & 
			DPA & BPA & Ave. & DPA & BPA & Ave. \\
			\midrule
			RANSAC~\cite{chum2003locally} & 0.957 & 0.971 & 0.964 & 0.912 & 0.976 & 0.944 & 0.840 & 0.989 & 0.915 & 0.761 & 0.973 & 0.867 \\
			EDNCNN \cite{baldwin2020event} & 0.981 & 0.980 & 0.981 & 0.959 & 0.977 & 0.968 & 0.920 & 0.936 & 0.928 & 0.901 & 0.876 & 0.889 \\
			AEDNet \cite{fang2022aednet} & 0.969 & 0.966 & 0.968 & 0.922 & 0.865 & 0.894 & 0.897 & 0.734 & 0.816 & 0.873 & 0.694 & 0.784 \\
			DTSNN \cite{duan2024led} & 0.989 & 0.983 & 0.986 & 0.965 & 0.972 & 0.969 & 0.925 & 0.929 & 0.927 & 0.891 & 0.885 & 0.888 \\
			EDformer \cite{jiang2024edformer} & 0.975 & 0.974 & 0.975 & 0.934 & 0.911 & 0.923 & 0.906 & 0.899 & 0.903 & 0.842 & 0.851 & 0.847 \\
			EV-UAV~\cite{chen2025event} & 0.986 & 0.982 & 0.984 & 0.969 & 0.959 & 0.964 & 0.938 & 0.926 & 0.932 & 0.887 & 0.893 & 0.890 \\
			PRE-Mamba \cite{ruan2025pre} & \underline{0.992} & \textbf{0.990} & \underline{0.991} & \underline{0.974} & \textbf{0.984} & \textbf{0.979} & \textbf{0.947} & \textbf{0.945} & \textbf{0.946} & \underline{0.903} & \underline{0.899} & \underline{0.901} \\
			DPM & \textbf{0.995} & \underline{0.989} & \textbf{0.992} & \textbf{0.977} & \underline{0.979} & \underline{0.978} & \underline{0.945} & \underline{0.943} & \underline{0.944} & \textbf{0.906} & \textbf{0.902} & \textbf{0.904} \\
			\bottomrule
		\end{tabular}
		\label{tab:tab_eventrain}
	\end{table*}
	
	\noindent\textbf{EDA layer}. 
	However, the receptive field constrained by the sliding window size remains insufficient for reconstructing large-scale structural corruptions, despite interactions among adjacent windows. To address this, we must transcend the fixed window sizes and build correlations between masked degraded locations and informative non-masked locations over a broader spatial range. For this purpose, inspired by the concept of  deformable attention \cite{zhu2020deformable,xia2022vision}, we further explore how to construct a cross-region correlated attention mechanism between non-degraded and degraded regions.
	
	\begin{figure}[t]
	\setlength{\abovecaptionskip}{5pt}
	\setlength{\belowcaptionskip}{-0.25cm}
	\centering
	\includegraphics[width=0.8\linewidth,height=5.2cm]{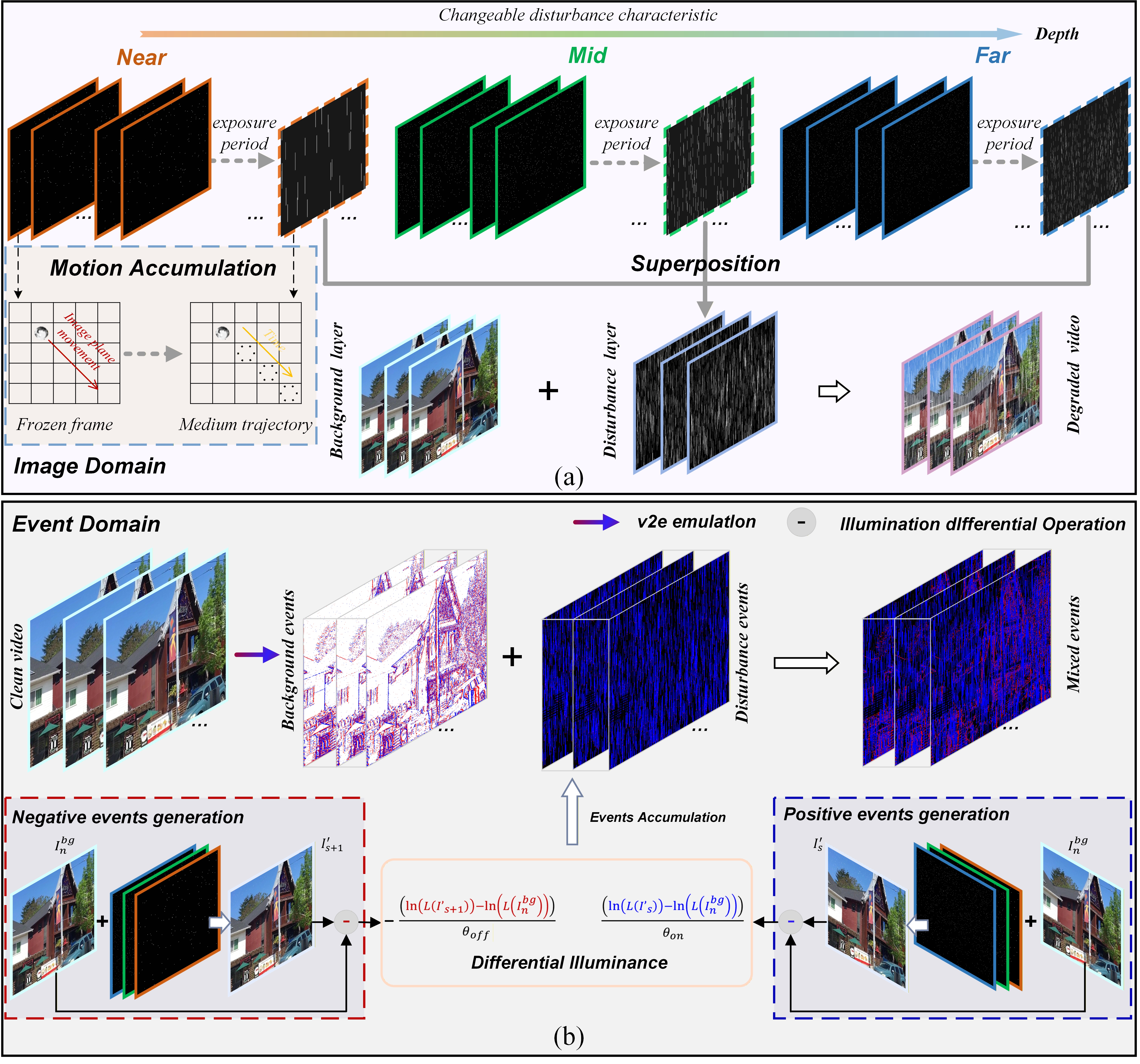}
	\caption{Construction pipeline of our simulated hybrid bimodal dataset. (a) Image-domain degradation via motion accumulation of disturbance media during exposure. (b) Event-domain disturbance event generation via pixel-level motion-induced illuminance differences.}
	\label{fig:fig_add2}
	\end{figure}
	
	On the one hand, we argue that background events often reflect the motion information within a region. In non-event regions, where no spatiotemporal gradients or disturbance gradients are generated, information can be preferentially propagated ``in place''. Conversely, in event regions, background events indicate local displacement. Thus, we can incorporate background events $E_{\mathrm{bg}}^t$ to assist in the generation of the offset:
	\begin{equation}
		\setlength{\abovedisplayskip}{5pt}
		\setlength{\belowdisplayskip}{5pt}
		\Delta p=\phi_{\mathrm{offset}}(q~,~E_{\mathrm{bg}}^t) ,
		\label{eq:delta_q}
	\end{equation}
	where $q = x_{\text{out}} \cdot W_q$ denotes the query tokens projected from the feature tensor $x_{\text{out}}$ (the output of the previous STA layer) via projection matrix $W_q$, and $\phi_{\text{offset}}(\cdot)$ is a lightweight 3D convolution sub-network. Here, $E_{\mathrm{bg}}^t$ does not independently determine the sampling offsets; instead, it provides auxiliary event-distribution cues to the offset predictor.
			
	On the other hand, to make the network focus more on restoring the masked regions, we utilize disturbance-region events $E_{\mathrm{dis}}^t$ to further modulate the query $q$ by slightly increasing its weight, which can be described as:
	\begin{equation}
		\setlength{\abovedisplayskip}{5pt}
		\setlength{\belowdisplayskip}{5pt}
		q_{0} = q \odot (1 + \alpha \cdot S(E_{\mathrm{dis}}^t)) ,
		\label{eq:q_0}
	\end{equation}
	where $S(\cdot)$ is the sigmoid function and $\alpha$ controls the modulation strength. This operation introduces only an additional bounded modulation term, while the frame-derived query $q$ remains the principal component.
	Here, the background events and disturbance events originate from:
		\begin{equation}
			\small
			E_{\mathrm{bg}}^t=(1-B_d^t)\odot E_{\mathrm{cnt}}^t,
			\qquad
			E_{\mathrm{dis}}^t=B_d^t\odot E_{\mathrm{cnt}}^t.
		\end{equation}
	Accordingly, we construct a spatiotemporally correlated attention across multiple frames, with a particular focus on the relationship between clear and degraded regions. Specifically, the key and value features are sampled at the locations of deformed points as follows:
	\begin{equation}
		\setlength{\abovedisplayskip}{5pt}
		\setlength{\belowdisplayskip}{5pt}
		\begin{aligned}
			& \tilde{k} = \tilde{x} \cdot W_k \,\, ,\,\, \tilde{v} = \tilde{x} \cdot W_v ,\\
			& with \,\, \tilde{x} = \varphi({x_{out} \,\,,\,\, p+\triangle_{p}}) ,
		\end{aligned}
		\label{eq:kv}
	\end{equation}
	where $\tilde{k}$ and $\tilde{v}$ represent the deformed key and value embeddings with the respective projection matrices $W_{k}$ and $W_{v}$, $\tilde{x}$ denotes the deformed sampled feature tensor, and $p \in \mathbb{R}^{H_G \times W_G \times 2}$
	is a uniform grid of points (where $H_G$ and $W_G$ stand for the spatial height and width of the grid, respectively), and $\varphi(\cdot)$ means the bilinear interpolation sampling function. Following the multi-head self-attention (MHSA) formulation, the output of an attention head is computed as: 
	\begin{equation}
		\setlength{\abovedisplayskip}{5pt}%
		\setlength{\belowdisplayskip}{5pt}%
		z_{(m)} \;=\; \operatorname{Softmax}\!\Biggl(
		q_{0(m)}\,\tilde{k}_{(m)}^{\top} / \sqrt{d} \;+ \boldsymbol{\mathcal{F}}\bigl(R\bigr)
		\Biggr)\,\tilde{v}_{(m)} ,
		\label{eq:z}
	\end{equation}
	where $z_{(m)}$ is the attention output feature of the m-th frame, $q_{0(m)}$, $\tilde{k}_{(m)}$ and $\tilde{v}_{(m)}$ represent the query, deformed key, and deformed value features of the m-th frame, respectively, $\boldsymbol{\mathcal{F}}(R)$ denotes the spatiotemporal position embedding with relative position offsets $R$, and $d$ is the channel dimension. 
	
	\begin{figure*}[htbp]
		\setlength{\abovecaptionskip}{5pt}
		\setlength{\belowcaptionskip}{-0.25cm}
		\centering
		\includegraphics[width=0.9\linewidth,height=5cm]{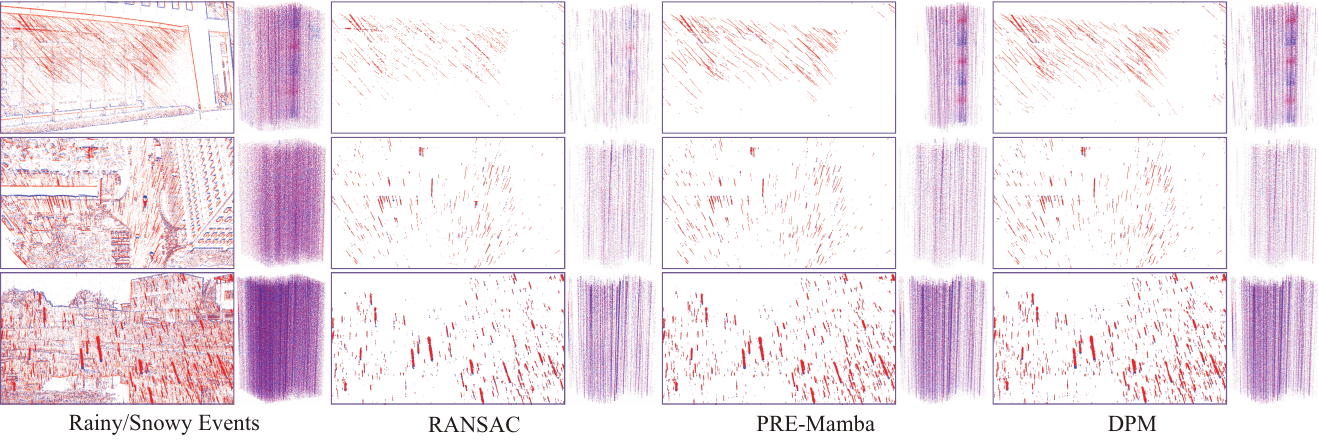}
		\caption{The visualized examples show that DPM extracts relatively complete disturbance trajectories from the mixed event streams. The motion trajectories of these disturbance events form thin tubular structures in the spatiotemporal domain.}
		\label{fig:fig_6_add}
	\end{figure*}	
	
	\begin{figure*}[htbp]
		\setlength{\abovecaptionskip}{5pt}
		\setlength{\belowcaptionskip}{-0.25cm}
		\centering
		\includegraphics[width=\linewidth]{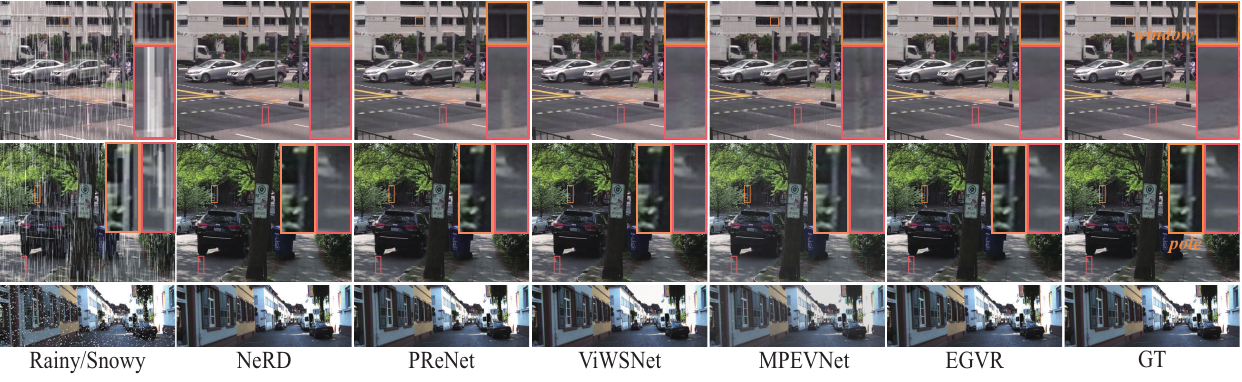}
		\caption{Visual comparisons on our simulated SD2AW dataset. In comparison to SOTA methods, EGVR leverages event-based disturbance masks to achieve more effective removal of rain and snow disturbances while simultaneously preserving structural details. Best viewed with zoom.}
		\label{fig:fig_5}
	\end{figure*}
	
	\begin{table*}[t]
		\setlength{\abovecaptionskip}{5pt}
		\setlength{\belowcaptionskip}{0.25cm}
		\centering
		\captionsetup{justification=centering,singlelinecheck=false}
		\caption{Quantitative comparison of degraded video restoration on the simulated SD2AW dataset. The first row represents the deraining results, and the second row represents the desnowing results. Three reddish colors are used to highlight the best results of the three method categories for deraining, while bluish colors are used for desnowing.}
		\renewcommand{\arraystretch}{1.15}
		\fontsize{6.6}{7.2}\selectfont
		
		\newcommand{\gbs}{\textcolor{green}{\textbackslash}}
		
		\setlength{\tabcolsep}{6.95pt}
		
		\begin{tabularx}{\textwidth}{@{}l*{18}{>{\centering\arraybackslash}X}@{}}
			\cmidrule{1-8}
			\multicolumn{1}{c}{\multirow{4}{*}{\raisebox{-0.05cm}{Method types}}} & 
			\multicolumn{1}{c}{Datasets} & 
			\multicolumn{2}{c}{Adobe\hspace{6pt}} & 
			\multicolumn{2}{c}{NTU\hspace{6pt}} & 
			\multicolumn{2}{c}{KITTI\hspace{6pt}} \\ 
			\cmidrule(lr){3-4} \cmidrule(lr){5-6} \cmidrule(lr){7-8} 
			\multicolumn{1}{c}{} & 
			\multicolumn{1}{c}{Metrics} &  
			\multicolumn{2}{c}{PSNR$\uparrow$ \gbs SSIM$\uparrow$ \gbs LPIPS$\downarrow$} & 
			\multicolumn{2}{c}{PSNR$\uparrow$ \gbs SSIM$\uparrow$ \gbs LPIPS$\downarrow$} & 
			\multicolumn{2}{c}{PSNR$\uparrow$ \gbs SSIM$\uparrow$ \gbs LPIPS$\downarrow$} \\
			\cmidrule(lr){3-4} \cmidrule(lr){5-6} \cmidrule(lr){7-8} 
			\multicolumn{1}{c}{} & 
			\multicolumn{1}{c}{Level} & 
			\multicolumn{1}{c}{Light} & \multicolumn{1}{c}{\hspace{4pt}Heavy} & 
			\multicolumn{1}{c}{Light} & \multicolumn{1}{c}{\hspace{4pt}Heavy} & 
			\multicolumn{1}{c}{Light} & \multicolumn{1}{c}{\hspace{4pt}Heavy} \\
			
			\cmidrule(lr){1-8}

			\multicolumn{1}{c}{\multirow{4}{*}{\raisebox{-1.3cm}{Image-based}}} & \multicolumn{1}{c}{\multirow{2}{*}{U-Former\cite{wang2022uformer}}} & 
			\multicolumn{1}{c}{\multirow{1}{*}{\raisebox{1.2pt}{43.32\gbs0.9964\gbs0.0062}}} & 
			\multicolumn{1}{c}{\multirow{1}{*}{\raisebox{1.2pt}{33.31\gbs0.9705\gbs0.0214}}} & 
			\multicolumn{1}{c}{\multirow{1}{*}{\raisebox{1.2pt}{43.42\gbs0.9951\gbs0.0043}}} & 
			\multicolumn{1}{c}{\multirow{1}{*}{\raisebox{1.2pt}{34.56\gbs0.9698\gbs0.0312}}} & 
			\multicolumn{1}{c}{\multirow{1}{*}{\raisebox{1.2pt}{46.40\gbs0.9980\gbs0.0010}}} & 
			\multicolumn{1}{c}{\multirow{1}{*}{\raisebox{1.2pt}{38.68\gbs0.9832\gbs0.0091}}} \\
			
			\multicolumn{1}{c}{}&\multicolumn{1}{c}{}& 
			\multicolumn{1}{c}{\multirow{1}{*}{\raisebox{-1.8pt}{38.49\gbs0.9873\gbs0.0080}}} & 
			\multicolumn{1}{c}{\multirow{1}{*}{\raisebox{-1.8pt}{35.98\gbs0.9780\gbs0.0124}}} & 
			\multicolumn{1}{c}{\multirow{1}{*}{\raisebox{-1.8pt}{39.55\gbs0.9880\gbs0.0075}}} & 
			\multicolumn{1}{c}{\multirow{1}{*}{\raisebox{-1.8pt}{37.29\gbs0.9796\gbs0.0129}}} & 
			\multicolumn{1}{c}{\multirow{1}{*}{\raisebox{-1.8pt}{38.15\gbs0.9878\gbs0.0055}}} & 
			\multicolumn{1}{c}{\multirow{1}{*}{\raisebox{-1.8pt}{34.55\gbs0.9726\gbs0.0125}}} \\
			
			\cmidrule(lr){2-8}
			\multicolumn{1}{c}{}&\multicolumn{1}{c}{\multirow{2}{*}{NeRD\cite{chen2024bidirectional}}} & 
			\multicolumn{1}{c}{\multirow{1}{*}{\raisebox{1.2pt}{46.18\gbs0.9947\gbs0.0026}}} & 
			\multicolumn{1}{c}{\multirow{1}{*}{\raisebox{1.2pt}{37.89\gbs0.9875\gbs0.0112}}} & 
			\multicolumn{1}{c}{\multirow{1}{*}{\raisebox{1.2pt}{44.95\gbs0.9959\gbs0.0031}}} & 
			\multicolumn{1}{c}{\multirow{1}{*}{\raisebox{1.2pt}{36.84\gbs0.9805\gbs0.0172}}} & 
			\multicolumn{1}{c}{\multirow{1}{*}{\raisebox{1.2pt}{49.44\gbs0.9996\gbs0.0009}}} & 
			\multicolumn{1}{c}{\multirow{1}{*}{\raisebox{1.2pt}{40.42\gbs0.9942\gbs0.0031}}} \\
			
			\multicolumn{1}{c}{}&\multicolumn{1}{c}{}& 
			\multicolumn{1}{c}{\multirow{1}{*}{\raisebox{-1.8pt}{40.73\gbs0.9903\gbs0.0055}}} & 
			\multicolumn{1}{c}{\multirow{1}{*}{\raisebox{-1.8pt}{38.21\gbs0.9839\gbs0.0096}}} & 
			\multicolumn{1}{c}{\multirow{1}{*}{\raisebox{-1.8pt}{40.30\gbs0.9880\gbs0.0082}}} & 
			\multicolumn{1}{c}{\multirow{1}{*}{\raisebox{-1.8pt}{38.04\gbs0.9810\gbs0.0133}}} & 
			\multicolumn{1}{c}{\multirow{1}{*}{\raisebox{-1.8pt}{\textbf{\textcolor{myblue1}{41.77}}\gbs\textbf{\textcolor{myblue1}{0.9921}}\gbs\textbf{\textcolor{myblue1}{0.0045}}}}} & 
			\multicolumn{1}{c}{\multirow{1}{*}{\raisebox{-1.8pt}{\textbf{\textcolor{myblue1}{37.96}}\gbs\textbf{\textcolor{myblue1}{0.9814}}\gbs\textbf{\textcolor{myblue1}{0.0107}}}}} \\
			
			\cmidrule(lr){2-8}
			\multicolumn{1}{c}{}&\multicolumn{1}{c}{\multirow{2}{*}{DDMSNet\cite{zhang2021deep}}} & 
			\multicolumn{1}{c}{\multirow{1}{*}{\raisebox{1.2pt}{48.33\gbs0.9909\gbs0.0009}}} & 
			\multicolumn{1}{c}{\multirow{1}{*}{\raisebox{1.2pt}{41.11\gbs0.9984\gbs0.0058}}} & 
			\multicolumn{1}{c}{\multirow{1}{*}{\raisebox{1.2pt}{46.81\gbs0.9978\gbs0.0015}}} & 
			\multicolumn{1}{c}{\multirow{1}{*}{\raisebox{1.2pt}{40.19\gbs0.9896\gbs0.0082}}} & 
			\multicolumn{1}{c}{\multirow{1}{*}{\raisebox{1.2pt}{48.41\gbs0.9984\gbs0.0008}}} & 
			\multicolumn{1}{c}{\multirow{1}{*}{\raisebox{1.2pt}{45.25\gbs0.9967\gbs0.0017}}} \\
			
			\multicolumn{1}{c}{}&\multicolumn{1}{c}{}& 
			\multicolumn{1}{c}{\multirow{1}{*}{\raisebox{-1.8pt}{41.14\gbs0.9925\gbs0.0048}}} & 
			\multicolumn{1}{c}{\multirow{1}{*}{\raisebox{-1.8pt}{38.59\gbs0.9868\gbs0.0084}}} & 
			\multicolumn{1}{c}{\multirow{1}{*}{\raisebox{-1.8pt}{41.99\gbs0.9925\gbs0.0041}}} & 
			\multicolumn{1}{c}{\multirow{1}{*}{\raisebox{-1.8pt}{39.54\gbs0.9870\gbs0.0072}}} & 
			\multicolumn{1}{c}{\multirow{1}{*}{\raisebox{-1.8pt}{40.34\gbs0.9904\gbs0.0054}}} & 
			\multicolumn{1}{c}{\multirow{1}{*}{\raisebox{-1.8pt}{36.80\gbs0.9784\gbs0.0122}}} \\
			
			\cmidrule(lr){2-8}
			\multicolumn{1}{c}{}&\multicolumn{1}{c}{\multirow{2}{*}{MB-V2\cite{jin2025mb}}} & 
			\multicolumn{1}{c}{\multirow{1}{*}{\raisebox{1.2pt}{\textbf{\textcolor{myred1}{49.64}}\gbs\textbf{\textcolor{myred1}{0.9995}}\gbs\textbf{\textcolor{myred1}{0.0002}}}}} & 
			\multicolumn{1}{c}{\multirow{1}{*}{\raisebox{1.2pt}{\textbf{\textcolor{myred1}{43.16}}\gbs\textbf{\textcolor{myred1}{0.9985}}\gbs\textbf{\textcolor{myred1}{0.0009}}}}} & 
			\multicolumn{1}{c}{\multirow{1}{*}{\raisebox{1.2pt}{\textbf{\textcolor{myred1}{47.74}}\gbs\textbf{\textcolor{myred1}{0.9993}}\gbs\textbf{\textcolor{myred1}{0.0004}}}}} & 
			\multicolumn{1}{c}{\multirow{1}{*}{\raisebox{1.2pt}{\textbf{\textcolor{myred1}{41.60}}\gbs\textbf{\textcolor{myred1}{0.9933}}\gbs\textbf{\textcolor{myred1}{0.0043}}}}} & 
			\multicolumn{1}{c}{\multirow{1}{*}{\raisebox{1.2pt}{\textbf{\textcolor{myred1}{49.68}}\gbs\textbf{\textcolor{myred1}{0.9996}}\gbs\textbf{\textcolor{myred1}{0.0002}}}}} & 
			\multicolumn{1}{c}{\multirow{1}{*}{\raisebox{1.2pt}{\textbf{\textcolor{myred1}{46.16}}\gbs\textbf{\textcolor{myred1}{0.9985}}\gbs\textbf{\textcolor{myred1}{0.0009}}}}} \\
			
			\multicolumn{1}{c}{}&\multicolumn{1}{c}{}& 
			\multicolumn{1}{c}{\multirow{1}{*}{\raisebox{-1.8pt}{\textbf{\textcolor{myblue1}{42.13}}\gbs\textbf{\textcolor{myblue1}{0.9940}}\gbs\textbf{\textcolor{myblue1}{0.0040}}}}} & 
			\multicolumn{1}{c}{\multirow{1}{*}{\raisebox{-1.8pt}{\textbf{\textcolor{myblue1}{39.40}}\gbs\textbf{\textcolor{myblue1}{0.9891}}\gbs0.0072}}} & 
			\multicolumn{1}{c}{\multirow{1}{*}{\raisebox{-1.8pt}{\textbf{\textcolor{myblue1}{43.05}}\gbs\textbf{\textcolor{myblue1}{0.9939}}\gbs\textbf{\textcolor{myblue1}{0.0034}}}}} & 
			\multicolumn{1}{c}{\multirow{1}{*}{\raisebox{-1.8pt}{\textbf{\textcolor{myblue1}{40.40}}\gbs\textbf{\textcolor{myblue1}{0.9890}}\gbs0.0061}}} & 
			\multicolumn{1}{c}{\multirow{1}{*}{\raisebox{-1.8pt}{40.94\gbs0.9915\gbs0.0049}}} & 
			\multicolumn{1}{c}{\multirow{1}{*}{\raisebox{-1.8pt}{37.23\gbs0.9803\gbs0.0116}}} \\
			
			\specialrule{1.0pt}{2.5pt}{2.5pt}

			\multicolumn{1}{c}{\multirow{10}{*}{\raisebox{-1.3cm}{Video-based}}} & \multicolumn{1}{c}{\multirow{2}{*}{SLDNet\cite{yang2020self}}} & 
			\multicolumn{1}{c}{\multirow{1}{*}{\raisebox{1.2pt}{31.27\gbs0.9212\gbs0.0958}}} & 
			\multicolumn{1}{c}{\multirow{1}{*}{\raisebox{1.2pt}{28.35\gbs0.8996\gbs0.1349}}} & 
			\multicolumn{1}{c}{\multirow{1}{*}{\raisebox{1.2pt}{31.97\gbs0.9415\gbs0.1316}}} & 
			\multicolumn{1}{c}{\multirow{1}{*}{\raisebox{1.2pt}{26.55\gbs0.8649\gbs0.1538}}} & 
			\multicolumn{1}{c}{\multirow{1}{*}{\raisebox{1.2pt}{30.83\gbs0.9319\gbs0.0934}}} & 
			\multicolumn{1}{c}{\multirow{1}{*}{\raisebox{1.2pt}{28.49\gbs0.8970\gbs0.1169}}} \\
			
			\multicolumn{1}{c}{}&\multicolumn{1}{c}{}& 
			\multicolumn{1}{c}{\multirow{1}{*}{\raisebox{-1.8pt}{30.05\gbs0.9289\gbs0.0842}}} & 
			\multicolumn{1}{c}{\multirow{1}{*}{\raisebox{-1.8pt}{27.49\gbs0.8891\gbs0.1536}}} & 
			\multicolumn{1}{c}{\multirow{1}{*}{\raisebox{-1.8pt}{30.04\gbs0.9328\gbs0.1153}}} & 
			\multicolumn{1}{c}{\multirow{1}{*}{\raisebox{-1.8pt}{28.27\gbs0.8728\gbs0.1530}}} & 
			\multicolumn{1}{c}{\multirow{1}{*}{\raisebox{-1.8pt}{31.19\gbs0.9237\gbs0.0938}}} & 
			\multicolumn{1}{c}{\multirow{1}{*}{\raisebox{-1.8pt}{26.71\gbs0.9043\gbs0.1721}}} \\
			
			\cmidrule(lr){2-8}
			\multicolumn{1}{c}{}&\multicolumn{1}{c}{\multirow{2}{*}{PReNet\cite{ren2019progressive}}} & 
			\multicolumn{1}{c}{\multirow{1}{*}{\raisebox{1.2pt}{38.98\gbs0.9836\gbs0.0093}}} & 
			\multicolumn{1}{c}{\multirow{1}{*}{\raisebox{1.2pt}{33.52\gbs0.9745\gbs0.0283}}} & 
			\multicolumn{1}{c}{\multirow{1}{*}{\raisebox{1.2pt}{37.67\gbs0.9779\gbs0.0124}}} & 
			\multicolumn{1}{c}{\multirow{1}{*}{\raisebox{1.2pt}{32.73\gbs0.9501\gbs0.0319}}} & 
			\multicolumn{1}{c}{\multirow{1}{*}{\raisebox{1.2pt}{41.63\gbs0.9899\gbs0.0057}}} & 
			\multicolumn{1}{c}{\multirow{1}{*}{\raisebox{1.2pt}{33.37\gbs0.9706\gbs0.0125}}} \\
			
			\multicolumn{1}{c}{}&\multicolumn{1}{c}{}& 
			\multicolumn{1}{c}{\multirow{1}{*}{\raisebox{-1.8pt}{\textbf{\textcolor{myblue2}{38.26}}\gbs0.9866\gbs0.0108}}} & 
			\multicolumn{1}{c}{\multirow{1}{*}{\raisebox{-1.8pt}{\textbf{\textcolor{myblue2}{36.09}}\gbs\textbf{\textcolor{myblue2}{0.9787}}\gbs0.0172}}} & 
			\multicolumn{1}{c}{\multirow{1}{*}{\raisebox{-1.8pt}{35.22\gbs0.9799\gbs0.0290}}} & 
			\multicolumn{1}{c}{\multirow{1}{*}{\raisebox{-1.8pt}{33.64\gbs0.9700\gbs0.0391}}} & 
			\multicolumn{1}{c}{\multirow{1}{*}{\raisebox{-1.8pt}{37.88\gbs0.9856\gbs\textbf{\textcolor{myblue2}{0.0092}}}}} & 
			\multicolumn{1}{c}{\multirow{1}{*}{\raisebox{-1.8pt}{34.44\gbs0.9687\gbs0.0204}}} \\
			
			\cmidrule(lr){2-8}
			\multicolumn{1}{c}{}&\multicolumn{1}{c}{\multirow{2}{*}{S2VD\cite{yue2021semi}}} & 
			\multicolumn{1}{c}{\multirow{1}{*}{\raisebox{1.2pt}{34.56\gbs0.9654\gbs0.0215}}} & 
			\multicolumn{1}{c}{\multirow{1}{*}{\raisebox{1.2pt}{31.19\gbs0.9591\gbs0.0768}}} & 
			\multicolumn{1}{c}{\multirow{1}{*}{\raisebox{1.2pt}{36.89\gbs0.9698\gbs0.0178}}} & 
			\multicolumn{1}{c}{\multirow{1}{*}{\raisebox{1.2pt}{30.53\gbs0.9372\gbs0.0948}}} & 
			\multicolumn{1}{c}{\multirow{1}{*}{\raisebox{1.2pt}{40.07\gbs0.9821\gbs0.0038}}} & 
			\multicolumn{1}{c}{\multirow{1}{*}{\raisebox{1.2pt}{37.23\gbs0.9784\gbs0.0116}}} \\
			
			\multicolumn{1}{c}{}&\multicolumn{1}{c}{}& 
			\multicolumn{1}{c}{\multirow{1}{*}{\raisebox{-1.8pt}{36.94\gbs0.9793\gbs0.0203}}} & 
			\multicolumn{1}{c}{\multirow{1}{*}{\raisebox{-1.8pt}{34.07\gbs0.9624\gbs0.0292}}} & 
			\multicolumn{1}{c}{\multirow{1}{*}{\raisebox{-1.8pt}{36.57\gbs\textbf{\textcolor{myblue2}{0.9814}}\gbs0.0231}}} & 
			\multicolumn{1}{c}{\multirow{1}{*}{\raisebox{-1.8pt}{34.27\gbs0.9660\gbs0.0403}}} & 
			\multicolumn{1}{c}{\multirow{1}{*}{\raisebox{-1.8pt}{38.00\gbs\textbf{\textcolor{myblue2}{0.9894}}\gbs0.0131}}} & 
			\multicolumn{1}{c}{\multirow{1}{*}{\raisebox{-1.8pt}{34.14\gbs0.9547\gbs0.0305}}} \\
			
			\cmidrule(lr){2-8}
			\multicolumn{1}{c}{}&\multicolumn{1}{c}{\multirow{2}{*}{ViWSNet\cite{yang2023video}}} & 
			\multicolumn{1}{c}{\multirow{1}{*}{\raisebox{1.2pt}{\textbf{\textcolor{myred2}{41.04}}\gbs\textbf{\textcolor{myred2}{0.9906}}\gbs\textbf{\textcolor{myred2}{0.0067}}}}} & 
			\multicolumn{1}{c}{\multirow{1}{*}{\raisebox{1.2pt}{\textbf{\textcolor{myred2}{35.63}}\gbs\textbf{\textcolor{myred2}{0.9792}}\gbs\textbf{\textcolor{myred2}{0.0139}}}}} & 
			\multicolumn{1}{c}{\multirow{1}{*}{\raisebox{1.2pt}{\textbf{\textcolor{myred2}{39.09}}\gbs\textbf{\textcolor{myred2}{0.9768}}\gbs\textbf{\textcolor{myred2}{0.0105}}}}} & 
			\multicolumn{1}{c}{\multirow{1}{*}{\raisebox{1.2pt}{\textbf{\textcolor{myred2}{35.09}}\gbs0.9668\gbs\textbf{\textcolor{myred2}{0.0280}}}}} & 
			\multicolumn{1}{c}{\multirow{1}{*}{\raisebox{1.2pt}{\textbf{\textcolor{myred2}{43.77}}\gbs\textbf{\textcolor{myred2}{0.9917}}\gbs\textbf{\textcolor{myred2}{0.0018}}}}} & 
			\multicolumn{1}{c}{\multirow{1}{*}{\raisebox{1.2pt}{\textbf{\textcolor{myred2}{37.92}}\gbs\textbf{\textcolor{myred2}{0.9817}}\gbs\textbf{\textcolor{myred2}{0.0072}}}}} \\
			
			\multicolumn{1}{c}{}&\multicolumn{1}{c}{}& 
			\multicolumn{1}{c}{\multirow{1}{*}{\raisebox{-1.8pt}{37.69\gbs0.9750\gbs0.0124}}} & 
			\multicolumn{1}{c}{\multirow{1}{*}{\raisebox{-1.8pt}{34.62\gbs0.9631\gbs0.0198}}} & 
			\multicolumn{1}{c}{\multirow{1}{*}{\raisebox{-1.8pt}{\textbf{\textcolor{myblue2}{38.41}}\gbs0.9798\gbs\textbf{\textcolor{myblue2}{0.0149}}}}} & 
			\multicolumn{1}{c}{\multirow{1}{*}{\raisebox{-1.8pt}{32.34\gbs0.9520\gbs0.0388}}} & 
			\multicolumn{1}{c}{\multirow{1}{*}{\raisebox{-1.8pt}{33.28\gbs0.9606\gbs0.0156}}} & 
			\multicolumn{1}{c}{\multirow{1}{*}{\raisebox{-1.8pt}{31.14\gbs0.9315\gbs0.0300}}} \\
			
			\cmidrule(lr){2-8}
			\multicolumn{1}{c}{}&\multicolumn{1}{c}{\multirow{2}{*}{VRT\cite{liang2024vrt}}} & 
			\multicolumn{1}{c}{\multirow{1}{*}{\raisebox{1.2pt}{40.89\gbs0.9895\gbs0.0081}}} & 
			\multicolumn{1}{c}{\multirow{1}{*}{\raisebox{1.2pt}{34.26\gbs0.9748\gbs0.0143}}} & 
			\multicolumn{1}{c}{\multirow{1}{*}{\raisebox{1.2pt}{38.76\gbs0.9784\gbs0.0131}}} & 
			\multicolumn{1}{c}{\multirow{1}{*}{\raisebox{1.2pt}{34.01\gbs\textbf{\textcolor{myred2}{0.9788}}\gbs0.0304}}} & 
			\multicolumn{1}{c}{\multirow{1}{*}{\raisebox{1.2pt}{42.66\gbs0.9906\gbs0.0032}}} & 
			\multicolumn{1}{c}{\multirow{1}{*}{\raisebox{1.2pt}{36.32\gbs0.9726\gbs0.0081}}} \\
			
			\multicolumn{1}{c}{}&\multicolumn{1}{c}{}& 
			\multicolumn{1}{c}{\multirow{1}{*}{\raisebox{-1.8pt}{37.72\gbs\textbf{\textcolor{myblue2}{0.9893}}\gbs\textbf{\textcolor{myblue2}{0.0093}}}}} & 
			\multicolumn{1}{c}{\multirow{1}{*}{\raisebox{-1.8pt}{33.54\gbs0.9696\gbs\textbf{\textcolor{myblue2}{0.0162}}}}} & 
			\multicolumn{1}{c}{\multirow{1}{*}{\raisebox{-1.8pt}{37.32\gbs0.9782\gbs0.0153}}} & 
			\multicolumn{1}{c}{\multirow{1}{*}{\raisebox{-1.8pt}{\textbf{\textcolor{myblue2}{35.11}}\gbs\textbf{\textcolor{myblue2}{0.9713}}\gbs\textbf{\textcolor{myblue2}{0.0124}}}}} & 
			\multicolumn{1}{c}{\multirow{1}{*}{\raisebox{-1.8pt}{\textbf{\textcolor{myblue2}{39.25}}\gbs0.9884\gbs0.0121}}} & 
			\multicolumn{1}{c}{\multirow{1}{*}{\raisebox{-1.8pt}{\textbf{\textcolor{myblue2}{35.82}}\gbs\textbf{\textcolor{myblue2}{0.9809}}\gbs\textbf{\textcolor{myblue2}{0.0156}}}}} \\
			
			\cmidrule(lr){2-8}
			\multicolumn{1}{c}{}&\multicolumn{1}{c}{\multirow{2}{*}{ESTINet\cite{zhang2023enhanced}}} & 
			\multicolumn{1}{c}{\multirow{1}{*}{\raisebox{1.2pt}{39.79\gbs0.9832\gbs0.0252}}} & 
			\multicolumn{1}{c}{\multirow{1}{*}{\raisebox{1.2pt}{31.72\gbs0.9233\gbs0.1132}}} & 
			\multicolumn{1}{c}{\multirow{1}{*}{\raisebox{1.2pt}{\textbf{\textcolor{myred2}{39.85}}\gbs\textbf{\textcolor{myred2}{0.9822}}\gbs0.0328}}} & 
			\multicolumn{1}{c}{\multirow{1}{*}{\raisebox{1.2pt}{32.23\gbs0.9234\gbs0.1187}}} & 
			\multicolumn{1}{c}{\multirow{1}{*}{\raisebox{1.2pt}{\textbf{\textcolor{myred2}{41.18}}\gbs\textbf{\textcolor{myred2}{0.9840}}\gbs0.0305}}} & 
			\multicolumn{1}{c}{\multirow{1}{*}{\raisebox{1.2pt}{32.23\gbs0.9235\gbs0.1187}}} \\
			
			\multicolumn{1}{c}{}&\multicolumn{1}{c}{}& 
			\multicolumn{1}{c}{\multirow{1}{*}{\raisebox{-1.8pt}{33.38\gbs0.9553\gbs0.0451}}} & 
			\multicolumn{1}{c}{\multirow{1}{*}{\raisebox{-1.8pt}{31.79\gbs0.9315\gbs0.0660}}} & 
			\multicolumn{1}{c}{\multirow{1}{*}{\raisebox{-1.8pt}{35.79\gbs0.9655\gbs0.0490}}} & 
			\multicolumn{1}{c}{\multirow{1}{*}{\raisebox{-1.8pt}{34.04\gbs0.9462\gbs0.0680}}} & 
			\multicolumn{1}{c}{\multirow{1}{*}{\raisebox{-1.8pt}{35.35\gbs0.9627\gbs0.0449}}} & 
			\multicolumn{1}{c}{\multirow{1}{*}{\raisebox{-1.8pt}{32.49\gbs0.9236\gbs0.0774}}} \\

			\specialrule{1.0pt}{2.5pt}{2.5pt}

			\multicolumn{1}{c}{\multirow{6}{*}{\raisebox{-0.3cm}{Hybrid-based}}} & \multicolumn{1}{c}{\multirow{2}{*}{UDENet\cite{wang2023unsupervised}}} & 
			\multicolumn{1}{c}{\multirow{1}{*}{\raisebox{1.2pt}{32.50\gbs0.9552\gbs0.0716}}} & 
			\multicolumn{1}{c}{\multirow{1}{*}{\raisebox{1.2pt}{30.15\gbs0.9396\gbs0.0825}}} & 
			\multicolumn{1}{c}{\multirow{1}{*}{\raisebox{1.2pt}{34.39\gbs0.9377\gbs0.0647}}} & 
			\multicolumn{1}{c}{\multirow{1}{*}{\raisebox{1.2pt}{28.78\gbs0.9154\gbs0.1397}}} & 
			\multicolumn{1}{c}{\multirow{1}{*}{\raisebox{1.2pt}{36.96\gbs0.9482\gbs0.0283}}} & 
			\multicolumn{1}{c}{\multirow{1}{*}{\raisebox{1.2pt}{34.78\gbs0.9463\gbs0.0647}}} \\
			
			\multicolumn{1}{c}{}&\multicolumn{1}{c}{}& 
			\multicolumn{1}{c}{\multirow{1}{*}{\raisebox{-1.8pt}{34.08\gbs0.9621\gbs0.0327}}} & 
			\multicolumn{1}{c}{\multirow{1}{*}{\raisebox{-1.8pt}{31.02\gbs0.9212\gbs0.0835}}} & 
			\multicolumn{1}{c}{\multirow{1}{*}{\raisebox{-1.8pt}{31.08\gbs0.9361\gbs0.1240}}} & 
			\multicolumn{1}{c}{\multirow{1}{*}{\raisebox{-1.8pt}{30.72\gbs0.9506\gbs0.0805}}} & 
			\multicolumn{1}{c}{\multirow{1}{*}{\raisebox{-1.8pt}{35.18\gbs0.9517\gbs0.0356}}} & 
			\multicolumn{1}{c}{\multirow{1}{*}{\raisebox{-1.8pt}{30.74\gbs0.9273\gbs0.0830}}} \\
			
			\cmidrule(lr){2-8}
			\multicolumn{1}{c}{}&\multicolumn{1}{c}{\multirow{2}{*}{MPEVNet\cite{sun2023event}}} & 
			\multicolumn{1}{c}{\multirow{1}{*}{\raisebox{1.2pt}{39.83\gbs0.9894\gbs0.0083}}} & 
			\multicolumn{1}{c}{\multirow{1}{*}{\raisebox{1.2pt}{34.44\gbs0.9709\gbs0.0178}}} & 
			\multicolumn{1}{c}{\multirow{1}{*}{\raisebox{1.2pt}{40.12\gbs0.9906\gbs0.0117}}} & 
			\multicolumn{1}{c}{\multirow{1}{*}{\raisebox{1.2pt}{33.94\gbs0.9667\gbs0.0306}}} & 
			\multicolumn{1}{c}{\multirow{1}{*}{\raisebox{1.2pt}{42.99\gbs0.9903\gbs0.0086}}} & 
			\multicolumn{1}{c}{\multirow{1}{*}{\raisebox{1.2pt}{30.49\gbs0.9801\gbs0.0139}}} \\
			
			\multicolumn{1}{c}{}&\multicolumn{1}{c}{}& 
			\multicolumn{1}{c}{\multirow{1}{*}{\raisebox{-1.8pt}{38.49\gbs0.9838\gbs0.0094}}} & 
			\multicolumn{1}{c}{\multirow{1}{*}{\raisebox{-1.8pt}{36.28\gbs0.9794\gbs0.0139}}} & 
			\multicolumn{1}{c}{\multirow{1}{*}{\raisebox{-1.8pt}{37.16\gbs0.9703\gbs0.0138}}} & 
			\multicolumn{1}{c}{\multirow{1}{*}{\raisebox{-1.8pt}{34.59\gbs0.9619\gbs0.0198}}} & 
			\multicolumn{1}{c}{\multirow{1}{*}{\raisebox{-1.8pt}{37.29\gbs0.9747\gbs0.0109}}} & 
			\multicolumn{1}{c}{\multirow{1}{*}{\raisebox{-1.8pt}{35.10\gbs0.9695\gbs0.0127}}} \\
			
			\cmidrule(lr){2-8}
			\multicolumn{1}{c}{}&\multicolumn{1}{c}{\multirow{2}{*}{\textbf{EGVR (Ours)}}} & 
			\multicolumn{1}{c}{\multirow{1}{*}{\raisebox{1.2pt}{\textbf{\textcolor{myred3}{44.28}}\gbs\textbf{\textcolor{myred3}{0.9941}}\gbs\textbf{\textcolor{myred3}{0.0032}}}}} & 
			\multicolumn{1}{c}{\multirow{1}{*}{\raisebox{1.2pt}{\textbf{\textcolor{myred3}{36.81}}\gbs\textbf{\textcolor{myred3}{0.9805}}\gbs\textbf{\textcolor{myred3}{0.0123}}}}} & 
			\multicolumn{1}{c}{\multirow{1}{*}{\raisebox{1.2pt}{\textbf{\textcolor{myred3}{44.83}}\gbs\textbf{\textcolor{myred3}{0.9962}}\gbs\textbf{\textcolor{myred3}{0.0052}}}}} & 
			\multicolumn{1}{c}{\multirow{1}{*}{\raisebox{1.2pt}{\textbf{\textcolor{myred3}{36.78}}\gbs\textbf{\textcolor{myred3}{0.9810}}\gbs\textbf{\textcolor{myred3}{0.0159}}}}} & 
			\multicolumn{1}{c}{\multirow{1}{*}{\raisebox{1.2pt}{\textbf{\textcolor{myred3}{47.11}}\gbs\textbf{\textcolor{myred3}{0.9983}}\gbs\textbf{\textcolor{myred3}{0.0018}}}}} & 
			\multicolumn{1}{c}{\multirow{1}{*}{\raisebox{1.2pt}{\textbf{\textcolor{myred3}{38.18}}\gbs\textbf{\textcolor{myred3}{0.9863}}\gbs\textbf{\textcolor{myred3}{0.0072}}}}} \\
			
			\multicolumn{1}{c}{}&\multicolumn{1}{c}{}& 
			\multicolumn{1}{c}{\multirow{1}{*}{\raisebox{-1.8pt}{\textbf{\textcolor{myblue3}{39.91}}\gbs\textbf{\textcolor{myblue3}{0.9890}}\gbs\textbf{\textcolor{myblue3}{0.0076}}}}} & 
			\multicolumn{1}{c}{\multirow{1}{*}{\raisebox{-1.8pt}{\textbf{\textcolor{myblue3}{37.73}}\gbs\textbf{\textcolor{myblue3}{0.9818}}\gbs\textbf{\textcolor{myblue3}{0.0091}}}}} & 
			\multicolumn{1}{c}{\multirow{1}{*}{\raisebox{-1.8pt}{\textbf{\textcolor{myblue3}{39.01}}\gbs\textbf{\textcolor{myblue3}{0.9860}}\gbs\textbf{\textcolor{myblue3}{0.0082}}}}} & 
			\multicolumn{1}{c}{\multirow{1}{*}{\raisebox{-1.8pt}{\textbf{\textcolor{myblue3}{37.36}}\gbs\textbf{\textcolor{myblue3}{0.9799}}\gbs\textbf{\textcolor{myblue3}{0.0117}}}}} & 
			\multicolumn{1}{c}{\multirow{1}{*}{\raisebox{-1.8pt}{\textbf{\textcolor{myblue3}{41.15}}\gbs\textbf{\textcolor{myblue3}{0.9934}}\gbs\textbf{\textcolor{myblue3}{0.0038}}}}} & 
			\multicolumn{1}{c}{\multirow{1}{*}{\raisebox{-1.8pt}{\textbf{\textcolor{myblue3}{39.07}}\gbs\textbf{\textcolor{myblue3}{0.9869}}\gbs\textbf{\textcolor{myblue3}{0.0081}}}}} \\
			
			\cmidrule{1-8}
		\end{tabularx}
		\label{tab:tab_1}
	\end{table*}
	
	\begin{figure*}[t]
		\setlength{\abovecaptionskip}{5pt}
		\setlength{\belowcaptionskip}{-0.25cm}
		\centering
		\includegraphics[width=\linewidth]{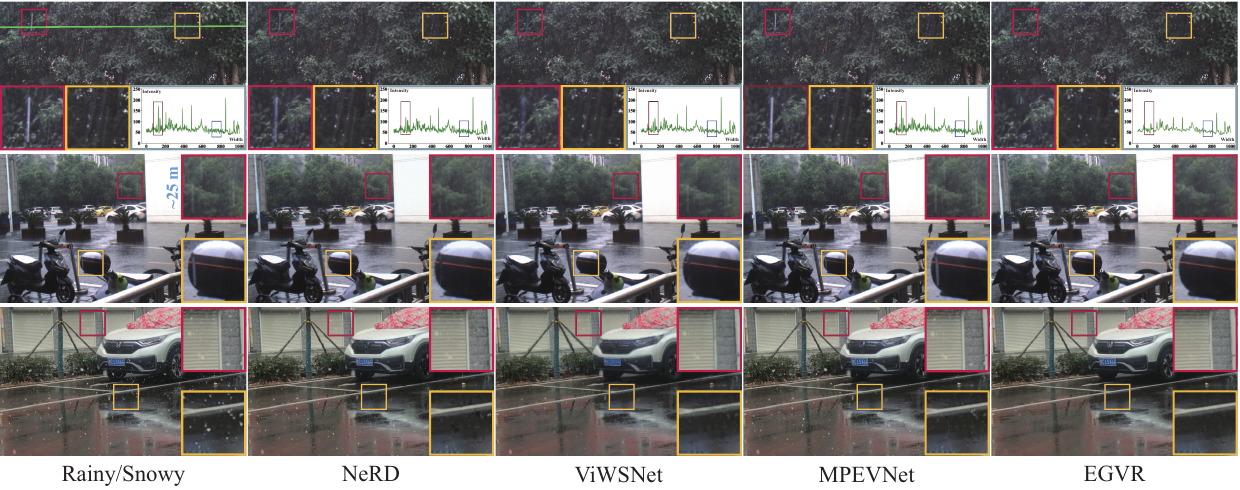}
		\caption{\textcolor{blue}{Qualitative comparisons on our label-free Real-world Hybrid Dataset under naturally occurring adverse weather. The examples illustrate the restoration behavior of different methods under real rain and snow. These visual comparisons provide qualitative evidence complementary to the no-reference evaluation in Table~\ref{tab:real_nr}.}}
		\label{fig:fig_6}
	\end{figure*}

	\begin{figure*}[t]
		\setlength{\abovecaptionskip}{5pt}
		\setlength{\belowcaptionskip}{-0.25cm}
		\centering
		\includegraphics[width=\linewidth]{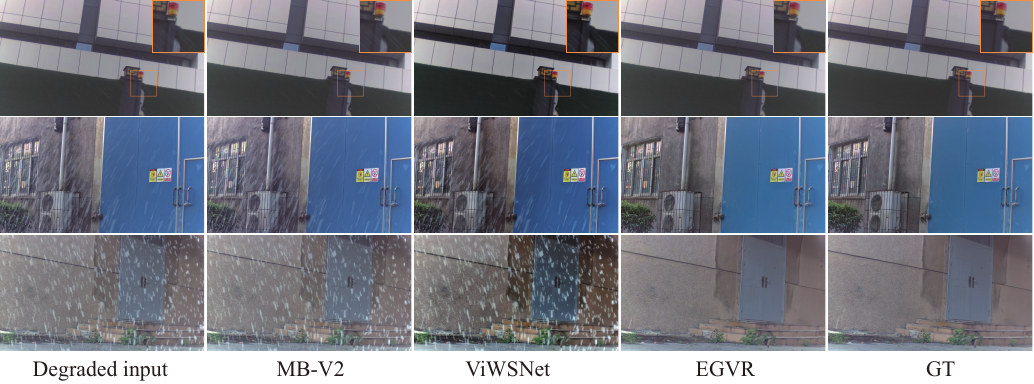}
		\caption{Visual comparison of different categories of SOTA methods on our Artificial Hybrid dataset. EGVR produces the most substantial removal of the physically generated rain- and snow-like disturbances while preserving the background structures.}
		\label{fig:fig_artificial}
	\end{figure*}
	
	\subsection{Implementation Details}
	\noindent\textbf{Loss Function}. Since disturbance-induced responses are spatially sparse, we adopt the $\ell_1$ norm in Eq.~\ref{eq:dpm_losses} to supervise the spatial and temporal response branches of DPM. The MDBR employs the same reconstruction loss, which is formulated as $\mathcal{L}_{\text{recon}} = \frac{1}{T} \sum_{t=1}^{T} \| I^{t}_{\text{recon}} - I^{t}_{\text{gt}} \|_1$, where $I^{t}_{\text{recon}}$ and $I^{t}_{\text{gt}}$ are the reconstructed and ground-truth frames at time $t$, respectively, and $T$ is the total frame number.
	
	\noindent\textbf{Other Parameters}.
		For DPM, the temporal tolerance threshold $\delta_t$ is set to 5 $ms$, and the binarization threshold $\eta$ is set to 0.5. We set the number of input frames to $T = 4$ with a spatial resolution of $H \times W = 256 \times 256$. In the MDBR, the 3D attention window size is configured as $8 \times 8 \times 2$, with a sliding stride of $4 \times 4 \times 1$. For the EDA layer, the feature map sampling stride is set to $8$, and the deformable convolution employs a $3 \times 3$ kernel. The training process was conducted on an NVIDIA A100 GPU.
	
\section{Comprehensive Dataset Construction}
	{\color{blue}To facilitate the training and evaluation of bimodal adverse-weather restoration, we construct a comprehensive collection of event--RGB datasets covering simulated, physically generated, and naturally occurring adverse-weather conditions. These datasets serve different evaluation purposes: SD2AW supports training and full-reference in-domain evaluation, the Artificial Hybrid Dataset enables quantitative evaluation of transfer from simulated to physically generated disturbances, and the label-free Real-world Hybrid Dataset is used for qualitative and no-reference evaluation under naturally occurring adverse weather.} Among them, the latter two are constructed based on our imaging system (Fig.~\ref{fig:fig_add1}(a)).
	
	\noindent \textbf{Deployment Requirements}. For the evaluation of the event-based dynamic adverse weather restoration methods, a spatiotemporally aligned event-RGB camera acquisition system is essential. Therefore, an imaging setup similar to that shown in Fig.~\ref{fig:fig_add1}(a), or a pixel-level aligned camera such as the DAVIS346, is required. During data acquisition, to ensure as balanced a response between positive and negative polarity events as possible, the positive and negative polarity event-triggering thresholds $\theta$ were both set to 10\%, and we did not deliberately increase either threshold.
	
	\textcolor{blue}{Regarding the calibration procedure of this setup, temporal correspondence is anchored by a shared STM32 hardware trigger; spatial correspondence is obtained through checkerboard-based stereo calibration, with event intensity reconstruction used only during calibration; both modalities are rectified and mapped to a common grid before restoration; the absolute end-to-end sensor-response delay is not independently instrumented, so timestamp resolution is not equated with system-level synchronization accuracy.}
	
	\noindent \textbf{Synthetic SD2AW Dataset (labeled)}. To facilitate training and quantitative evaluation of these hybrid-based baselines under adverse weather conditions, we construct the simulated dataset, SD2AW, which includes both rain and snow degradation types, with source datasets including NTU~\cite{chen2018robust}, KITTI~\cite{geiger2012we}, and Adobe~\cite{su2017deep}. The pipeline for dataset construction is illustrated in Fig.~\ref{fig:fig_add2}, where the key step is to convert, on the image plane, the accumulated motion of the disturbance within the exposure period into pixel-level displacement of the medium, which can be used to mimic the high-speed generation of disturbance events via motion-induced illuminance differences.
	
	In summary, the SD2AW training set consists of 10 scenes from the Adobe dataset~\cite{su2017deep} (with 80 frames per scene), 8 scenes from the NTU dataset~\cite{chen2018robust} (with 80 frames per scene), and 10 scenes from the KITTI dataset~\cite{geiger2012we} (with 50 frames per scene), with the test set following the same setting. For each scene, both heavy and light degradation levels are rendered.
	
	\noindent \textbf{Artificial Hybrid Dataset (labeled)}. Furthermore, we evaluate the restoration performance of various baselines under physically generated disturbances. Considering that ground truth is required for quantitative evaluation, we employed a portable water sprayer and snow sprayer to generate artificial rain and snow conditions. Specifically, paired degraded and clean-reference data were captured across two temporally close acquisitions (to minimize variations in illumination), during which the occurrence of disturbances was controlled. {\color{blue} Although such artificial conditions cannot fully replicate naturally occurring adverse weather, the physical properties of the disturbances are more realistic than those of purely simulated degradation. This dataset therefore enables paired quantitative evaluation of how methods trained on simulated data transfer to physically generated disturbances.}
	
	{\color{blue}{
	Since this protocol involves repeated acquisition of the same scene, we additionally verify the consistency of the two captures beyond controlling whether artificial disturbances are introduced. Using the disturbance-free intervals preserved in both captures, we temporally pair the corresponding frames and examine residual feature displacement, geometric consistency, luminance variation, and clean--clean image agreement, thereby demonstrating the reliability of this protocol.}}

	\begin{table}[t]
		\setlength{\abovecaptionskip}{5pt}
		\setlength{\belowcaptionskip}{-0.25cm}
		\centering
		\captionsetup{justification=centering,singlelinecheck=false}
		\caption{Quantitative comparison of degraded video restoration on the Artificial Hybrid Dataset.}
		\renewcommand{\arraystretch}{1.2}
		\fontsize{8}{10}\selectfont
		\setlength{\tabcolsep}{4pt}
		\begin{tabular}{@{}lcccccc@{}}
			\toprule
			Dataset & \multicolumn{6}{c}{Artificial Hybrid Dataset} \\
			\cmidrule(lr){2-4} \cmidrule(lr){5-7}
			Type & \multicolumn{3}{c}{Rain-Like Degradation} & \multicolumn{3}{c}{Snow-Like Degradation} \\
			\cmidrule(lr){2-4} \cmidrule(lr){5-7}
			Methods & PSNR$\uparrow$ & SSIM$\uparrow$ & LPIPS$\downarrow$ & PSNR$\uparrow$ & SSIM$\uparrow$ & LPIPS$\downarrow$ \\
			\midrule
			Raw input  & 32.82 & 0.9571 & 0.0382 & 24.38 & 0.8507 & 0.3333 \\
			NeRD & 34.13 & 0.9515 & 0.0849 & 24.39 & 0.8431 & 0.3490\\
			DDMSNet & 33.93 & 0.9558 & 0.0744 & 24.38 & 0.8515 & 0.3311 \\
			MB-V2 & 33.15 & 0.9573 & 0.0787 & 24.40 & 0.8523 & 0.3295 \\
			ViWSNet & 32.78 & 0.9382 & 0.0934 & 23.94 & 0.8383 & 0.3408 \\
			ESTINet & 34.45 & 0.9568 & 0.0073 & 25.65 & 0.8841 & 0.2674 \\
			MPEVNet & 32.29 & 0.9395 & 0.0876 & 24.36 & 0.8510 & 0.3221 \\
			\textbf{EGVR (Ours)}  & \textbf{38.17} & \textbf{0.9750} & \textbf{0.0039} & \textbf{37.15} & \textbf{0.9693} & \textbf{0.0092} \\
			\bottomrule
		\end{tabular}
		\label{tab:artificial}
	\end{table}
	
	\noindent\textbf{Real-world Hybrid Dataset (label-free)}. We collected real-world Hybrid data containing paired events and images on rainy or snowy days, with the RGB camera set to 20~fps and an exposure time of 15~ms. During acquisition, the platform was manually moved to generate motion that could trigger background events. The scenes mainly cover natural environments such as buildings, trees, and streets. The distribution of scene types is provided in Fig.~\ref{fig:fig_add1}(b). {\color{blue}As temporally matched clean references are unavailable under naturally occurring adverse weather, this dataset is not used for full-reference evaluation. Instead, it serves to examine the qualitative restoration behavior of different methods under real-world conditions, complemented by no-reference image-quality evaluation.}	
	\label{sec:CDC}
	
	\section{Experiments}
	\subsection{Datasets and Experimental Settings}
	\noindent\textbf{Dataset Preparation}.  For the evaluation of disturbance extraction in the event domain, we mainly adopt the EventRain-27K dataset ~\cite{ruan2025pre}. For the evaluation of restoration performance in the image domain, we mainly conduct experiments on the datasets described in Sec.~\ref{sec:CDC}, supplemented by several RGB-only datasets such as GTRain~\cite{ba2022not} and LHP-Rain~\cite{guo2023sky}. 
	
	\noindent\textbf{Baselines and Evaluation Method}. For disturbance event perception, we select event classification-style methods (e.g., PRE-Mamba~\cite{ruan2025pre}), an event segmentation method (EV-UAV~\cite{chen2025event}), and a heuristic event filtering method (RANSAC~\cite{chum2003locally}), with the Disturbance Perception Accuracy (DPA) and Background Perception Accuracy (BPA) metrics, which are adapted from definitions in event denoising~\cite{duan2024led}. For RGB image restoration, we select representative methods according to typical types, including image-based approaches like MB-TaylorFormer V2 (MB-V2)~\cite{jin2025mb} and video-based methods such as ESTINet\cite{zhang2023enhanced}, with the metrics PSNR, SSIM~\cite{wang2004image}, and LPIPS~\cite{zhang2018unreasonable}. We also include hybrid-based methods, namely MPEVNet~\cite{sun2023event} and UDENet~\cite{wang2023unsupervised}. The RGB--event methods constitute the most directly modality-matched
	competitors, since they use bimodal inputs. RGB-only image and video restoration methods are included as reference baselines for final RGB restoration quality, but these comparisons should not be interpreted as strictly controlled modality or architectural comparisons. For external RGB-only datasets without captured events, the event-like inputs are approximated from inter-frame differences; therefore, the corresponding results are used only as qualitative indications.
	\label{sec:Experimental Settings}

	\subsection{Quantitative Evaluation}
	The quantitative results for disturbance event perception on the EventRain-27K dataset are presented in Table~\ref{tab:tab_eventrain}. Our comparison focuses on methods trained with synthetic ground-truth annotations, with the exception of DPM, which is supervised by the event-derived pseudo reference $M_d$ rather than synthetic ground-truth disturbance maps. It can be observed that DPM achieves competitive disturbance event extraction accuracy across varying rainfall intensities, despite using only convolutional layers. This performance can be attributed to its explicit modeling of disturbance event response properties.

	The quantitative restoration results on the SD2AW dataset are reported in Table~\ref{tab:tab_1}. In terms of full-reference metrics, SOTA image-based methods generally outperform multi-frame approaches. One possible reason is that image-based methods can exploit spatial information without being constrained by temporal consistency across frames. In contrast, EGVR explicitly masks the degraded regions and reconstructs the missing content from reliable spatiotemporal context, making its reconstruction objective more challenging than that of conventional direct-regression methods. Nevertheless, EGVR remains competitive and consistently ranks among
	the best-performing multi-frame methods across the evaluated datasets.
	
	More importantly, the proposed paradigm encourages the network to infer the underlying background structures rather than learning an appearance-specific mapping from degraded inputs to clean images, thereby reducing its dependence on the particular appearance of simulated disturbances. {\color{blue}To further examine whether the restoration capability learned from simulated training data transfers to physically generated disturbances}, we evaluate all methods on our Artificial Hybrid Dataset, where physically generated rain- and snow-like disturbances exhibit more realistic medium properties than purely synthetic degradation. As reported in Table~\ref{tab:artificial}, EGVR achieves by far the largest quantitative improvement over the degraded inputs, whereas the competing methods that perform well on SD2AW provide only limited improvements under these physically generated disturbances. For each competing method, we report the better result obtained using either
	its official pretrained model or its counterpart trained on SD2AW. These results provide quantitative evidence that the proposed framework can transfer its mask-directed reconstruction capability from simulated training data to physically generated disturbances, although the disturbances in this controlled dataset are physically generated rather than naturally occurring.

	\begin{figure*}[t]
		\setlength{\abovecaptionskip}{5pt}
		\setlength{\belowcaptionskip}{-0.25cm}
		\centering
		\includegraphics[width=0.88\linewidth, height=6.6cm]{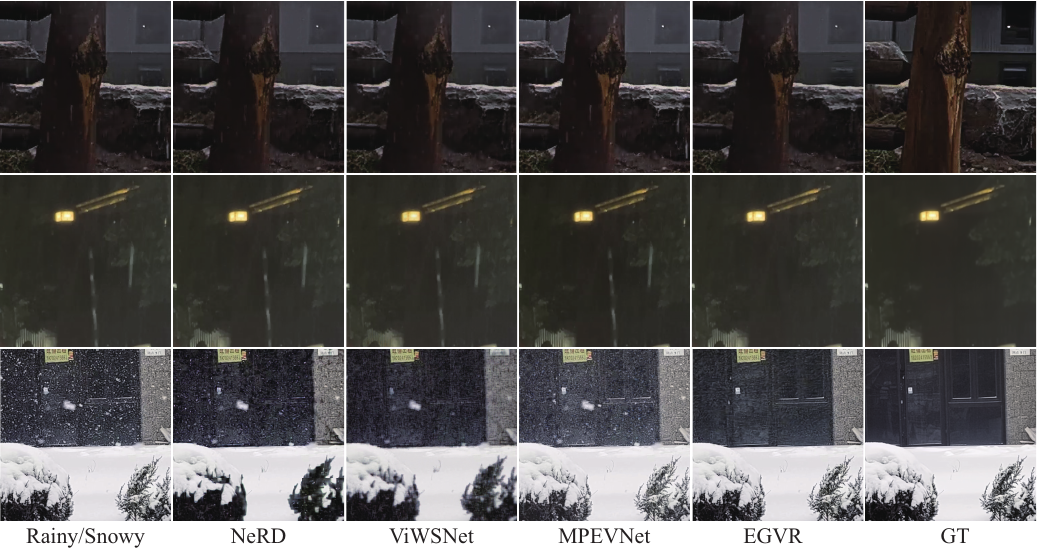}  
		\caption{Visual comparisons on additional RGB-only datasets. These results provide a qualitative indication of EGVR's reconstruction behavior under additional scene distributions.}
		\label{fig:fig_7}
	\end{figure*}
	
	\subsection{Qualitative Evaluation}
		\noindent \textbf{Evaluation on EventRain-27K Dataset.} We evaluate the DPM, comparing it against the SOTA learning-based method PRE-Mamba and the geometry-based RANSAC~\cite{chum2003locally}. As shown in Fig.~\ref{fig:fig_6_add}, DPM successfully extracts the majority of disturbance events under various scenes, with the only exceptions being some very distant regions that elicit extremely weak responses. The extracted 3D motion trajectories exhibit distinct spatiotemporal geometry due to the direct matching of conjugate bipolar responses, while achieving overall performance comparable to PRE-Mamba. 
	
	\noindent \textbf{Evaluation on SD2AW Dataset.} To evaluate EGVR, we qualitatively compare it with typical methods. As shown in Fig.~\ref{fig:fig_5}, EGVR produces more visually pleasing results in both rainy and snowy scenes, accurately removing rain streaks and snow particles in areas such as the ground, vehicles, and buildings, while preserving structural details. This visual advantage mainly stems from leveraging event-based degradation masks to link degraded regions to unaffected regions across frames, and incorporating event cues to transfer clean background information to degraded regions for better reconstruction.
	
	\begin{figure}[t]
		\setlength{\abovecaptionskip}{5pt}
		\setlength{\belowcaptionskip}{0.25cm}
		\centering
		\includegraphics[width=0.95\columnwidth,height=3.4cm]{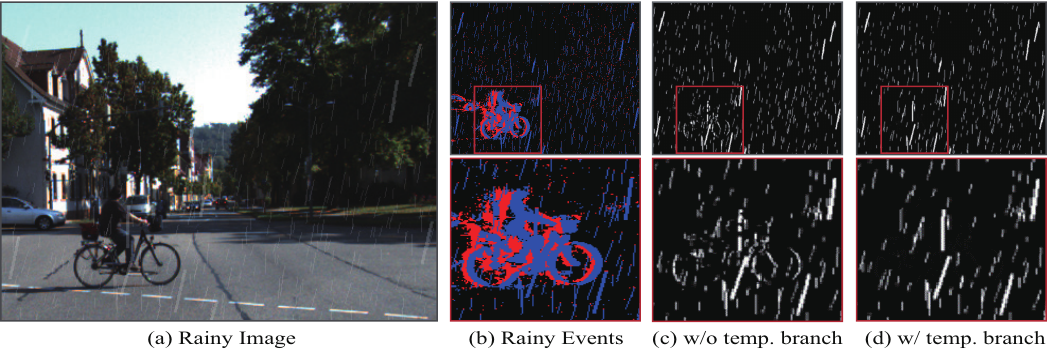}  
		\caption{Illustration of the effectiveness of the temporal branch in DPM. The last two columns show the disturbance perception results without and with the temporal branch, respectively.}
		\label{fig:fig_8}
	\end{figure}
	
	\noindent \textbf{Evaluation on Real-world Hybrid Dataset.} {\color{blue}We further evaluate the restoration behavior of different methods on our Real-world Hybrid Dataset collected under naturally occurring rain and snow. As shown in Fig.~9, the examples contain disturbances with different brightness levels and apparent depths. The visual results show that EGVR suppresses a considerable portion of the visible dynamic disturbances while preserving recognizable background structures. In addition, the snow results are obtained directly using the model trained on rain data, providing a qualitative indication of potential transfer across disturbance types.
	
	We additionally employ no-reference image-quality metrics (NIQE~\cite{mittal2012making} and MANIQA~\cite{Yang_2022_CVPR}) to provide measurable evaluation under naturally occurring adverse-weather conditions. As reported in Table~\ref{tab:real_nr}, EGVR achieves the best results among the compared methods and improves over the degraded inputs. The results provide complementary quantitative indications of the perceptual quality of the restored outputs under real-world adverse weather.}

		\begin{table}[h]
			\setlength{\abovecaptionskip}{5pt}
			\setlength{\belowcaptionskip}{-0.25cm}
			\centering
			\captionsetup{justification=centering,singlelinecheck=false}
			\caption{\textcolor{blue}{No-reference image-quality evaluation on the Real-world Hybrid Dataset.}}
			\renewcommand{\arraystretch}{1.3}
			\fontsize{8}{10}\selectfont
			\setlength{\tabcolsep}{4.6pt}
			\begin{tabular}{@{}>{\raggedright\arraybackslash}p{2.4cm}
					>{\centering\arraybackslash}p{2.0cm}
					>{\centering\arraybackslash}p{2.0cm}@{}}
				\toprule
				Methods & NIQE $\downarrow$ & MANIQA $\uparrow$ \\
				\midrule
				Degraded input & 7.0702 & 0.3760 \\
				NeRD           & 6.2821 & 0.3947 \\
				MB-V2          & 6.0223 & 0.4193 \\
				ViWSNet        & 6.1795 & 0.4057 \\
				MPEVNet        & 6.5256 & 0.3896 \\
				EGVR           & \textbf{5.1987} & \textbf{0.4411} \\
				\bottomrule
			\end{tabular}
			\label{tab:real_nr}
		\end{table}

	\noindent \textbf{Evaluation on Artificial Hybrid Dataset.} Furthermore, we conduct experiments on our Artificial Hybrid dataset. Unlike real-world weather, the artificially generated rain or snow can cover a limited range of depth, thus being more likely to produce high-brightness disturbances in the foreground. With reference to the GT, EGVR achieves noticeable removal of these dynamic disturbances while well preserving the background structures, as shown across the scenes in Fig.~\ref{fig:fig_artificial} with varying degradation levels and disturbance intensities.
	
	\begin{table}[t]
		\setlength{\abovecaptionskip}{5pt}
		\setlength{\belowcaptionskip}{-0.25cm}
		\centering
		\captionsetup{justification=centering,singlelinecheck=false}    
		\caption{Ablation results for the temporal branch in DPM.}
		\renewcommand{\arraystretch}{1.1}
		\fontsize{8}{10}\selectfont
		\setlength{\tabcolsep}{6.8pt}
		
	\begin{tabular}{@{}>{\raggedright\arraybackslash}p{2.4cm}
			>{\centering\arraybackslash}p{0.55cm}
			>{\centering\arraybackslash}p{0.55cm}
			>{\centering\arraybackslash}p{0.55cm}
			>{\centering\arraybackslash}p{0.55cm}
			>{\centering\arraybackslash}p{0.55cm}
			>{\centering\arraybackslash}p{0.65cm}@{}}
			\toprule
			\multirow{2}{*}{Variants} & \multicolumn{3}{c}{SD2AW} & \multicolumn{3}{c}{EventRain-27K} \\
			\cmidrule(lr){2-4} \cmidrule(lr){5-7}
			& DPA & BPA & Ave. & DPA & BPA & Ave. \\
			\midrule
			w/o temporal branch & \textbf{0.994} & 0.981 & 0.987 & \textbf{0.962} & 0.938 & 0.950 \\
			w/ temporal branch & 0.989 & \textbf{0.992} & \textbf{0.990} & 0.956 & \textbf{0.953} & \textbf{0.954}\\
			\bottomrule
		\end{tabular}
		\label{tab:tab_2}
	\end{table}
	
	\noindent \textbf{Evaluation on Other Real-World Datasets.} Finally, we test EGVR on RGB-only datasets such as GTRain\cite{ba2022not} and LHP-Rain\cite{guo2023sky}. \textcolor{blue}{As shown in Fig.~\ref{fig:fig_7}, these experiments provide additional visual examples of EGVR's reconstruction behavior across different real-world scene distributions. As clarified in Sec.~\ref{sec:Experimental Settings}, because these datasets do not provide captured event streams and the event-like inputs are approximated from inter-frame differences, the corresponding results are used only as supplementary qualitative indications.}
	
	\begin{figure}[t]
		\setlength{\abovecaptionskip}{5pt}
		\setlength{\belowcaptionskip}{0.25cm}
		\centering
		\includegraphics[width=0.9\columnwidth,height=4.8cm]{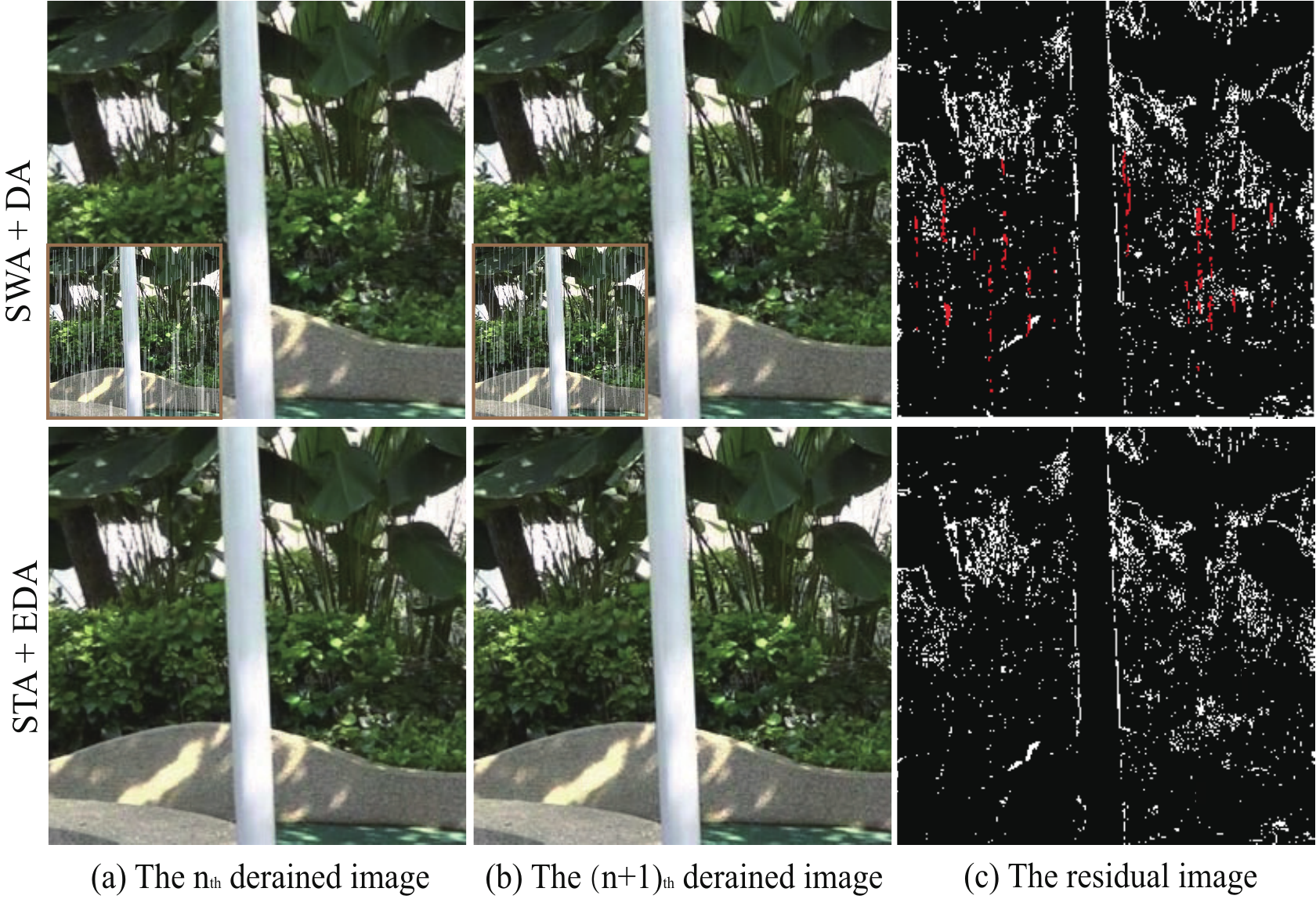}  
		\caption{Comparison of temporal consistency under different
			attention designs. The top and bottom rows correspond to SWA + DA
			and STA + EDA, respectively.}
		\label{fig:fig_9}
	\end{figure}
	
	\begin{table}[t]
		\setlength{\abovecaptionskip}{5pt}
		\setlength{\belowcaptionskip}{-0.25cm}
		\centering
		\captionsetup{justification=centering,singlelinecheck=false}
		\caption{Ablation results on SD2AW for different attention structures in the MDBR
			framework.}
		\renewcommand{\arraystretch}{1.1}
		\fontsize{8}{10}\selectfont 
		
		\setlength{\tabcolsep}{6pt}
		
		\begin{tabular}{@{}M{0.2\linewidth}M{0.35\linewidth}M{0.15\linewidth}M{0.15\linewidth}@{}}
			\toprule
			Variants & 
			\makecell[t]{Attention} & 
			\makecell[t]{PSNR}  &  
			\makecell[t]{SSIM} \\
			\midrule
			model\#S & \makecell{SWA} & 35.14 & 0.9805  \\
			model\#SD & \makecell{SWA + DA} & 35.82 & 0.9811 \\
			model\#M & \makecell{STA} & 34.61 & 0.9792  \\
			model\#MD & \makecell{STA + DA} & 37.52 & 0.9821 \\
			model\#ED & \makecell{STA + EDA} & \textbf{37.65} & \textbf{0.9827} \\
			\bottomrule
		\end{tabular}
		\label{tab:tab_3}
	\end{table}
	
		\begin{table}[h]
			\setlength{\abovecaptionskip}{5pt}
			\setlength{\belowcaptionskip}{0.25cm}
			\centering
			\captionsetup{justification=centering,singlelinecheck=false}
			\caption{Performance comparison under different event degradation types and ratios.}
			\renewcommand{\arraystretch}{1.2}
			\fontsize{7}{9}\selectfont
			\setlength{\tabcolsep}{3pt}
			\begin{tabular}{@{}>{\centering\arraybackslash}p{2.0cm}
					>{\centering\arraybackslash}p{0.6cm}
					>{\centering\arraybackslash}p{0.6cm}
					>{\centering\arraybackslash}p{0.6cm}
					>{\centering\arraybackslash}p{0.6cm}
					>{\centering\arraybackslash}p{0.6cm}
					>{\centering\arraybackslash}p{0.6cm}
					>{\centering\arraybackslash}p{0.6cm}
					>{\centering\arraybackslash}p{0.6cm}@{}}
				\toprule
				Degradation type & \multicolumn{3}{c}{BA Noise} & \multicolumn{5}{c}{Missing Disturbance Event} \\
				\cmidrule(lr){2-4} \cmidrule(lr){5-9}
				Ratio & 5\% & 10\% & 15\% & 10\% & 20\% & 40\% & 60\% & 80\% \\
				\midrule
				DPA & 0.986 & 0.982 & 0.979 & 0.937 & 0.874 & 0.745 & 0.604 & 0.411 \\
				DPA w/ Dilation & 0.998 & 0.996 & 0.993 & 0.992 & 0.988 & 0.973 & 0.921 & 0.726 \\
				\bottomrule
			\end{tabular}
			\label{tab:tab_deragdedevent}
		\end{table}		
	
	\subsection{Ablation Study and Discussion}
	\noindent\textbf{Effectiveness of the Temporal Response Branch}. As shown in Fig.~\ref{fig:fig_8}, we compare a spatial-only DPM
	with the complete two-branch DPM. In the spatial-only variant, the temporal response branch and its associated supervision are removed, and the predicted disturbance layer is directly obtained as $E_d=R_{\mathrm{spa}}$. In the complete DPM, the two branches are combined and jointly optimized following Eqs.~\eqref{eq:dpm_output} and
	\eqref{eq:dpm_loss} in Sec.~\ref{sec:DPM}. Notably, this comparison does not remove the temporal prior from $M_d$; thus, it evaluates the complementary contribution of explicitly modeling the temporal branch. The results in Table~\ref{tab:tab_2} show that adding the temporal branch slightly reduces disturbance recall but improves background perception and average accuracy, indicating a more balanced separation between disturbance and background events.

	\begin{figure}[t]
		\setlength{\abovecaptionskip}{5pt}
		\setlength{\belowcaptionskip}{-0.25cm}
		\centering
		\includegraphics[width=\linewidth]{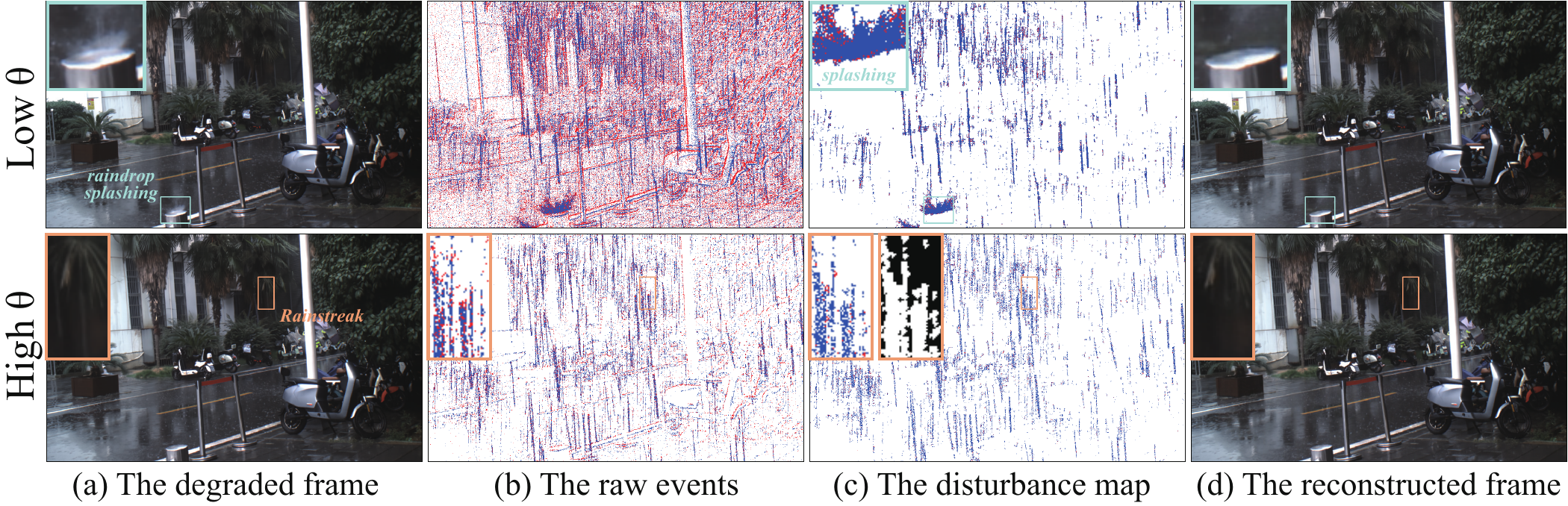}
		\caption{\textcolor{blue}{EGVR results under different event-triggering thresholds $\theta$. From left to right: degraded frame, raw events, predicted disturbance map, and reconstructed frame. EGVR maintains effective disturbance localization and restoration under both low- and high-threshold settings.}}
		\label{fig:Figure_EGVRWorkAtDifferTheta}
	\end{figure} 

	\noindent \textcolor{blue}{\textbf{Effectiveness of Event Guidance and Model Structure.}} All structural variants are evaluated using the same DPM-predicted masks, and the quantitative results on heavy degradation data are shown in Table~\ref{tab:tab_3}. To examine cross-frame association, model~\#SD (SWA+DA) is compared with model~\#MD (STA+DA), where the deformable attention component is kept unchanged. Replacing SWA with STA effectively improves the corresponding metrics, demonstrating the benefit of cross-frame spatiotemporal association when combined with deformable sampling. To examine the EDA design, model~\#MD (STA+DA) and model~\#ED (STA+EDA) share the same STA backbone and differ only in the deformable attention design. EDA further improves PSNR from $37.52$ dB to $37.65$ dB and SSIM from $0.9821$ to $0.9827$. Although this gain is relatively slight, it indicates the complementary refinement provided by event-conditioned offset prediction and query modulation. When only using spatial attention, inter-frame constraints are relatively weak, and the residual between two warped adjacent output frames exhibits slight streak artifacts, as shown in the first row of Fig.~\ref{fig:fig_9} (highlighted by red traces). In contrast, the full STA+EDA configuration produces more consistent adjacent-frame reconstruction, with substantially fewer rain-streak artifacts in the residual maps.

	\textcolor{blue}{Beyond the internal attention structures, we further examine how event information is incorporated under the same STA-based backbone and training protocol. As shown in Table~\ref{tab:controlled_modality_results}, the controlled variants compare no-event input, intermediate event-guided EDA, event concatenation, and mask shielding. The results show that directly retaining degraded observations is favorable for synthetic in-domain optimization, whereas disturbance-mask shielding is more effective on physically generated and real-world data. This suggests that disturbance events provide auxiliary guidance for intermediate feature learning, whereas the disturbance mask explicitly identifies unreliable regions whose background content must be reconstructed from reliable spatiotemporal context.}

	\begin{table}[h]
		\setlength{\abovecaptionskip}{5pt}
		\setlength{\belowcaptionskip}{-0.25cm}
		\centering
		\captionsetup{justification=centering,singlelinecheck=false}
		\caption{\textcolor{blue}{Controlled comparison of disturbance-mask guidance and event-integrated reconstruction.}}
		\renewcommand{\arraystretch}{1.3}
		\fontsize{8}{10}\selectfont
		\setlength{\tabcolsep}{1.5pt}
		\renewcommand{\tabularxcolumn}[1]{m{#1}}
		\begin{tabularx}{\linewidth}{@{}>{\centering\arraybackslash}m{0.35cm}>{\centering\arraybackslash}m{0.65cm}>{\centering\arraybackslash}m{0.65cm}*{5}{>{\hsize=0.95\hsize\linewidth=\hsize\centering\arraybackslash}X}>{\hsize=1.25\hsize\linewidth=\hsize\centering\arraybackslash}X@{}}
			\toprule
			\multicolumn{3}{c}{\shortstack{Event \\ Usage}} & \multicolumn{2}{c}{SD2AW} & \multicolumn{2}{c}{\shortstack{Artificial\\Hybrid}} & \multicolumn{2}{c}{\shortstack{Real-World\\Hybrid}} \\
			\cmidrule(lr){1-3} \cmidrule(lr){4-5} \cmidrule(lr){6-7} \cmidrule(lr){8-9}
			{\fontsize{7}{8}\selectfont ID} & {\fontsize{7}{8}\selectfont Input} & {\fontsize{7}{8}\selectfont Middle} & {\fontsize{7}{8}\selectfont PSNR $\uparrow$} & {\fontsize{7}{8}\selectfont SSIM $\uparrow$} & {\fontsize{7}{8}\selectfont PSNR $\uparrow$} & {\fontsize{7}{8}\selectfont SSIM $\uparrow$} & {\fontsize{7}{8}\selectfont NIQE $\downarrow$} & {\fontsize{7}{8}\selectfont MANIQA $\uparrow$} \\
			\midrule
			1 & A & -- & 38.72 & 0.9855 & 27.89 & 0.8873 & 6.2115 & 0.4102 \\
			2 & A & EDA & 38.86 & 0.9862 & 28.32 & 0.8886 & 6.1832 & 0.4109 \\
			3 & B & EDA & \textbf{39.02} & \textbf{0.9871} & 28.76 & 0.8902 & 6.1503 & 0.4120 \\
			4 & C & EDA & 36.89 & 0.9808 & 36.24 & 0.9685 & 5.3121 & 0.4276 \\
			5 & D & -- & 37.52 & 0.9821 & 37.33 & 0.9705 & 5.2006 & 0.4403 \\
			6 & D & EDA & 37.65 & 0.9827 & \textbf{37.56} & \textbf{0.9718} & \textbf{5.1987} & \textbf{0.4411} \\
			\bottomrule
		\end{tabularx}
		\label{tab:controlled_modality_results}
		\vspace{2pt}
		\par\noindent\raggedright
		Input: A = no input events; B = disturbance-mask concatenation; C = global-mask shielding; D = disturbance-mask shielding. Middle: -- = no middle events; EDA = events used for EDA.
	\end{table}

	\noindent \textcolor{blue}{\textbf{Sensitivity to Event Degradation and Acquisition Variations.}} We further evaluate the sensitivity of DPM to BA noise and missing disturbance events, as reported in Table~\ref{tab:tab_deragdedevent}. BA noise causes only a limited performance decrease, whereas missing disturbance events have a more pronounced impact because they directly weaken the bipolar responses required for disturbance perception. Nevertheless, even when the disturbance responses become incomplete, DPM can still localize scattered disturbance positions within different local regions. Applying dilation to the initially predicted mask can therefore densify these fragmented responses and improve their spatial coverage. For example, at a missing-event ratio of $60\%$ relative to the ideal state, dilation improves DPA from $0.604$ to $0.921$. These quantitative results further demonstrate that applying dilation to real-world inputs can help produce more complete disturbance masks. However, when the disturbance-event responses become excessively sparse, such as at a missing ratio of $80\%$, the remaining event evidence is insufficient to recover a complete disturbance map, thereby limiting the subsequent mask-directed reconstruction.
	
	\begin{table}[t]
		\centering
		\caption{\textcolor{blue}{Restoration performance under different thresholds and platform speed (\%) (values before and after the ``/'' denote the degraded and restored results, respectively).}}
		\label{tab:acquisition_robustness}
		\renewcommand{\arraystretch}{1.2}
		\fontsize{8}{10}\selectfont
		\setlength{\tabcolsep}{4pt}
		\begin{adjustbox}{max width=\linewidth}
			\begin{tabular}{@{}>{\centering\arraybackslash}p{2.2cm}>{\centering\arraybackslash}p{1.8cm}>{\centering\arraybackslash}p{1.2cm}>{\centering\arraybackslash}p{1.8cm}>{\centering\arraybackslash}p{1.8cm}@{}}
				\toprule
				Dataset & Variation & Value & NIQE $\downarrow$ & MANIQA $\uparrow$ \\
				\midrule
				\multirow[c]{3}{2.2cm}{\centering Real\\hybrid\\dataset} & \multirow{3}{*}{triggering $\theta$} & 5\% & 6.85 / 5.72 & 0.23 / 0.31 \\
				& & 20\% & 6.77 / 5.63 & 0.21 / 0.28 \\
				& & 30\% & 6.98 / 5.71 & 0.22 / 0.30 \\
				\midrule
				Dataset & Variation & Value & PSNR $\uparrow$ & SSIM $\uparrow$ \\
				\midrule
				\multirow[c]{3}{2.2cm}{\centering Artificial\\hybrid\\dataset} & \multirow{3}{*}{\shortstack{camera\\speed}} & 0\% & 27.78 / 38.03 & 0.9232 / 0.9785 \\
				& & 25\% & 26.93 / 37.74 & 0.9157 / 0.9760 \\
				& & 50\% & 26.23 / 37.55 & 0.9182 / 0.9767 \\
				\bottomrule
			\end{tabular}
		\end{adjustbox}
		\vspace{4pt}
		\par\noindent\footnotesize\raggedright Note: For different settings of the same variation, the camera motion relative to the scene is kept consistent while the disturbance conditions differ, so no comparison is made across variable groups.
	\end{table}	
	
	\textcolor{blue}{We further evaluate EGVR under acquisition variations, including different $\theta$ and camera-motion conditions. As shown in Fig.~\ref{fig:Figure_EGVRWorkAtDifferTheta} and reported in Table~\ref{tab:acquisition_robustness}, EGVR remains effective across the tested settings despite variations in event noise, sparsity, and background-motion responses. These results indicate that moderate acquisition variations can be accommodated by the disturbance-perception and mask-guided reconstruction pipeline, while background-motion events mainly provide auxiliary rather than indispensable cues.}

	\begin{figure}[t]
		\setlength{\abovecaptionskip}{5pt}
		\setlength{\belowcaptionskip}{-0.25cm}
		\centering
		\includegraphics[width=\linewidth]{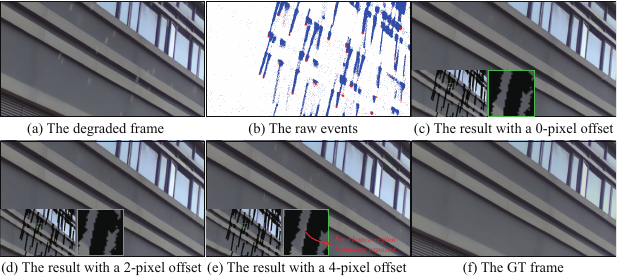}
		\caption{\textcolor{blue}{Illustration of the robustness to misalignment between RGB frames and event streams. Controlled spatial offsets are introduced to the events. (a) The degraded frame. (b) The raw events. (c)--(e) The EGVR reconstruction results under 0-, 2-, and 4-pixel offsets, respectively. (f) The reference GT frame.}}
		\label{fig:Figure-EGVRwithMaskOffset}
	\end{figure} 

	\noindent \textbf{The Influence of Mask Error}. Since the proposed framework relies on disturbance masks, we examine how reconstruction performance is affected by mask inaccuracies. Two types of noisy masks—under-covered and over-covered—are introduced, expressed as negative and positive percentages relative to the GT mask. The under-covered and over-covered variants are generated by morphologically eroding and dilating the GT mask according to the corresponding area ratios, respectively. The results in Table~\ref{tab:mask_ratio} show that under-covered masks degrade performance more severely than over-covered ones, which maintain reasonable reconstruction quality even at a 20\% relative error. This is because under-estimation leaves degraded regions unmasked, causing them to be mistakenly treated as clean background and reconstructed with residual degradation. In contrast, over-covered masks only require reconstructing a small portion of the originally clean background along with the main degraded areas. This also suggests that our framework can tolerate over-covered mask errors in the presence of practical mask uncertainty.
	
	\begin{table}[h]
	\setlength{\abovecaptionskip}{5pt}
	\setlength{\belowcaptionskip}{-0.25cm}
	\centering
	\captionsetup{justification=centering,singlelinecheck=false}
	\caption{Influence of the relative mask error on reconstruction performance.}
	\renewcommand{\arraystretch}{1.2}
	\fontsize{7}{9}\selectfont
	\setlength{\tabcolsep}{3pt}
	\begin{tabular}{@{}>{\centering\arraybackslash}p{1.2cm}
			>{\centering\arraybackslash}p{0.7cm}
			>{\centering\arraybackslash}p{0.7cm}
			>{\centering\arraybackslash}p{0.7cm}
			>{\centering\arraybackslash}p{0.6cm}
			>{\centering\arraybackslash}p{0.85cm}
			>{\centering\arraybackslash}p{0.7cm}
			>{\centering\arraybackslash}p{0.7cm}
			>{\centering\arraybackslash}p{0.7cm}@{}}
		\toprule
		Mask Error & -20\% & -10\% & -5\% & GT & Predicted & 5\% & 10\% & 20\% \\
		\midrule
		PSNR & 33.01 & 35.77 & 37.63 & 40.48 & 40.18 & 39.83 & 39.51 & 38.89 \\
		SSIM & 0.918 & 0.950 & 0.969 & 0.989 & 0.987 & 0.986 & 0.985 & 0.981 \\
		\bottomrule
	\end{tabular}
	\label{tab:mask_ratio}
	\end{table}	
	
	\textcolor{blue}{We further examine residual event--RGB misalignment as a practical source of mask displacement. As illustrated in Fig.~\ref{fig:Figure-EGVRwithMaskOffset}, EGVR remains stable under pixel-level spatial offsets, demonstrating its tolerance to residual cross-modal misalignment. Performance degradation becomes evident only when the offset is sufficiently large to expose disturbed regions beyond the coverage of the dilated mask. This confirms that mask dilation provides an effective margin against residual alignment errors in practical event--RGB acquisition.}
	
	\begin{table}
		\setlength{\abovecaptionskip}{5pt}
		\setlength{\belowcaptionskip}{0.25cm}
		\centering
		\captionsetup{justification=centering,singlelinecheck=false}
		\caption{Performance comparison under different maximum mask sizes.}
		\renewcommand{\arraystretch}{1.3}
		\fontsize{8}{10}\selectfont
		\setlength{\tabcolsep}{4.6pt}

		\begin{tabular}{@{}l*{6}{c}@{}}
			\toprule
			Mask size & 5$\times$80 & 11$\times$90 & 16$\times$100 & 22$\times$110 & 30$\times$120 & 40$\times$130 \\
			\midrule
			PSNR & 42.31 & 40.16 & 39.02 & 37.65 & 36.47 & 35.19 \\
			SSIM & 0.9936 & 0.9895 & 0.9861 & 0.9838 & 0.9785 & 0.9721 \\
			\bottomrule
		\end{tabular}
		\label{tab:tab_6}
	\end{table}
	
	\begin{table}[h]
		\setlength{\abovecaptionskip}{5pt}
		\setlength{\belowcaptionskip}{-0.25cm}
		\centering
		\captionsetup{justification=centering,singlelinecheck=false}
		\caption{\textcolor{blue}{Comparison of model complexity, full-resolution inference latency, and peak GPU memory.}}
		\label{tab:tab_7}
		\renewcommand{\arraystretch}{1.1}
		\fontsize{7}{9}\selectfont
		\setlength{\tabcolsep}{3pt} 
		\begin{tabularx}{\linewidth}{@{}>{\raggedright\arraybackslash}p{2.15cm} *{7}{>{\centering\arraybackslash}X}@{}}
			\toprule
			Method & NeRD & MB-V2 & ViWSNet & VRT & MPEVNet & EGVR \\
			\midrule
			Parameters (M)
			& 22.89 & 7.30  & 57.82 & 18.30 & 1.63 & 61.11 \\
			Latency (ms)
			& 590.86 & 3751.16 & 84.03 & 3064.50 & 308.52 & 401.03 \\
			GPU Memory (MiB)
			& 1206 & 204 & 1578 & 1206 & 1500 & 1024 \\
			\bottomrule
		\end{tabularx}
	\end{table}
	
	\noindent\textbf{The Influence of Mask Dimension}. The mask size refers to the spatial extent of the degraded area in our work. When a large region is entirely corrupted, the reconstruction difficulty naturally increases. The corresponding results are presented in Table~\ref{tab:tab_6}. It can be observed that when the maximum disturbance mask area exceeds $30 \times 120$ pixels, the PSNR and SSIM metrics begin to drop below 37 and 0.98, respectively. Fortunately, under normal depth-of-field conditions, the projected image-plane sizes of individual raindrops and snowflakes are typically limited.
	
	\begin{figure}[h]
		\setlength{\abovecaptionskip}{5pt}
		\setlength{\belowcaptionskip}{0.25cm}
		\centering
		\includegraphics[width=1\columnwidth,height=5.8cm]{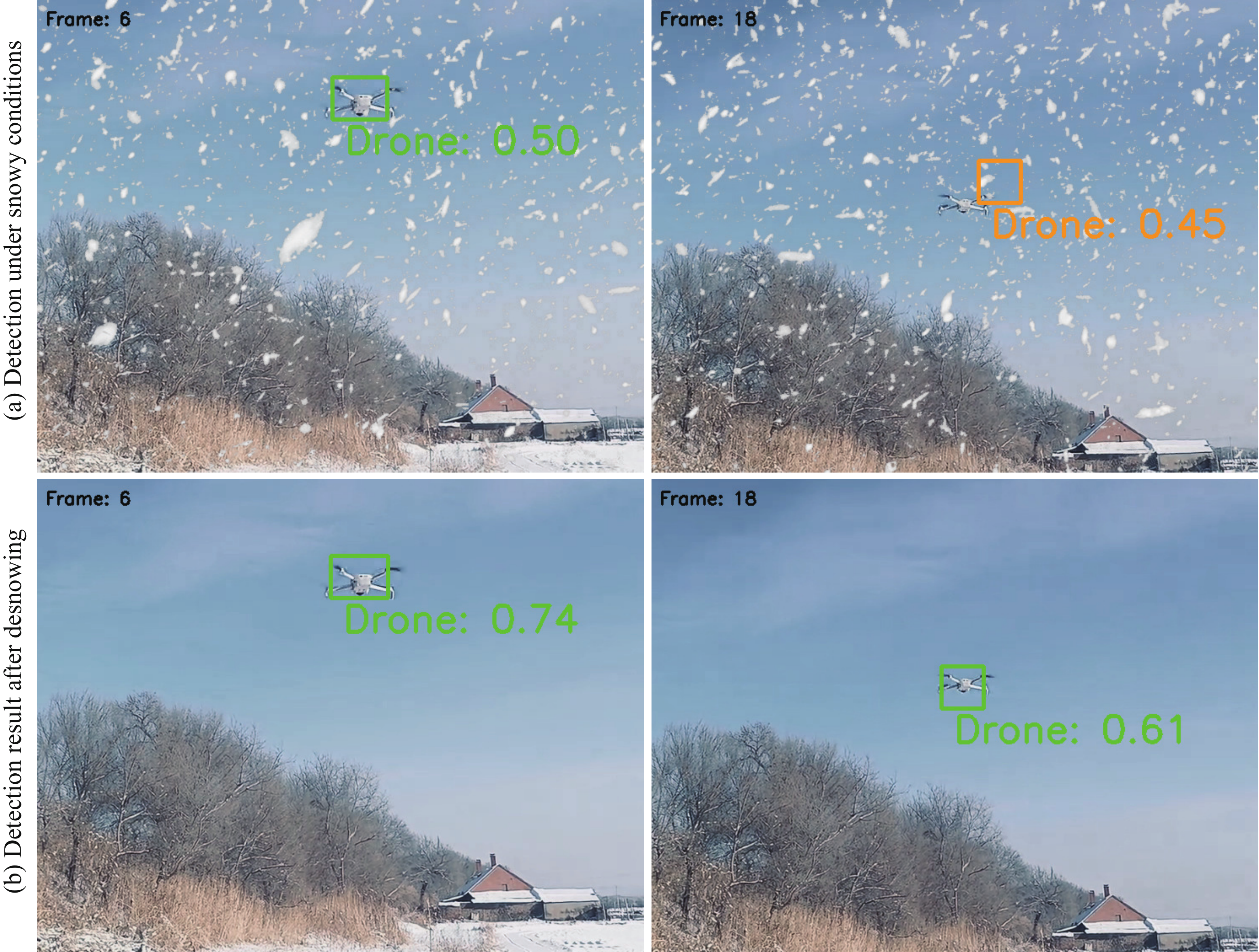}  
		\caption{The impact of restoration on detection tasks.}
		\label{fig:fig_12}
	\end{figure}	
	
	\noindent\textbf{Application}. \textcolor{blue}{Finally, we evaluate the downstream benefits of EGVR through UAV detection and tracking in snowy scenes, using a pretrained YOLOv5 detector and a Kalman-filter-based tracker under identical test settings. As shown in Fig.~\ref{fig:fig_12}, EGVR recovers the target obscured by snowflakes, improving detection confidence for distant UAVs. The quantitative results in Table~\ref{tab:detection} further demonstrate improved target localization and tracking success, supporting the practical benefits of restoration for downstream vision tasks.}
	
	\begin{table}[t]
		\centering
		\captionsetup{justification=centering,singlelinecheck=false}
		\caption{\textcolor{blue}{Quantitative comparison of UAV
				detection and tracking before and after adverse-weather
				restoration.}}
		\label{tab:detection}
		\renewcommand{\arraystretch}{1.1}
		\fontsize{8}{10}\selectfont
		\setlength{\tabcolsep}{2pt}
		\begin{tabular*}{\linewidth}
			{@{\extracolsep{\fill}}lcccc@{}}
			\toprule
			Methods
			& Precision $\uparrow$
			& mAP$_{50}$ $\uparrow$
			& Mean IoU $\uparrow$
			& SR@0.5 (\%) $\uparrow$ \\
			\midrule
			Degraded input & 0.37 & 0.29 & 0.31 & 30.0 \\
			MB-V2          & 0.39 & 0.30 & 0.33 & 30.0 \\
			ViWSNet        & 0.44 & 0.38 & 0.39 & 40.0 \\
			MPEVNet        & 0.41 & 0.35 & 0.32 & 33.6 \\
			EGVR
			& \textbf{0.76}
			& \textbf{0.54}
			& \textbf{0.57}
			& \textbf{66.7} \\
			\bottomrule
		\end{tabular*}
	\end{table}
	
	\noindent \textcolor{blue}{\textbf{Computational Complexity}. We compare the number of model parameters, full-resolution inference latency, and peak GPU memory of representative methods, as reported in Table~\ref{tab:tab_7}. For each method, the reported runtime and memory correspond to the tile size that yields its minimum latency among the tested configurations. Runtime is measured from prepared event slices, excluding vendor-specific RAW decoding. Event-mask extraction and dilation introduce a small, shared full-frame overhead, while reconstruction remains the dominant computational cost. Although EGVR employs a bimodal, staged processing pipeline, its full-resolution latency falls within the range of several representative baselines.}

\begin{figure}[t]
		\setlength{\abovecaptionskip}{5pt}
		\setlength{\belowcaptionskip}{-0.25cm}
		\centering
		\includegraphics[width=\linewidth, height=2 cm]{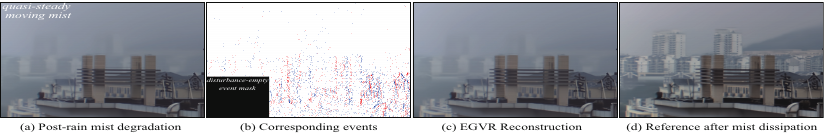}
		\caption{\textcolor{blue}{Illustration of the limitations. (a) Real quasi-steady mist degradation. (b) Corresponding events, which contain no obvious disturbance-induced responses in the smoothly degraded regions. (c) EGVR reconstruction with a mask containing no detectable disturbance-induced event response. (d) Reference image after the mist gradually dissipates.}}
		\label{fig:fig_limitation}
	\end{figure}

	\noindent \textcolor{blue}{\textbf{Limitations}. A limitation of EGVR is its performance under spatially smooth, low-contrast, and slowly varying degradation, such as the real post-rain mist in Fig.~\ref{fig:fig_limitation}(a). Unlike individually resolvable moving droplets or streaks, this diffuse veil produces weak temporal intensity changes, while also reducing the contrast of background structures. Consequently, the event stream lacks clear disturbance-induced conjugate bipolar responses (Fig.~\ref{fig:fig_limitation}(b)), preventing DPM from adequately identifying the mist-affected regions. Without effective disturbance-mask guidance, the restored image remains largely unchanged from the input (Fig.~\ref{fig:fig_limitation}(c)). The reference after mist dissipation in Fig.~\ref{fig:fig_limitation}(d) illustrates the background visibility that EGVR fails to recover in this case. Another limitation is that EGVR has not yet met the requirements for real-time deployment, which also calls for future work to develop more lightweight models along this direction.}
		
	\section{Conclusion}
	In this paper, we propose a novel event-guided video restoration framework, termed EGVR, for dynamic adverse weather conditions. We explicitly leverage event information to separate disturbance-induced responses from background events, utilizing the unique characteristics of disturbance event responses. This provides critical cues for degraded video restoration. EGVR is designed as a directed reconstruction paradigm guided by a disturbance mask, constructing event-integrated deformable cross-region correlations between frames to restore regions affected by wide-range disturbance fluctuations while preserving structural details. {\color{blue}Extensive quantitative experiments on simulated and physically generated disturbances demonstrate the effectiveness of EGVR and its transfer from simulated training data to physically generated disturbances, while additional experiments under naturally occurring adverse weather illustrate its practical restoration behavior in real-world scenes.}


\vspace{-22 mm}
\begin{IEEEbiography}[{\includegraphics[width=1in, height=1.30in, clip, keepaspectratio]{fig19.png}}]{Yuxing Duan} received the B.E. degree in energy and power engineering from Wuhan University of Technology, Wuhan, China, in 2017, and the M.S. degree in mechanical engineering from Xi'an Jiaotong University, Shaanxi, China, in 2020. He is currently pursuing a Ph.D. degree with the School of Artificial Intelligence and Automation at Huazhong University of Science and Technology, Wuhan, China. His research interests include visual perception enhancement and novel imaging sensors.
	\vspace{-14 mm}
\end{IEEEbiography}

\begin{IEEEbiography}[{\includegraphics[width=0.9in, height=1.30in, clip, keepaspectratio]{fig24.jpg}}]{Xiaoran Zhang} received the B.E. degree in electronic information engineering from North China Institute of Aerospace Engineering, Langfang, China, in 2021, and the M.S. degree in control engineering from Beijing University of Technology, Beijing, China, in 2024. He is currently pursuing a Ph.D. degree with the School of Artificial Intelligence and Automation at Huazhong University of Science and Technology, Wuhan, China. His research interests include event-based vision and multimodal learning.
	\vspace{-14mm}
\end{IEEEbiography}

\begin{IEEEbiography}[{\includegraphics[width=1in, height=1.30in, clip, keepaspectratio]{fig20.jpg}}]{Yun Guo} received the B.S. degree in communication engineering from Jilin University, Changchun, China, in 2022, and the M.S. degree with the School of Artificial Intelligence and Automation, Huazhong University of Science and Technology, Wuhan, China, in 2025. His research interests include image restoration and enhancement.
	\vspace{-10 mm}
\end{IEEEbiography}

\begin{IEEEbiography}[{\includegraphics[width=1in, height=1.30in, clip, keepaspectratio]{fig21.jpg}}]{Haoyue Liu} received the B.E. degree and the M.S. degree from the China University of Mining and Technology, China, in 2013 and 2016, and the Ph.D. degree from Huazhong University of Science and Technology (HUST), China. He is currently a postdoctoral researcher with the School of Artificial Intelligence and Automation, HUST. His research interests include event-based vision and multimodal learning.
	\vspace{-10 mm}
\end{IEEEbiography}

\begin{IEEEbiography}[{\includegraphics[width=1in, height=1.30in, clip, keepaspectratio]{fig18.png}}]{Yi Chang} received the B.S. degree from the University of Electronic Science and Technology of China, Chengdu, China, in 2011, and the M.S. and Ph.D. degrees from Huazhong University of Science and Technology, Wuhan, China, in 2014 and 2019, respectively. He is currently an Associate Professor with the School of Artificial Intelligence and Automation, Huazhong University of Science and Technology. His research interests include image restoration and understanding.
	\vspace{-12.5 mm}
\end{IEEEbiography}

\begin{IEEEbiography}[{\includegraphics[width=1in, height=1.30in, clip, keepaspectratio]{fig22.png}}]{Sheng Zhong} received the Ph.D. degree from the Huazhong University of Science and Technology (HUST), Wuhan, China, in 2005. He is a Professor with the School of Artificial Intelligence and Automation, HUST. His research interests include computer vision, pattern recognition, and intelligent systems.
	\vspace{-11 mm}
\end{IEEEbiography}

\begin{IEEEbiography}[{\includegraphics[width=1in, height=1.30in, clip, keepaspectratio]{fig23.png}}]{Luxin Yan} received the B.S. degree in electronic communication engineering and the Ph.D. degree in pattern recognition and intelligence system from Huazhong University of Science and Technology (HUST) in 2001 and 2007, respectively. He is currently a Professor with the School of Artificial Intelligence and Automation, HUST. His research interests include multi-spectral image processing, pattern recognition and real-time embedded systems.
\end{IEEEbiography} 
	
\end{document}